\documentclass{article}%
\usepackage{iclr2027_conference,times}

\usepackage[utf8]{inputenc}
\usepackage[T1]{fontenc}
\usepackage{microtype}
\usepackage{hyperref}
\usepackage{url}
\usepackage{amsmath}
\usepackage{amssymb}
\usepackage{amsthm}
\usepackage{enumitem}
\usepackage{booktabs}
\usepackage{xcolor}
\usepackage{graphicx}
\usepackage{latexml}
\usepackage{tikz}
\usepackage{pgfplots}
\usepackage{pifont}
\usepackage{ifthen}
\usetikzlibrary{arrows.meta, positioning, calc, fit, backgrounds, decorations.pathreplacing, shapes.geometric}
\usepgfplotslibrary{groupplots,fillbetween}
\pgfplotsset{compat=1.16}
\usepackage[section]{placeins}
\definecolor{linkink}{HTML}{2F5288}
\hypersetup{colorlinks=true, linkcolor=linkink, citecolor=linkink, urlcolor=linkink}

\definecolor{qccol}{HTML}{4A6FA5}%
\definecolor{ablcol}{HTML}{EB6834}%
\definecolor{fqccol}{HTML}{E8704F}%
\definecolor{badcol}{HTML}{A0305F}%
\definecolor{inkgrey}{HTML}{5B6270}
\definecolor{dqccol}{HTML}{7A5AA6}%
\definecolor{boncol}{HTML}{8E44AD}%
\definecolor{uncalcol}{HTML}{9AA5B1}%
\definecolor{bccol}{HTML}{C0392B}%
\colorlet{fqcdark}{fqccol!70!black}%
\colorlet{qcdim}{qccol!60!inkgrey}%
\colorlet{splitcol}{fqccol!40!inkgrey}%
\colorlet{qcdark}{qccol!80!black}%

\colorlet{qcband}{qccol!75}
\colorlet{ablband}{ablcol!75}
\colorlet{fqcband}{fqccol!75}
\colorlet{qcdisc}{qccol!85!black}
\colorlet{abldisc}{ablcol!75!black}
\colorlet{fqcdisc}{fqccol!70!black}

\newcommand{\anaRows}{%
  \foreach \x in {11,13,15,17,19.6,21.6,23.6,25.6} {\draw[inkgrey!20, line width=.3pt, densely dotted] (\x,-2.4) -- (\x,21.8);}
  \draw[qcap, draw=qcdark] ($(10,19.4)+(-.01cm,-.27cm)$) rectangle ($(26.6,19.4)+(.01cm,.27cm)$);
  \QBeads{10}{19.4}{4}{2}{qccol}{100}{76}
  \QBeads{18.6}{19.4}{4}{2}{qccol}{68}{44}
  \foreach \x in {13,15,17,19.6,21.6,23.6,25.6} {\node[qghost] at (\x,9.7) {};}
  \node[qstate, draw=black!65, fill=black!10] at (11,9.7) {};
  \HArrow{11}{12.2}{16.2}{qcdark}
  \HArrow{11}{7.2}{3.2}{fqcdark}
  \draw[qcap, draw=fqcdark] ($(10,0)+(-.01cm,-.27cm)$) rectangle ($(18,0)+(.03cm,.27cm)$);
}
\newcommand{\anaFast}{%
  \QBeads{10}{0}{4}{2}{fqccol}{100}{76}
  \QBeads{18.6}{0}{4}{2}{fqccol}{68}{44}
}
\newcommand{\anaAxis}{%
  \draw[inkgrey!65, line width=.4pt] (10,-4.4) -- (26.6,-4.4);
  \foreach \x/\lab in {10/0, 18.3/$H_f$, 26.6/$H$} {%
    \draw[inkgrey!65, line width=.4pt] (\x,-4.4) -- (\x,-5);
    \node[qtime, anchor=north] at (\x,-5.2) {\lab};}
}
\newcommand{\FigChunkAnatomy}{%
\begin{figure}[htbp]
\centering
\iflatexml\includegraphics[width=341.9pt]{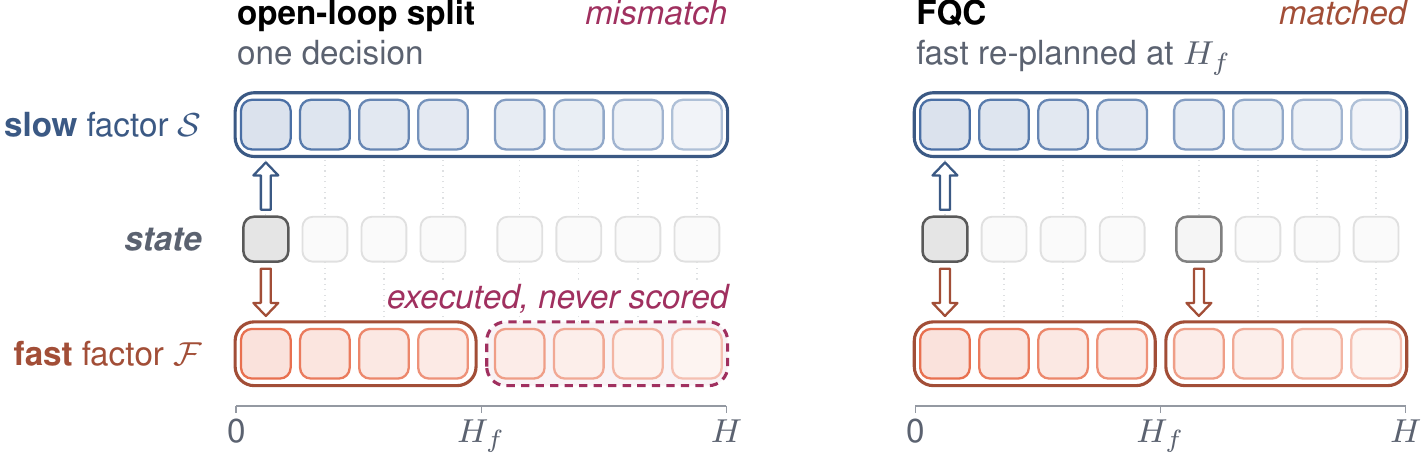}\else\begin{tikzpicture}[x=.25cm, y=1mm, font=\fontsize{8}{9.5}\selectfont\sffamily]
  \node[anchor=east, inner xsep=1pt] at (9,19.4) {\textcolor{qcdark}{\textbf{slow} factor $\mathcal{S}$}};
  \node[anchor=east, inner xsep=1pt, text=inkgrey] at (9,9.7) {\textbf{\textit{state}}};
  \node[anchor=east, inner xsep=1pt] at (9,0) {\textcolor{fqcdark}{\textbf{fast} factor $\mathcal{F}$}};
  \node[anchor=base west, inner sep=0pt] at (10,27.9) {\textbf{open-loop split}};
  \node[anchor=base east, inner sep=0pt, text=badcol] at (26.6,27.9) {\itshape mismatch};
  \node[anchor=base west, inner sep=0pt, text=inkgrey] at (10,24.5) {one decision};
  \anaRows
  \draw[badcol, line width=.75pt, dash pattern=on 2pt off 1.5pt, rounded corners=4.6pt, fill=badcol!6]
    ($(18.6,0)+(-.03cm,-.27cm)$) rectangle ($(26.6,0)+(.01cm,.27cm)$);
  \anaFast
  \node[anchor=base east, inner xsep=0pt, inner ysep=.6pt, fill=white, text=badcol] at ($(26.6,3.8)+(.01cm,0)$) {\itshape executed, never scored};
  \anaAxis
  \begin{scope}[shift={(23,0)}]
  \node[anchor=base west, inner sep=0pt] at (10,27.9) {\textbf{FQC}};
  \node[anchor=base east, inner sep=0pt, text=fqcdark] at (26.6,27.9) {\itshape matched};
  \node[anchor=base west, inner sep=0pt, text=inkgrey] at (10,24.5) {fast re-planned at $H_f$};
  \anaRows
  \node[qstate, draw=black!50, fill=black!4] at (19.6,9.7) {};
  \HArrow{19.6}{7.2}{3.2}{fqcdark}
  \draw[qcap, draw=fqcdark] ($(18.6,0)+(-.03cm,-.27cm)$) rectangle ($(26.6,0)+(.01cm,.27cm)$);
  \anaFast
  \anaAxis
  \end{scope}
\end{tikzpicture}\fi
\caption{\textbf{Matched horizon.}
The critic reads exactly what the executor runs.
The open-loop split makes one decision. The slow factor is scored over the whole chunk;
the fast critic scores only the first \(H_f\).
The dashed interval is executed and never scored.
FQC opens a second fast decision and scores each \(H_f\) block over exactly
the steps it executes. The slow factor stays matched to \(H\).
Hollow arrows mark decisions.}
\label{fig:anatomy}
\end{figure}}

\tikzset{
  cio/bead/.style={qbead, minimum size=.32cm, rounded corners=2.2pt},
  cio/state/.style={qstate, minimum size=.32cm, rounded corners=2.2pt, anchor=west},
  cio/cap/.style={qcap, rectangle, inner sep=0pt, minimum height=.44cm, rounded corners=4pt, anchor=west},
  cio/flag/.style={circle, inner sep=0pt, minimum size=.32cm, line width=.55pt, draw=inkgrey!80, fill=white, text=inkgrey},
  cio/void/.style={draw=inkgrey!70, dash pattern=on 2pt off 1.2pt, line width=.55pt, rounded corners=2.2pt},
  cio/paren/.style={anchor=west, inner sep=0pt, font=\large\bfseries\sffamily},
  cio/lab/.style={anchor=base, inner sep=0pt, text=inkgrey},
  cio/arr/.style={-{Latex[length=1.5mm]}, inkgrey!80, line width=.6pt},
}
\newcommand{\cioBeads}[5]{%
  \foreach \k in {1,...,#2} {%
    \pgfmathtruncatemacro{\p}{#4-(#4-#5)*(\k-1)/max(#2-1,1)}%
    \pgfmathtruncatemacro{\q}{\p/5}%
    \node[cio/bead, draw=#3!\p, fill=#3!\q] at ($(#1)+({(\k-.5)*.38cm},0)$) {};
  }}
\newcommand{\cioHead}[7]{%
  \coordinate (#1-ax) at (#2,#3);
  \coordinate (#1-bl) at ($(#1-ax)+(0,-2.7pt)$);
  \node[qglyph, text=#4] (#1-q) at (#1-bl) {#5};
  \node[cio/paren, text=#4] (#1-o) at ($(#1-q.east |- #1-ax)+(.6pt,0)$) {(};
  \node[cio/state, draw=#6, fill=#7] (#1-s) at ($(#1-o.east)+(1.6pt,0)$) {};
  \node[qglyph, text=#4] (#1-m) at ($(#1-s.east |- #1-bl)+(.8pt,0)$) {,};}
\newcommand{\cioSlowTail}[3]{%
  \node[cio/cap, draw=qcdark, minimum width={8*.38cm+.04cm}] (#1-k) at ($(#1-m.east |- #1-ax)+(2pt,0)$) {};
  \coordinate (#1-k0) at ($(#1-k.west)+(.02cm,0)$);
  \cioBeads{#1-k0}{8}{qccol}{#2}{#3}
  \node[cio/paren, text=qcdark] (#1-e) at ($(#1-k.east)+(1.2pt,0)$) {)};}
\newcommand{\cioFastTail}[4]{%
  \node[cio/cap, draw=fqcdark, minimum width={9*.38cm+.04cm}] (#1-k) at ($(#1-m.east |- #1-ax)+(2pt,0)$) {};
  \coordinate (#1-x0) at ($(#1-k.west)+(.02cm,0)$);
  \coordinate (#1-x) at ($(#1-x0)+(2*.38cm,0)$);
  \coordinate (#1-c) at ($(#1-x0)+(4.5*.38cm,0)$);
  \coordinate (#1-a0) at ($(#1-x0)+(5*.38cm,0)$);
  \coordinate (#1-a) at ($(#1-x0)+(7*.38cm,0)$);
  \ifnum#2=1 \cioBeads{#1-x0}{4}{qccol}{68}{44}%
  \else \draw[cio/void] ($(#1-x0)+(.03cm,-.16cm)$) rectangle ($(#1-x0)+(4*.38cm-.03cm,.16cm)$);\fi
  \node[cio/flag] at (#1-c) {#2};
  \cioBeads{#1-a0}{4}{fqccol}{#3}{#4}
  \node[cio/paren, text=fqcdark] (#1-e) at ($(#1-k.east)+(1.2pt,0)$) {)};}
\newcommand{\FigCriticIO}{%
\begin{figure}[htbp]
\centering
\iflatexml\includegraphics[width=369.8pt]{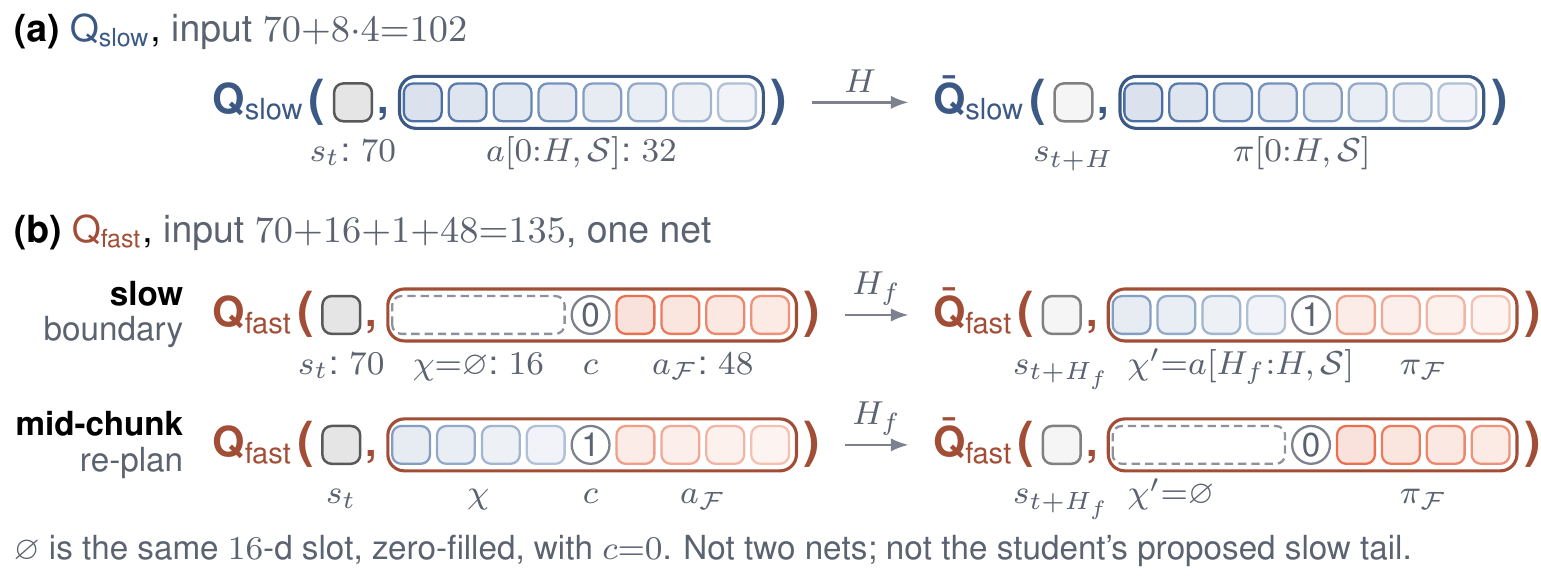}\else\begin{tikzpicture}[x=1cm, y=1cm, font=\fontsize{8}{9.5}\selectfont\sffamily]
  \node[anchor=west, font=\footnotesize\sffamily] at (0,4.4)
    {\textbf{(a)} {\color{qcdark}Q\textsubscript{slow}}, {\color{inkgrey}input $70{+}8{\cdot}4{=}102$}};
  \cioHead{so}{1.8}{3.8}{qcdark}{Q\textsubscript{\mdseries\scriptsize slow}}{black!65}{black!10}
  \cioSlowTail{so}{100}{44}
  \cioHead{st}{7.9}{3.8}{qcdark}{\={Q}\textsubscript{\mdseries\scriptsize slow}}{black!50}{black!4}
  \cioSlowTail{st}{100}{44}
  \draw[cio/arr] ($(so-e.east)+(.2cm,0)$) -- node[above, inner sep=2pt, text=inkgrey] {$H$} ($(st-q.west |- so-ax)+(-.2cm,0)$);
  \node[cio/lab] at ($(so-s)+(0,-.5cm)$) {$s_t$: $70$};
  \node[cio/lab] at ($(so-k)+(0,-.5cm)$) {$a[0{:}H,\mathcal{S}]$: $32$};
  \node[cio/lab] at ($(st-s)+(0,-.5cm)$) {$s_{t+H}$};
  \node[cio/lab] at ($(st-k)+(0,-.5cm)$) {$\pi[0{:}H,\mathcal{S}]$};

  \node[anchor=west, font=\footnotesize\sffamily] at (0,2.7)
    {\textbf{(b)} {\color{fqcdark}Q\textsubscript{fast}}, {\color{inkgrey}input $70{+}16{+}1{+}48{=}135$, one net}};
  \node[anchor=east, align=right, inner xsep=1pt] at (1.6,2) {\textbf{slow}\\[-1pt]{\color{inkgrey}boundary}};
  \cioHead{bo}{1.8}{2}{fqcdark}{Q\textsubscript{\mdseries\scriptsize fast}}{black!65}{black!10}
  \cioFastTail{bo}{0}{100}{76}
  \cioHead{bt}{7.9}{2}{fqcdark}{\={Q}\textsubscript{\mdseries\scriptsize fast}}{black!50}{black!4}
  \cioFastTail{bt}{1}{68}{44}
  \draw[cio/arr] ($(bo-e.east)+(.2cm,0)$) -- node[above, inner sep=2pt, text=inkgrey] {$H_f$} ($(bt-q.west |- bo-ax)+(-.2cm,0)$);
  \node[cio/lab] at ($(bo-s)+(0,-.5cm)$) {$s_t$: $70$};
  \node[cio/lab] at ($(bo-x)+(0,-.5cm)$) {$\chi{=}\varnothing$: $16$};
  \node[cio/lab] at ($(bo-c)+(0,-.5cm)$) {$c$};
  \node[cio/lab] at ($(bo-a)+(0,-.5cm)$) {$a_{\mathcal{F}}$: $48$};
  \node[cio/lab] at ($(bt-s)+(0,-.5cm)$) {$s_{t+H_f}$};
  \node[cio/lab, anchor=base west] at ($(bt-x0)+(.15cm,-.5cm)$) {$\chi'{=}a[H_f{:}H,\mathcal{S}]$};
  \node[cio/lab] at ($(bt-a)+(0,-.5cm)$) {$\pi_{\mathcal{F}}$};
  \node[anchor=east, align=right, inner xsep=1pt] at (1.6,.9) {\textbf{mid-chunk}\\[-1pt]{\color{inkgrey}re-plan}};
  \cioHead{mo}{1.8}{.9}{fqcdark}{Q\textsubscript{\mdseries\scriptsize fast}}{black!65}{black!10}
  \cioFastTail{mo}{1}{68}{44}
  \cioHead{mt}{7.9}{.9}{fqcdark}{\={Q}\textsubscript{\mdseries\scriptsize fast}}{black!50}{black!4}
  \cioFastTail{mt}{0}{100}{76}
  \draw[cio/arr] ($(mo-e.east)+(.2cm,0)$) -- node[above, inner sep=2pt, text=inkgrey] {$H_f$} ($(mt-q.west |- mo-ax)+(-.2cm,0)$);
  \node[cio/lab] at ($(mo-s)+(0,-.5cm)$) {$s_t$};
  \node[cio/lab] at ($(mo-x)+(0,-.5cm)$) {$\chi$};
  \node[cio/lab] at ($(mo-c)+(0,-.5cm)$) {$c$};
  \node[cio/lab] at ($(mo-a)+(0,-.5cm)$) {$a_{\mathcal{F}}$};
  \node[cio/lab] at ($(mt-s)+(0,-.5cm)$) {$s_{t+H_f}$};
  \node[cio/lab, anchor=base west] at ($(mt-x0)+(.15cm,-.5cm)$) {$\chi'{=}\varnothing$};
  \node[cio/lab] at ($(mt-a)+(0,-.5cm)$) {$\pi_{\mathcal{F}}$};

  \node[anchor=west, text=inkgrey] at (0,0)
    {$\varnothing$ is the same $16$-d slot, zero-filled, with $c{=}0$.
     Not two nets; not the student's proposed slow tail.};
\end{tikzpicture}\fi
\caption{\textbf{What each critic receives, including the $t{+}\Delta$
bootstrap.} Same capsule language as Figure~\ref{fig:threeway}: each bead is
one timestep. The released Q-chunking MLP concatenates $s$ with a flattened
action vector; factoring is a choice of which slice to hand it.
$Q_{\mathrm{slow}}$ reads the slow factor over $H$ ($70{+}32{=}102$).
$Q_{\mathrm{fast}}$ always reads a fixed $70{+}16{+}1{+}48{=}135$ vector:
$\chi{=}a[H_f{:}H,\mathcal{S}]$ is a $4{\times}4$ slot, $c\in\{0,1\}$ marks
whether that slot is committed, and $a_{\mathcal{F}}$ is the $H_f$-step fast
block. At a slow boundary $\chi{=}\varnothing$ is zeros and $c{=}0$; the
target fills $\chi'$ with the committed slow tail. At a mid-chunk replan the
slots swap. One network, one width.}
\label{fig:criticio}
\end{figure}}

\tikzset{
  qbead/.style={rectangle, rounded corners=2.6pt, inner sep=0pt, line width=.55pt, minimum size=.42cm},
  qcap/.style={rounded corners=4.6pt, line width=.75pt, fill=white},
  qstate/.style={rectangle, rounded corners=2.5pt, inner sep=0pt, minimum size=.38cm, line width=.6pt},
  qghost/.style={qstate, draw=black!12, fill=black!2, line width=.45pt},
  qtime/.style={inner sep=.8pt, text=inkgrey, fill=white},
  qglyph/.style={anchor=base west, inner sep=0pt, font=\normalsize\bfseries\sffamily},
  mstate/.style={rectangle, rounded corners=1.1pt, inner sep=0pt, minimum size=.18cm, line width=.45pt, anchor=west},
  mcap/.style={rectangle, rounded corners=1.8pt, inner sep=0pt, minimum height=.2cm, line width=.5pt, fill=white, anchor=west},
  mbead/.style={rectangle, rounded corners=.7pt, inner sep=0pt, minimum size=.12cm, line width=.35pt},
}
\newcommand{\QBeads}[7]{%
  \foreach \k in {1,...,#3} {%
    \pgfmathsetmacro{\cx}{#1+(\k-.5)*#4}%
    \pgfmathtruncatemacro{\p}{#6-(#6-#7)*(\k-1)/max(#3-1,1)}%
    \pgfmathtruncatemacro{\q}{\p/5}%
    \node[qbead, draw=#5!\p, fill=#5!\q] at (\cx,#2) {};
  }%
}
\newcommand{\HArrow}[4]{%
  \draw[#4, line width=.55pt, fill=white, line join=round]
    ($(#1,#2)+(-1.2pt,0)$) -- ($(#1,#3)!.11cm!(#1,#2)+(-1.2pt,0)$)
    -- ($(#1,#3)!.11cm!(#1,#2)+(-3pt,0)$) -- (#1,#3)
    -- ($(#1,#3)!.11cm!(#1,#2)+(3pt,0)$) -- ($(#1,#3)!.11cm!(#1,#2)+(1.2pt,0)$)
    -- ($(#1,#2)+(1.2pt,0)$) -- cycle;
}
\newcommand{\QOpen}[2]{%
  \coordinate (bl) at (0,0); \coordinate (ax) at (0,2.7pt);
  \node[qglyph, text=#1] (q0) at (bl) {Q\textsubscript{\mdseries\scriptsize #2}(};}

\newcommand{\QPunct}[4]{%
  \node[qglyph, text=#3] (#1) at ($(#2.east |- bl)+(.8pt,0)$) {#4};}

\newsavebox{\FQCiconSlow}
\newsavebox{\FQCiconFastA}
\newsavebox{\FQCiconFastB}

\newcommand{\FigOGBench}{%
\begin{figure}[htbp]
\centering
{\sffamily\colorlet{qccol}{dOne}\colorlet{ablcol}{dAdd}%
\begin{tabular}{@{}c@{}}
{\scriptsize
  \textcolor{qccol}{\rule[.3pt]{.62em}{.62em}}~\textcolor{dOneInk}{QC}
  \hspace{0.8em}
  \textcolor{ablcol}{\rule[.3pt]{.62em}{.62em}}~\textcolor{dAdd!80!black}{factored (FQC$_{\mathrm{add}}$)}}\\[3pt]
\iflatexml\includegraphics[width=355.4pt]{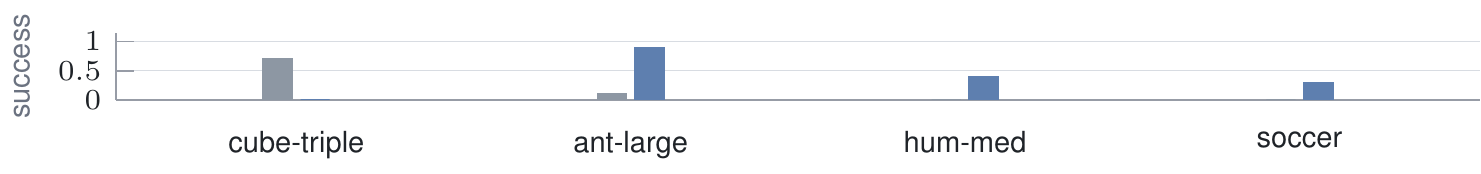}\else\begin{tikzpicture}
\begin{axis}[
  width=0.94\linewidth, height=2.15cm,
  ybar, bar width=7.0pt, ymin=0, ymax=1.15,
  enlarge x limits=0.18,
  symbolic x coords={ct,al,hm,sa},
  xtick={ct,al,hm,sa},
  xticklabels={cube-triple, ant-large, hum-med, soccer},
  x tick label style={font=\scriptsize, anchor=north},
  ytick={0,0.5,1.0},
  ylabel={success}, ylabel style={font=\scriptsize},
  y tick label style={font=\scriptsize},
  ymajorgrids, grid style={dRule, line width=.35pt}, axis lines*=left,
  axis line style={dMute!70, line width=.4pt}, tick style={dMute!70, line width=.4pt}, xtick style={draw=none},
  tick label style={text=dInk}, ylabel style={font=\scriptsize, text=dMute},
]
\addplot[fill=qccol, draw=qccol] coordinates {(ct,0.7)(al,0.1)(hm,0.0)(sa,0.0)};
\addplot[fill=ablcol, draw=ablcol] coordinates {(ct,0.0)(al,0.9)(hm,0.4)(sa,0.3)};
\end{axis}
\end{tikzpicture}\fi
\end{tabular}%
}
\caption{\textbf{OGBench, the tasks that move.} Official $500$K${+}$ $500$K,
\textbf{one seed}, last $10$-episode evaluation at $1$M
\citep{park2025ogbench}. Both arms use the suite default $H{=}5$
($H_f{=}2$); we plot only these two because they are the pair that is
horizon-matched. The $\chi$-conditioned agent cannot be compared here: its
two-phase backup requires $H{=}2H_f$, so it would run at $H{=}4$, and the paper
clamp is invalid on OGBench's dense negative returns. Jointly saturated and
jointly floored tasks of the $19$-task matrix are omitted. At ten episodes the
resolution is $0.1$, so this is a generality probe, not a measurement: read the
direction, not the values. QC keeps \texttt{cube-triple}; the factored value
model wins the three navigation tasks.}
\label{fig:ogbench}
\end{figure}}

\colorlet{qcslate}{black!62}
\colorlet{qcslatelt}{black!40}
\definecolor{dInk}{HTML}{1F2328}%
\definecolor{dMute}{HTML}{6B7280}%
\definecolor{dRule}{HTML}{D8DCE2}%
\definecolor{dTrack}{HTML}{EDF0F3}%
\definecolor{dFQC}{HTML}{E8704F}%
\definecolor{dFQCink}{HTML}{C5512F}%
\definecolor{dOne}{HTML}{8D97A3}%
\definecolor{dOneInk}{HTML}{5A6470}%
\definecolor{dWeak}{HTML}{B3BAC3}%
\definecolor{dCal}{HTML}{97A0AB}%
\definecolor{dAdd}{HTML}{5E7FAF}%
\tikzset{
  dval/.style={font=\fontsize{7}{8}\selectfont\sffamily\bfseries, text=dInk, inner sep=0pt},
  dsub/.style={font=\fontsize{5.6}{6.5}\selectfont\sffamily, text=dMute, inner sep=0pt},
  dlab/.style={font=\fontsize{7}{8}\selectfont\sffamily, text=dInk, inner sep=0pt},
  dhead/.style={font=\fontsize{7.5}{9}\selectfont\sffamily\bfseries, text=dInk, inner sep=0pt},
  dtick/.style={font=\fontsize{6}{7}\selectfont\sffamily, text=dMute, inner sep=0pt},
  dhollow/.style={circle, draw=#1, fill=white, line width=.95pt, inner sep=0pt, minimum size=.165cm},
  dsolid/.style={circle, draw=#1, fill=#1, line width=.95pt, inner sep=0pt, minimum size=.165cm},
  dpill/.style={rounded corners=2.6pt, fill=#1, text=white, font=\fontsize{6}{7}\selectfont\sffamily\bfseries, inner xsep=3pt, inner ysep=1.6pt},
}
\tikzset{
  mstateL/.style={rectangle, rounded corners=1.3pt, inner sep=0pt, minimum size=.21cm, line width=.5pt, anchor=west},
  mcapL/.style={rectangle, rounded corners=2.1pt, inner sep=0pt, minimum height=.24cm, line width=.55pt, fill=white, anchor=west},
  mbeadL/.style={rectangle, rounded corners=.8pt, inner sep=0pt, minimum size=.14cm, line width=.38pt},
  tstate/.style={rectangle, rounded corners=2.6pt, inner sep=0pt, minimum size=.42cm, line width=.6pt},
  tghost/.style={tstate, draw=black!30, fill=black!3, line width=.45pt},
  tnext/.style={tstate, draw=black!50, fill=white, dash pattern=on 1.6pt off 1.2pt, line width=.5pt},
}
\newcommand{\QStateL}[4]{%
  \node[mstateL, draw=#3, fill=#4] (#1) at ($(#2.east |- ax)+(1.2pt,0)$) {};}
\newcommand{\QChunkL}[7]{%
  \node[mcapL, draw=#7, minimum width={#3*.165cm+3pt}] (#1) at ($(#2.east |- ax)+(2.2pt,0)$) {};
  \foreach \k in {1,...,#3} {%
    \pgfmathtruncatemacro{\p}{#5-(#5-#6)*(\k-1)/max(#3-1,1)}%
    \pgfmathtruncatemacro{\q}{\p/5}%
    \node[mbeadL, draw=#4!\p, fill=#4!\q] at ($(#1.west)+({1.5pt+(\k-.5)*.165cm},0)$) {};
  }}
\newcommand{\QPairL}[9]{%
  \node[mcapL, draw=fqcdark, minimum height=.4cm, minimum width={#3*.165cm+3pt}] (#1) at ($(#2.east |- ax)+(2.2pt,0)$) {};
  \foreach \k in {1,...,#3} {%
    \pgfmathtruncatemacro{\p}{#5-(#5-#6)*(\k-1)/max(#3-1,1)}%
    \pgfmathtruncatemacro{\q}{\p/5}%
    \node[mbeadL, draw=#4!\p, fill=#4!\q] at ($(#1.west)+({1.5pt+(\k-.5)*.165cm},2.5pt)$) {};
    \pgfmathtruncatemacro{\p}{#8-(#8-#9)*(\k-1)/max(#3-1,1)}%
    \pgfmathtruncatemacro{\q}{\p/5}%
    \node[mbeadL, draw=#7!\p, fill=#7!\q] at ($(#1.west)+({1.5pt+(\k-.5)*.165cm},-2.5pt)$) {};
  }}
\newcommand{\QPairEmptyL}[6]{%
  \node[mcapL, draw=fqcdark, minimum height=.4cm, minimum width={#3*.165cm+3pt}] (#1) at ($(#2.east |- ax)+(2.2pt,0)$) {};
  \draw[inkgrey!70, dash pattern=on 1.4pt off 1pt, line width=.38pt, rounded corners=.8pt]
    ($(#1.west)+(1.5pt,2.5pt)+(.02cm,-.065cm)$) rectangle ($(#1.west)+({1.5pt+#3*.165cm},2.5pt)+(-.02cm,.065cm)$);
  \foreach \k in {1,...,#3} {%
    \pgfmathtruncatemacro{\p}{#5-(#5-#6)*(\k-1)/max(#3-1,1)}%
    \pgfmathtruncatemacro{\q}{\p/5}%
    \node[mbeadL, draw=#4!\p, fill=#4!\q] at ($(#1.west)+({1.5pt+(\k-.5)*.165cm},-2.5pt)$) {};
  }}

\newcommand{\FigTeaser}{%
\begin{figure}[!hb]
\centering
\sbox{\FQCiconSlow}{\iflatexml\includegraphics[width=84.7pt]{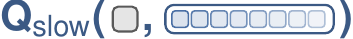}\else\begin{tikzpicture}[baseline=(bl)]
    \QOpen{qcdark}{slow}
    \QStateL{q1}{q0}{black!65}{black!10}
    \QPunct{q2}{q1}{qcdark}{,}
    \QChunkL{q3}{q2}{8}{qccol}{100}{44}{qcdark}
    \QPunct{q4}{q3}{qcdark}{)}
  \end{tikzpicture}\fi}%
\sbox{\FQCiconFastA}{\iflatexml\includegraphics[width=63.2pt]{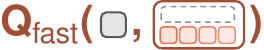}\else\begin{tikzpicture}[baseline=(bl)]
    \QOpen{fqcdark}{fast}
    \QStateL{q1}{q0}{black!65}{black!10}
    \QPunct{q2}{q1}{fqcdark}{,}
    \QPairEmptyL{q3}{q2}{4}{fqccol}{100}{76}
    \QPunct{q4}{q3}{fqcdark}{)}
  \end{tikzpicture}\fi}%
\sbox{\FQCiconFastB}{\iflatexml\includegraphics[width=63.2pt]{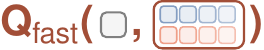}\else\begin{tikzpicture}[baseline=(bl)]
    \QOpen{fqcdark}{fast}
    \QStateL{q1}{q0}{black!50}{black!4}
    \QPunct{q2}{q1}{fqcdark}{,}
    \QPairL{q3}{q2}{4}{qccol}{68}{44}{fqccol}{68}{44}
    \QPunct{q4}{q3}{fqcdark}{)}
  \end{tikzpicture}\fi}%
\iflatexml\includegraphics[width=370.1pt]{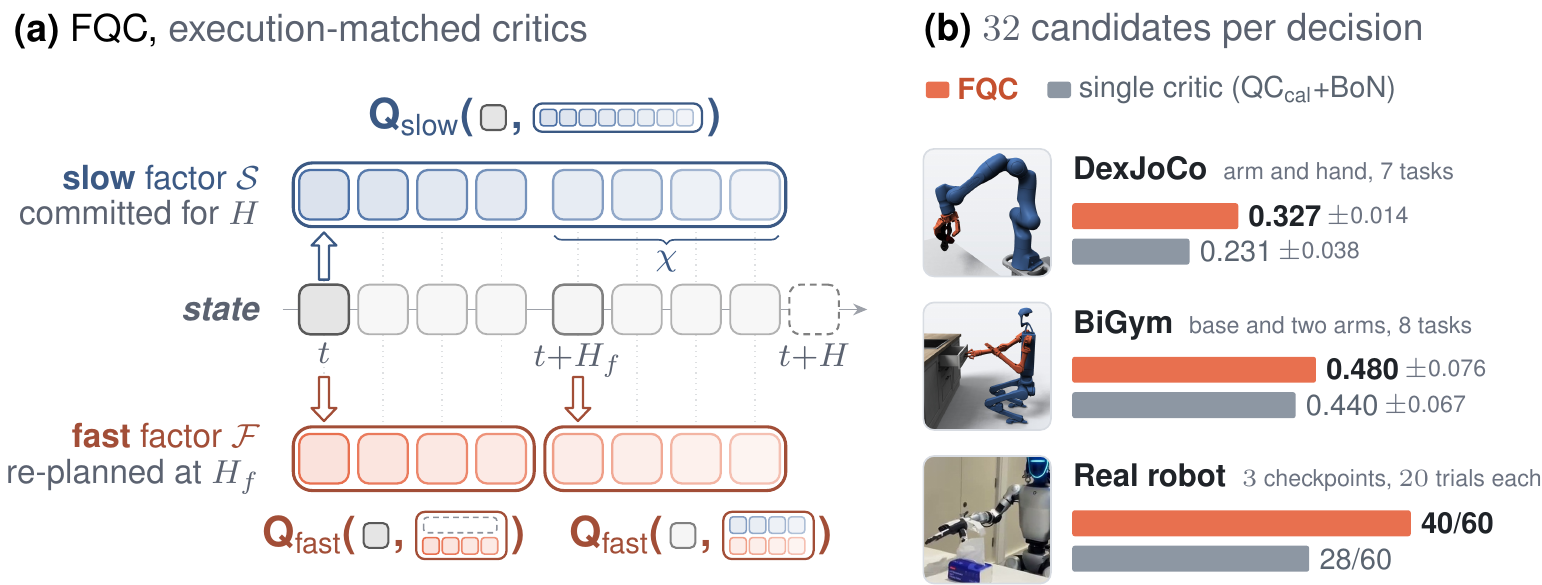}\else\begin{tikzpicture}[x=.25cm, y=.133cm, font=\fontsize{8}{9.5}\selectfont\sffamily]
  \node[anchor=west, font=\footnotesize\sffamily] at (0,43) {\textbf{(a)} FQC, {\color{inkgrey}execution-matched critics}};
  \node[anchor=east, align=right, inner xsep=1pt] at (9,32.6) {\textcolor{qcdark}{\textbf{slow} factor $\mathcal{S}$}\\[-1pt]\textcolor{inkgrey}{committed for $H$}};
  \node[anchor=east, inner xsep=1pt, text=inkgrey] at (9,25.3) {\textbf{\textit{state}}};
  \node[anchor=east, align=right, inner xsep=1pt] at (9,15.8) {\textcolor{fqcdark}{\textbf{fast} factor $\mathcal{F}$}\\[-1pt]\textcolor{inkgrey}{re-planned at $H_f$}};
  \foreach \x in {11,13,15,17,19.6,21.6,23.6,25.6} {\draw[inkgrey!20, line width=.3pt, densely dotted] (\x,14) -- (\x,34.4);}
  \draw[inkgrey!60, line width=.45pt, -{Stealth[length=3.4pt, width=2.8pt]}] (9.6,25.3) -- (29.4,25.3);
  \draw[qcap, draw=qcdark] ($(10,32.6)+(-.01cm,-.27cm)$) rectangle ($(26.6,32.6)+(.01cm,.27cm)$);
  \draw[qcap, draw=fqcdark] ($(10,15.8)+(-.01cm,-.27cm)$) rectangle ($(18,15.8)+(.03cm,.27cm)$);
  \draw[qcap, draw=fqcdark] ($(18.6,15.8)+(-.03cm,-.27cm)$) rectangle ($(26.6,15.8)+(.01cm,.27cm)$);
  \QBeads{10}{32.6}{4}{2}{qccol}{100}{76}
  \QBeads{18.6}{32.6}{4}{2}{qccol}{68}{44}
  \QBeads{10}{15.8}{4}{2}{fqccol}{100}{76}
  \QBeads{18.6}{15.8}{4}{2}{fqccol}{68}{44}
  \foreach \x in {13,15,17,21.6,23.6,25.6} {\node[tghost] at (\x,25.3) {};}
  \node[tstate, draw=black!65, fill=black!10] at (11,25.3) {};
  \node[tstate, draw=black!50, fill=black!4] at (19.6,25.3) {};
  \node[tnext] at (27.6,25.3) {};
  \node[qtime, anchor=north] at (11,23.4) {$t$};
  \node[qtime, anchor=north] at (19.6,23.4) {$t{+}H_f$};
  \node[qtime, anchor=north] at (27.6,23.4) {$t{+}H$};
  \HArrow{11}{27.2}{30.2}{qcdark}
  \HArrow{11}{21}{18.2}{fqcdark}
  \HArrow{19.6}{21}{18.2}{fqcdark}
  \draw[decorate, decoration={brace, mirror, amplitude=2pt}, qcdark, line width=.4pt] (18.8,30) -- (26.4,30);
  \node[anchor=north, inner sep=1pt, qcdark] at (22.6,29.3) {$\chi$};
  \node[inner sep=0pt, anchor=base] at (18.3,36.8) {\usebox{\FQCiconSlow}};
  \node[inner sep=0pt, anchor=base] at (13.2,10.2) {\usebox{\FQCiconFastA}};
  \node[inner sep=0pt, anchor=base] at (23.6,10.2) {\usebox{\FQCiconFastB}};
  \begin{scope}[shift={(31.3,6.5)}, x=1cm, y=1cm]
    \node[anchor=west, font=\footnotesize\sffamily, inner sep=0pt] at (0,4.86) {\textbf{(b)} {\color{inkgrey}$32$ candidates per decision}};
    \fill[dFQC, rounded corners=.7pt] (.02,4.29) rectangle +(.2,.14);
    \node[dlab, anchor=west, font=\fontsize{7}{8}\selectfont\sffamily\bfseries, text=dFQCink] at (.28,4.36) {FQC};
    \fill[dOne, rounded corners=.7pt] (1.05,4.29) rectangle +(.2,.14);
    \node[dlab, anchor=west, text=dOneInk] at (1.31,4.36) {single critic (QC\textsubscript{cal}+BoN)};
    \newcommand{\TThumb}[4]{%
      \begin{scope}
        \clip[rounded corners=2.6pt] (0,##1) rectangle (1.08,{##1+1.08});
        \node[anchor=south west, inner sep=0pt] at (0,##1) {\includegraphics[width=1.08cm, height=1.08cm]{##2}};
      \end{scope}
      \draw[dRule, line width=.4pt, rounded corners=2.6pt] (0,##1) rectangle (1.08,{##1+1.08});
      \node[dhead, anchor=base west] (tt) at (1.26,{##1+.82}) {##3};
      \node[dsub, anchor=base west] at ($(tt.base east)+(.12,0)$) {##4};}
    \newcommand{\TBars}[7]{%
      \fill[dFQC, rounded corners=.6pt] (1.26,{##1+.4}) rectangle ({1.26+4.3*##2},{##1+.62});
      \node[dval, anchor=west] (va) at ({1.34+4.3*##2},{##1+.51}) {##3};
      \node[dsub, anchor=west] at ($(va.east)+(.03,-.005)$) {##4};
      \fill[dOne, rounded corners=.6pt] (1.26,{##1+.1}) rectangle ({1.26+4.3*##5},{##1+.32});
      \node[dval, anchor=west, font=\fontsize{7}{8}\selectfont\sffamily, text=dOneInk] (vb) at ({1.34+4.3*##5},{##1+.21}) {##6};
      \node[dsub, anchor=west] at ($(vb.east)+(.03,-.005)$) {##7};}
    \TThumb{2.78}{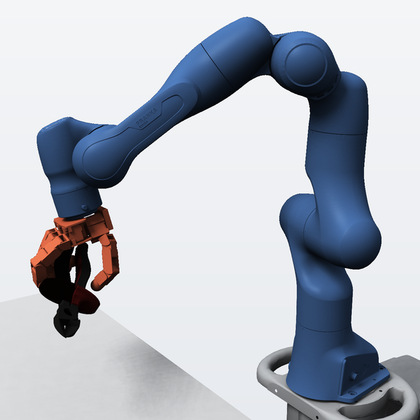}{DexJoCo}{arm and hand, 7 tasks}
    \TBars{2.78}{.3270}{0.327}{$\pm$0.014}{.2310}{0.231}{$\pm$0.038}
    \TThumb{1.48}{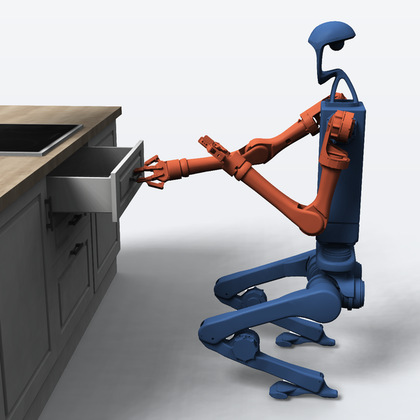}{BiGym}{base and two arms, 8 tasks}
    \TBars{1.48}{.4800}{0.480}{$\pm$0.076}{.4400}{0.440}{$\pm$0.067}
    \TThumb{.18}{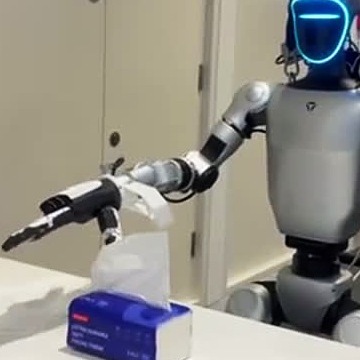}{Real robot}{$3$ checkpoints, $20$ trials each}
    \TBars{.18}{.6667}{40/60}{}{.4667}{28/60}{}
  \end{scope}
\end{tikzpicture}\fi
\caption{\textbf{FQC gives each factor a critic that scores what that factor
executes.} (a)~$H{=}8$, $H_f{=}4$. Squares are states along time; the
state at $t$ plans both factors and the one at $t{+}H_f$ re-plans only the
fast factor (hollow arrows), so the slow factor stays committed until
$t{+}H$. Each critic is drawn next to the chunk it scores and bootstraps
where its factor next re-plans; at $t{+}H_f$ the fast critic also reads the
slow remainder $\chi$ (dashed: the empty slot at a slow boundary). (b)~FQC and
the single critic each rank $32$ candidates per decision. We show pooled
success (mean $\pm1$ s.d., five seeds) in simulation and total successes
across three robot checkpoints. Stills are tinted as in (a).}
\label{fig:threeway}
\end{figure}}

\pgfplotsset{hoaxcr/.style={
  scale only axis, clip=false,
  width=.33\linewidth, height=3.5cm,
  axis lines*=left, axis line style={line width=.4pt, inkgrey!65},
  tick style={line width=.4pt, inkgrey!65}, tick align=outside,
  major tick length=2pt,
  ymajorgrids, grid style={inkgrey!35, line width=.3pt},
  /pgf/number format/assume math mode=true,
  tick label style={font=\scriptsize\sffamily, text=black},
  yticklabel style={inner xsep=1pt},
  xlabel style={font=\scriptsize\sffamily, text=inkgrey, yshift=2pt},
  ylabel style={font=\scriptsize\sffamily, text=inkgrey, yshift=-3pt},
  every axis plot/.append style={line width=.75pt},
}}
\tikzset{endcr/.style={font=\scriptsize\sffamily, inner ysep=1pt, inner xsep=.5pt, anchor=west}, leadcr/.style={line width=.4pt}}
\newcommand{\DexHandoverAxis}[1]{%
\begin{axis}[hoaxcr,
  xmin=0, xmax=1500000, ymin=0, ymax=.5,
  xtick={0,500000,1000000,1500000}, xticklabels={0,500K,1M,1.5M}, scaled x ticks=false,
  ytick={0,.1,.2,.3,.4,.5},
  xlabel={training step}, ylabel={success rate},
]
\fill[inkgrey!12] (axis cs:0,0) rectangle (axis cs:500000,.5);
\node[font=\scriptsize\sffamily, text=inkgrey, anchor=north] at (axis cs:250000,.49) {offline};
\addplot[name path=qchi, draw=none, forget plot] coordinates {(100000,0.0770) (200000,0.0877) (300000,0.0931) (400000,0.0942) (500000,0.0832) (599968,0.0701) (699936,0.0925) (799904,0.1014) (899872,0.0942) (999840,0.0874) (1099808,0.0930) (1199776,0.0875) (1299744,0.0907) (1399712,0.0773) (1500000,0.0853)};
\addplot[name path=qclo, draw=none, forget plot] coordinates {(100000,0.0544) (200000,0.0799) (300000,0.0755) (400000,0.0830) (500000,0.0682) (599968,0.0451) (699936,0.0489) (799904,0.0824) (899872,0.0408) (999840,0.0746) (1099808,0.0608) (1199776,0.0845) (1299744,0.0721) (1399712,0.0669) (1500000,0.0489)};
\addplot[dWeak, fill opacity=.16, forget plot] fill between[of=qchi and qclo];
\addplot[name path=qcchi, draw=none, forget plot] coordinates {(100000,0.0749) (200000,0.0933) (300000,0.0993) (400000,0.0962) (500000,0.0921) (599968,0.0718) (699936,0.0793) (799904,0.0916) (899872,0.0959) (999840,0.1147) (1099808,0.1111) (1199776,0.1215) (1299744,0.1234) (1399712,0.1126) (1500000,0.1274)};
\addplot[name path=qcclo, draw=none, forget plot] coordinates {(100000,0.0617) (200000,0.0701) (300000,0.0869) (400000,0.0666) (500000,0.0727) (599968,0.0410) (699936,0.0469) (799904,0.0480) (899872,0.0521) (999840,0.0977) (1099808,0.0703) (1199776,0.1005) (1299744,0.0846) (1399712,0.0750) (1500000,0.0650)};
\addplot[dCal, fill opacity=.16, forget plot] fill between[of=qcchi and qcclo];
\addplot[name path=bonhi, draw=none, forget plot] coordinates {(100000,0.0057) (200000,0.0205) (300000,0.0883) (400000,0.0901) (500000,0.0941) (599968,0.1092) (699936,0.1449) (799904,0.1647) (899872,0.2177) (999840,0.1701) (1099808,0.2419) (1199776,0.2484) (1299744,0.2698) (1399712,0.2599) (1500000,0.2631)};
\addplot[name path=bonlo, draw=none, forget plot] coordinates {(100000,0.0015) (200000,0.0147) (300000,0.0665) (400000,0.0699) (500000,0.0787) (599968,0.0680) (699936,0.0931) (799904,0.1449) (899872,0.1361) (999840,0.1537) (1099808,0.1867) (1199776,0.1254) (1299744,0.1778) (1399712,0.2277) (1500000,0.1569)};
\addplot[dOne, fill opacity=.2, forget plot] fill between[of=bonhi and bonlo];
\ifthenelse{\equal{#1}{true}}{%
\addplot[name path=addhi, draw=none, forget plot] coordinates {(100000,0.0040) (200000,0.0275) (300000,0.0706) (400000,0.0663) (500000,0.0760) (599968,0.1083) (699936,0.1434) (799904,0.2073) (899872,0.2747) (999840,0.2792) (1099808,0.2997) (1199776,0.2966) (1299744,0.3048) (1399712,0.3170) (1500000,0.3386)};
\addplot[name path=addlo, draw=none, forget plot] coordinates {(100000,0.0000) (200000,0.0039) (300000,0.0498) (400000,0.0641) (500000,0.0578) (599968,0.0683) (699936,0.0962) (799904,0.1779) (899872,0.2067) (999840,0.2328) (1099808,0.2813) (1199776,0.2310) (1299744,0.2680) (1399712,0.2620) (1500000,0.2734)};
\addplot[dAdd, fill opacity=.14, forget plot] fill between[of=addhi and addlo];
}{}
\addplot[name path=fqchi, draw=none, forget plot] coordinates {(100000,0.0034) (200000,0.0203) (300000,0.0751) (400000,0.0822) (500000,0.1044) (599968,0.1297) (699936,0.2235) (799904,0.2745) (899872,0.2816) (999840,0.2734) (1099808,0.3092) (1199776,0.3184) (1299744,0.3332) (1399712,0.3508) (1500000,0.3626)};
\addplot[name path=fqclo, draw=none, forget plot] coordinates {(100000,0.0004) (200000,0.0121) (300000,0.0583) (400000,0.0620) (500000,0.0752) (599968,0.0879) (699936,0.1865) (799904,0.2159) (899872,0.2360) (999840,0.2462) (1099808,0.2712) (1199776,0.3030) (1299744,0.2796) (1399712,0.3092) (1500000,0.2984)};
\addplot[dFQC, fill opacity=.16, forget plot] fill between[of=fqchi and fqclo];
\addplot[dWeak, dashed, mark=*, mark indices={15}, mark size=1.1, mark options={solid}] coordinates {(100000,0.0657) (200000,0.0838) (300000,0.0843) (400000,0.0886) (500000,0.0757) (599968,0.0576) (699936,0.0707) (799904,0.0919) (899872,0.0674) (999840,0.0810) (1099808,0.0769) (1199776,0.0860) (1299744,0.0814) (1399712,0.0721) (1500000,0.0671)};
\addplot[dCal, densely dotted, line width=.95pt, mark=*, mark indices={15}, mark size=1.1, mark options={solid}] coordinates {(100000,0.068333) (200000,0.081667) (300000,0.093095) (400000,0.081429) (500000,0.082381) (599968,0.056429) (699936,0.063095) (799904,0.069762) (899872,0.074048) (999840,0.106190) (1099808,0.090714) (1199776,0.110952) (1299744,0.104048) (1399712,0.093810) (1500000,0.096190)};
\ifthenelse{\equal{#1}{true}}{%
\addplot[dAdd, dashdotted, line width=.9pt, mark=*, mark indices={15}, mark size=1.1, mark options={solid}] coordinates {(100000,0.0019) (200000,0.0157) (300000,0.0602) (400000,0.0652) (500000,0.0669) (599968,0.0883) (699936,0.1198) (799904,0.1926) (899872,0.2407) (999840,0.2560) (1099808,0.2905) (1199776,0.2638) (1299744,0.2864) (1399712,0.2895) (1500000,0.3060)};
}{}
\addplot[dOneInk, solid, line width=.95pt, mark=*, mark indices={15}, mark size=1.2, mark options={solid}] coordinates {(100000,0.0036) (200000,0.0176) (300000,0.0774) (400000,0.0800) (500000,0.0864) (599968,0.0886) (699936,0.1190) (799904,0.1548) (899872,0.1769) (999840,0.1619) (1099808,0.2143) (1199776,0.1869) (1299744,0.2238) (1399712,0.2438) (1500000,0.2100)};
\addplot[dFQCink, solid, line width=1.5pt, mark=*, mark indices={15}, mark size=1.5] coordinates {(100000,0.0019) (200000,0.0162) (300000,0.0667) (400000,0.0721) (500000,0.0898) (599968,0.1088) (699936,0.2050) (799904,0.2452) (899872,0.2588) (999840,0.2598) (1099808,0.2902) (1199776,0.3107) (1299744,0.3064) (1399712,0.3300) (1500000,0.3305)};
\draw[inkgrey!65, dashed, line width=.45pt] (axis cs:500000,0) -- (axis cs:500000,.5);
\node[font=\scriptsize\sffamily, text=inkgrey, anchor=north west, inner sep=1pt] at (axis cs:505000,.49) {handover};
\draw[leadcr, dFQCink] (axis cs:1500000,0.3305) -- (axis cs:1530000,0.3600);
\node[endcr, text=dFQCink, font=\scriptsize\sffamily\bfseries] at (axis cs:1534000,0.3600) {FQC {\mdseries$\Delta$+0.234}};
\ifthenelse{\equal{#1}{true}}{%
\draw[leadcr, dAdd] (axis cs:1500000,0.3060) -- (axis cs:1530000,0.2900);
\node[endcr, text=dAdd!85!black] at (axis cs:1534000,0.2900) {FQC\textsubscript{add}};
}{}
\draw[leadcr, dOneInk] (axis cs:1500000,0.2100) -- (axis cs:1530000,0.2100);
\node[endcr, text=dOneInk] at (axis cs:1534000,0.2100) {QC\textsubscript{cal}+BoN};
\draw[leadcr, dCal] (axis cs:1500000,0.0962) -- (axis cs:1530000,0.1250);
\node[endcr, text=dMute] at (axis cs:1534000,0.1250) {QC\textsubscript{cal}};
\draw[leadcr, dWeak] (axis cs:1500000,0.0671) -- (axis cs:1530000,0.0500);
\node[endcr, text=dMute] at (axis cs:1534000,0.0500) {QC $\Delta{-}$0.003};
\end{axis}}
\newcommand{\FigHandover}{%
\begin{figure}[t]
\centering
\begin{tabular}{@{}c@{\hspace{.2em}}c@{}}
\iflatexml\includegraphics[width=202.1pt]{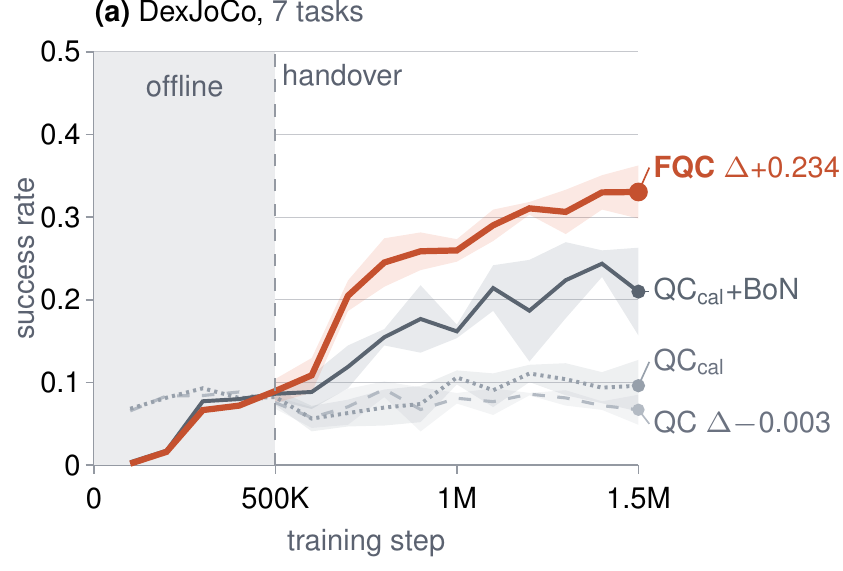}\else\begin{tikzpicture}
\DexHandoverAxis{false}
\node[font=\scriptsize\sffamily, anchor=south west, inner sep=0pt] at ($(current axis.north west)+(0,.2cm)$) {\textbf{(a)}~DexJoCo, {\color{inkgrey}7 tasks}};
\end{tikzpicture}\fi
&
\iflatexml\includegraphics[width=188.5pt]{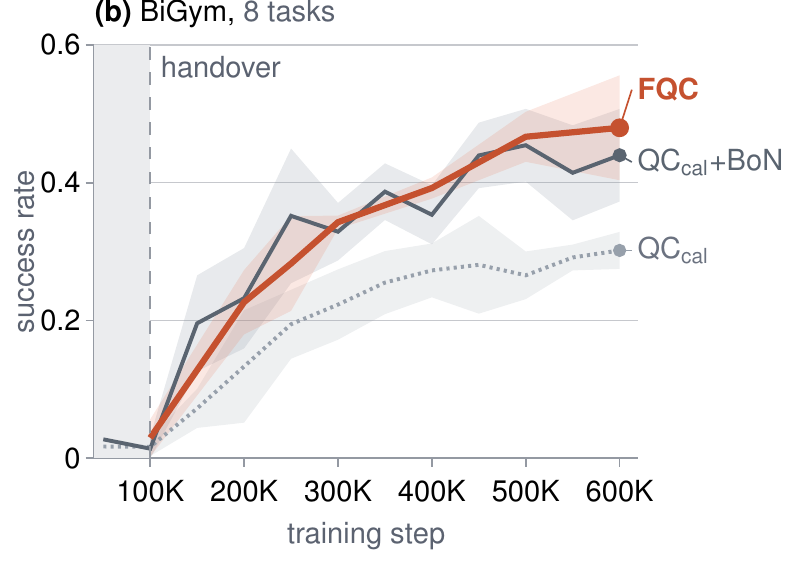}\else\begin{tikzpicture}
\begin{axis}[hoaxcr,
  xmin=40000, xmax=620000, ymin=0, ymax=.6,
  xtick={100000,200000,300000,400000,500000,600000},
  xticklabels={100K,200K,300K,400K,500K,600K}, scaled x ticks=false,
  ytick={0,.2,.4,.6},
  xlabel={training step}, ylabel={success rate},
]
\fill[inkgrey!12] (axis cs:40000,0) rectangle (axis cs:100000,.6);
\node[font=\scriptsize\sffamily, anchor=south west, inner sep=0pt, yshift=4pt] at (rel axis cs:0,1) {\textbf{(b)}~BiGym, {\color{inkgrey}8 tasks}};
\addplot[name path=bqchi, draw=none, forget plot] coordinates {(50000,0.0317) (100000,0.0300) (150000,0.1009) (200000,0.2150) (250000,0.2446) (300000,0.2742) (350000,0.3008) (400000,0.3118) (450000,0.3518) (500000,0.3002) (550000,0.3102) (600000,0.3286)};
\addplot[name path=bqclo, draw=none, forget plot] coordinates {(50000,0.0024) (100000,0.0033) (150000,0.0441) (200000,0.0517) (250000,0.1445) (300000,0.1721) (350000,0.2092) (400000,0.2336) (450000,0.2099) (500000,0.2310) (550000,0.2727) (600000,0.2749)};
\addplot[dCal, fill opacity=.16, forget plot] fill between[of=bqchi and bqclo];
\addplot[name path=bbonhi, draw=none, forget plot] coordinates {(50000,0.0494) (100000,0.0316) (150000,0.2656) (200000,0.3052) (250000,0.4496) (300000,0.3707) (350000,0.4281) (400000,0.3963) (450000,0.4872) (500000,0.5072) (550000,0.4833) (600000,0.5071)};
\addplot[name path=bbonlo, draw=none, forget plot] coordinates {(50000,0.0056) (100000,0.0000) (150000,0.1264) (200000,0.1595) (250000,0.2541) (300000,0.2871) (350000,0.3459) (400000,0.3106) (450000,0.3921) (500000,0.4016) (550000,0.3454) (600000,0.3727)};
\addplot[dOne, fill opacity=.2, forget plot] fill between[of=bbonhi and bbonlo];
\addplot[name path=bfqchi, draw=none, forget plot] coordinates {(100000,0.0567) (200000,0.2734) (250000,0.3515) (300000,0.3523) (400000,0.4077) (500000,0.5030) (600000,0.5559)};
\addplot[name path=bfqclo, draw=none, forget plot] coordinates {(100000,0.0024) (200000,0.1799) (250000,0.2139) (300000,0.3331) (400000,0.3769) (500000,0.4303) (600000,0.4036)};
\addplot[dFQC, fill opacity=.16, forget plot] fill between[of=bfqchi and bfqclo];
\addplot[dCal, densely dotted, line width=.95pt, mark=*, mark indices={12}, mark size=1.1, mark options={solid}] coordinates {(50000,0.0171) (100000,0.0167) (150000,0.0725) (200000,0.1333) (250000,0.1946) (300000,0.2231) (350000,0.2550) (400000,0.2727) (450000,0.2808) (500000,0.2656) (550000,0.2915) (600000,0.3017)};
\addplot[dOneInk, solid, line width=.95pt, mark=*, mark indices={12}, mark size=1.2, mark options={solid}] coordinates {(50000,0.0275) (100000,0.0140) (150000,0.1960) (200000,0.2324) (250000,0.3519) (300000,0.3289) (350000,0.3870) (400000,0.3535) (450000,0.4396) (500000,0.4544) (550000,0.4144) (600000,0.4399)};
\addplot[dFQCink, solid, line width=1.5pt, mark=*, mark indices={7}, mark size=1.5] coordinates {(100000,0.0296) (200000,0.2267) (250000,0.2827) (300000,0.3427) (400000,0.3923) (500000,0.4667) (600000,0.4797)};
\draw[inkgrey!65, dashed, line width=.45pt] (axis cs:100000,0) -- (axis cs:100000,.6);
\node[font=\scriptsize\sffamily, text=inkgrey, anchor=north west, inner sep=1pt] at (axis cs:106000,.59) {handover};
\draw[leadcr, dFQCink] (axis cs:600000,0.4797) -- (axis cs:613000,0.5350);
\node[endcr, text=dFQCink, font=\scriptsize\sffamily\bfseries] at (axis cs:616000,0.5350) {FQC};
\draw[leadcr, dOneInk] (axis cs:600000,0.4399) -- (axis cs:613000,0.4300);
\node[endcr, text=dOneInk] at (axis cs:616000,0.4300) {QC\textsubscript{cal}+BoN};
\draw[leadcr, dCal] (axis cs:600000,0.3017) -- (axis cs:613000,0.3017);
\node[endcr, text=dMute] at (axis cs:616000,0.3017) {QC\textsubscript{cal}};
\end{axis}
\end{tikzpicture}\fi
\end{tabular}
\caption{\textbf{The gap opens during online fine-tuning.} Pooled success
rate during training; grey: offline pre-training; dashed rule: the
handover; $\Delta$: change from the handover to the end. (a)~DexJoCo, seven
tasks, seeds $51001$--$51003$: every agent starts online from a comparable
offline checkpoint; QC and QC$_{\mathrm{cal}}$ are two batches of the same
clamped agent (FQC$_{\mathrm{add}}$ in Figure~\ref{fig:handoveradd}).
(b)~BiGym, eight-task pool, five seeds (three for FQC and
QC$_{\mathrm{cal}}$ before $600$K). $\pm1$ s.d.\ bands; per task in
Appendix~\ref{app:pertask}.}
\label{fig:handover}
\label{fig:dexmean}
\label{fig:bigymcurve}
\end{figure}}
\newcommand{\FigHandoverAdd}{%
\begin{figure}[h]
\centering
\iflatexml\includegraphics[width=202.1pt]{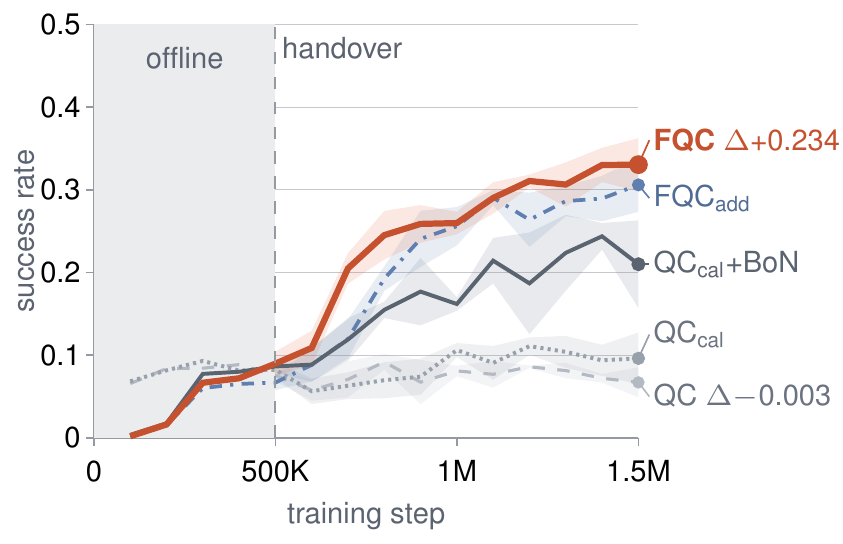}\else\begin{tikzpicture}
\DexHandoverAxis{true}
\end{tikzpicture}\fi
\caption{\textbf{Figure~\ref{fig:handover}(a) with FQC$_{\mathrm{add}}$.}
DexJoCo seven-task pool, seeds $51001$--$51003$, $\pm1$ s.d.\ bands. QC
leads for most of the offline phase (pooled $0.066$--$0.089$) while FQC is
still rising from $0.002$, and the two arrive at the handover
indistinguishable (FQC $0.090\pm0.015$, QC $0.076\pm0.008$).}
\label{fig:handoveradd}
\end{figure}}

\newcommand{\MBar}[5]{%
  \fill[dTrack, rounded corners=.6pt] (#1,{#2-#5/2}) rectangle ({#1+1.7},{#2+#5/2});
  \fill[#4, rounded corners=.6pt] (#1,{#2-#5/2}) rectangle ({#1+3.4*#3},{#2+#5/2});}
\newcommand{\MRow}[9]{%
  \node[dlab, anchor=west, #9] at (1.4,#1) {#2};
  \node[dsub, anchor=west, font=\fontsize{6}{7}\selectfont\sffamily] at (3.25,#1) {#3};
  \MBar{5.4}{#1}{#4}{#8}{.17}
  \node[dval, anchor=west, #9] at (7.2,#1) {#4};
  \node[dsub, anchor=west] at (7.83,{#1-.005}) {$\pm$#5};
  \MBar{9.7}{#1}{#6}{#8}{.17}
  \node[dval, anchor=west, #9] at (11.5,#1) {#6};
  \node[dsub, anchor=west] at (12.13,{#1-.005}) {$\pm$#7};}
\newcommand{\MGain}[4]{%
  \node[anchor=east, inner sep=0pt, font=\fontsize{6.6}{7.6}\selectfont\sffamily, #4] at (9.45,#1) {#2};
  \node[anchor=east, inner sep=0pt, font=\fontsize{6.6}{7.6}\selectfont\sffamily, #4] at (13.86,#1) {#3};}
\newcommand{\MPairRow}[9]{%
  \node[dlab, anchor=west] at (1.4,#1) {\textit{N}\,=\,#2};
  \MBar{5.4}{#1+.075}{#3}{dFQC}{.115}
  \MBar{5.4}{#1-.075}{#4}{dOne}{.115}
  \node[anchor=west, inner sep=0pt, font=\fontsize{6.2}{7.2}\selectfont\sffamily\bfseries, text=dInk] at (7.2,{#1+.08}) {#3};
  \node[anchor=west, inner sep=0pt, font=\fontsize{6.2}{7.2}\selectfont\sffamily, text=dOneInk] at (7.2,{#1-.1}) {#4};
  \node[anchor=east, inner sep=0pt, font=\fontsize{6.6}{7.6}\selectfont\sffamily#9, text=dFQCink] at (9.45,#1) {$+$#5};
  \MBar{9.7}{#1+.075}{#6}{dFQC}{.115}
  \MBar{9.7}{#1-.075}{#7}{dOne}{.115}
  \node[anchor=west, inner sep=0pt, font=\fontsize{6.2}{7.2}\selectfont\sffamily\bfseries, text=dInk] at (11.5,{#1+.08}) {#6};
  \node[anchor=west, inner sep=0pt, font=\fontsize{6.2}{7.2}\selectfont\sffamily, text=dOneInk] at (11.5,{#1-.1}) {#7};
  \node[anchor=east, inner sep=0pt, font=\fontsize{6.6}{7.6}\selectfont\sffamily, text=dFQCink] at (13.86,#1) {$+$#8};}
\newcommand{\FigMatch}{%
\begin{figure}[t]
\centering
\iflatexml\includegraphics[width=395.1pt]{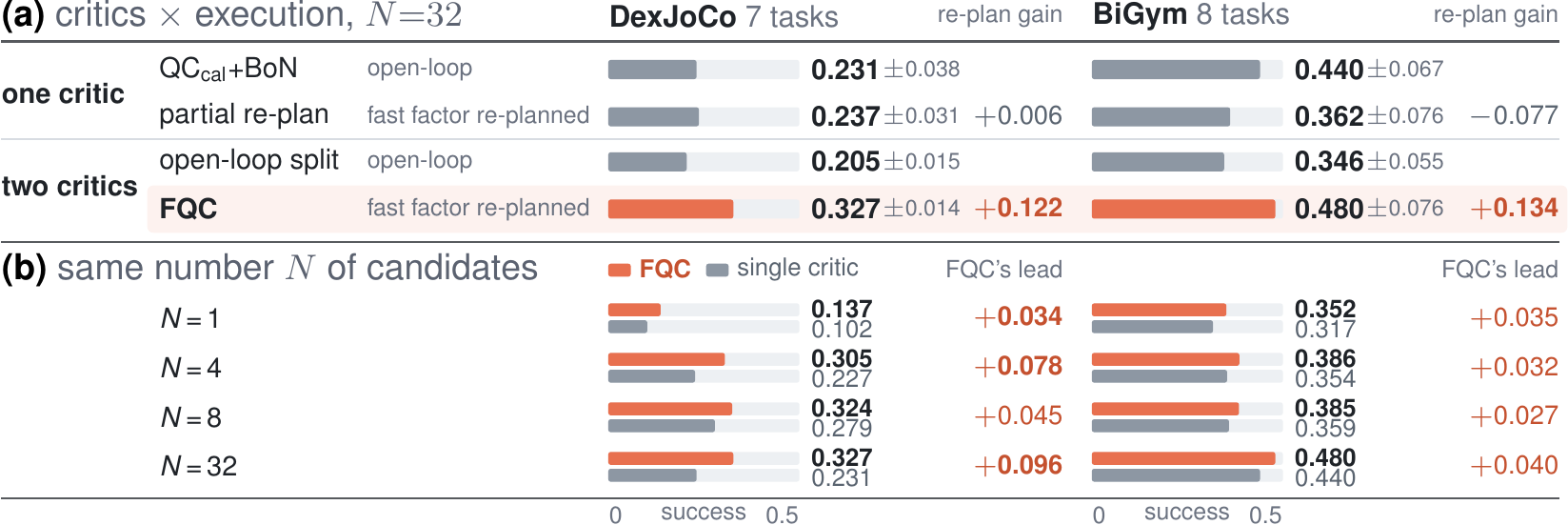}\else\begin{tikzpicture}[x=1cm, y=1cm]
  \node[anchor=west, inner sep=0pt, font=\footnotesize\sffamily] at (0,4.42) {\textbf{(a)} {\color{inkgrey}critics $\times$ execution, $N{=}32$}};
  \node[dhead, anchor=west] at (5.4,4.42) {DexJoCo \textcolor{dMute}{\mdseries 7 tasks}};
  \node[dhead, anchor=west] at (9.7,4.42) {BiGym \textcolor{dMute}{\mdseries 8 tasks}};
  \node[dtick, anchor=east] at (9.45,4.42) {re-plan gain};
  \node[dtick, anchor=east] at (13.86,4.42) {re-plan gain};
  \draw[dInk!75, line width=.55pt] (0,4.2) -- (13.86,4.2);
  \fill[dFQC!9, rounded corners=1.5pt] (1.3,2.5) rectangle (13.93,2.92);
  \node[dlab, anchor=west, font=\fontsize{7}{8}\selectfont\sffamily\bfseries] at (0,3.74) {one critic};
  \node[dlab, anchor=west, font=\fontsize{7}{8}\selectfont\sffamily\bfseries] at (0,2.92) {two critics};
  \MRow{3.95}{QC\textsubscript{cal}+BoN}{open-loop}{0.231}{0.038}{0.440}{0.067}{dOne}{}
  \MRow{3.53}{partial re-plan}{fast factor re-planned}{0.237}{0.031}{0.362}{0.076}{dOne}{}
  \MGain{3.53}{$+$0.006}{$-$0.077}{text=dOneInk}
  \draw[dRule, line width=.4pt] (0,3.33) -- (13.86,3.33);
  \MRow{3.13}{open-loop split}{open-loop}{0.205}{0.015}{0.346}{0.055}{dOne}{}
  \MRow{2.71}{FQC}{fast factor re-planned}{0.327}{0.014}{0.480}{0.076}{dFQC}{font=\fontsize{7}{8}\selectfont\sffamily\bfseries}
  \MGain{2.71}{$+$0.122}{$+$0.134}{text=dFQCink, font=\fontsize{6.6}{7.6}\selectfont\sffamily\bfseries}
  \draw[dInk!75, line width=.55pt] (0,2.42) -- (13.86,2.42);
  \node[anchor=west, inner sep=0pt, font=\footnotesize\sffamily] at (0,2.17) {\textbf{(b)} {\color{inkgrey}same number $N$ of candidates}};
  \fill[dFQC, rounded corners=.6pt] (5.4,2.11) rectangle +(.2,.115);
  \node[anchor=west, inner sep=0pt, font=\fontsize{6.2}{7.2}\selectfont\sffamily\bfseries, text=dFQCink] at (5.67,2.17) {FQC};
  \fill[dOne, rounded corners=.6pt] (6.27,2.11) rectangle +(.2,.115);
  \node[anchor=west, inner sep=0pt, font=\fontsize{6.2}{7.2}\selectfont\sffamily, text=dOneInk] at (6.54,2.17) {single critic};
  \node[dtick, anchor=east] at (9.45,2.17) {FQC's lead};
  \node[dtick, anchor=east] at (13.86,2.17) {FQC's lead};
  \MPairRow{1.74}{1}{0.137}{0.102}{0.034}{0.352}{0.317}{0.035}{\bfseries}
  \MPairRow{1.3}{4}{0.305}{0.227}{0.078}{0.386}{0.354}{0.032}{\bfseries}
  \MPairRow{.86}{8}{0.324}{0.279}{0.045}{0.385}{0.359}{0.027}{}
  \MPairRow{.42}{32}{0.327}{0.231}{0.096}{0.480}{0.440}{0.040}{\bfseries}
  \draw[dInk!75, line width=.55pt] (0,.14) -- (13.86,.14);
  \foreach \x in {5.4, 9.7} {%
    \node[dtick, anchor=north west] at (\x,.07) {0};
    \node[dtick, anchor=north east] at ({\x+1.7},.07) {0.5};
    \node[dtick, anchor=north] at ({\x+.85},.07) {success};}
\end{tikzpicture}\fi
\caption{\textbf{Value learning must follow execution.} Pooled success.
(a)~The four designs cross one or two critics with executing the whole
chunk open-loop or re-planning the fast factor at $H_f$; all share the
actor, the value clamp, and the ranking of $32$ candidates (mean $\pm$
s.d., five seeds). Re-planning pays off only with two critics; the
difference between the two gains is positive on all five seeds of both
suites (paired $t$-test, $p=0.013$ on DexJoCo and $p=0.008$ on BiGym;
Appendix~\ref{app:base}). (b)~FQC and the single critic at the same $N$
(QC$_{\mathrm{cal}}$ at $N{=}1$). Bold lead: the paired $95\%$ interval
excludes zero (Table~\ref{tab:nsweep_ci}). $N{=}4$, $N{=}8$ and BiGym
$N{=}1$ use seeds $51001$--$51003$, the others five seeds.}
\label{fig:match}
\end{figure}}

\newcommand{\RFrame}[3]{%
  \node[anchor=south west, inner sep=0pt, opacity=0] (#1) at (#2,0) {\includegraphics[height=2.12cm]{#3}};
  \begin{scope}
    \clip[rounded corners=3.2pt] (#1.south west) rectangle (#1.north east);
    \node[anchor=south west, inner sep=0pt] at (#1.south west) {\includegraphics[height=2.12cm]{#3}};
  \end{scope}}
\newcommand{\RUnits}[4]{%
  \foreach \i in {1,...,20} {%
    \pgfmathsetmacro{\ux}{(\i-1)*.128}%
    \ifnum\i>#2 \fill[dTrack, rounded corners=.5pt] (\ux,#1) rectangle +(.1,.1);
    \else \fill[#3, rounded corners=.5pt] (\ux,#1) rectangle +(.1,.1);\fi}
  \node[anchor=west, inner sep=0pt, #4] at (2.64,{#1+.05}) {#2};}
\newcommand{\FigRobot}{%
\begin{figure}[t]
\centering
\iflatexml\includegraphics[width=379.1pt]{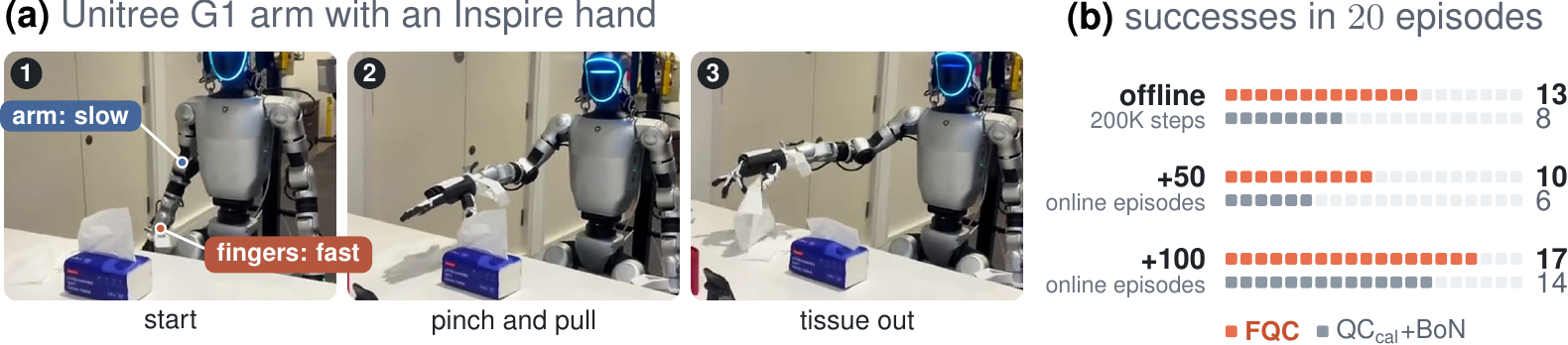}\else\begin{tikzpicture}[x=1cm, y=1cm, font=\scriptsize\sffamily]
  \RFrame{f1}{0}{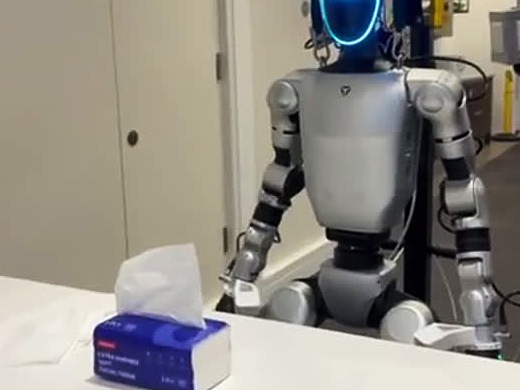}
  \RFrame{f2}{2.93}{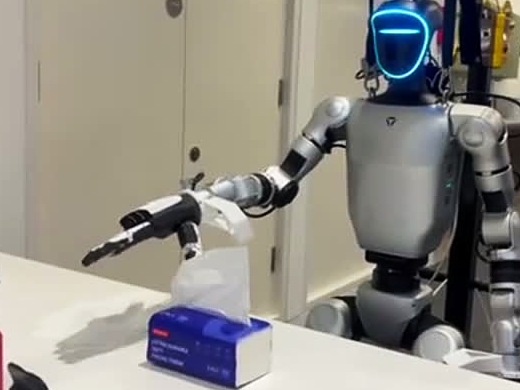}
  \RFrame{f3}{5.86}{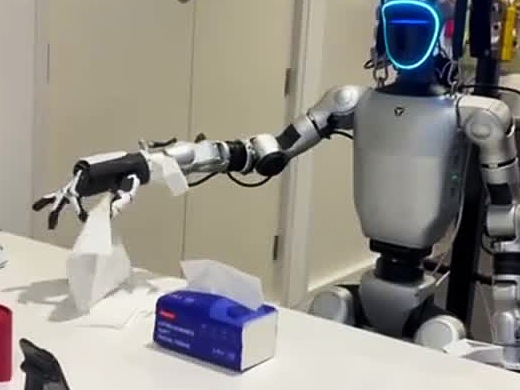}
  \foreach \f/\n/\l in {f1/1/start, f2/2/pinch and pull, f3/3/tissue out} {%
    \node[circle, fill=dInk, text=white, inner sep=0pt, minimum size=.27cm, font=\fontsize{6}{7}\selectfont\sffamily\bfseries, anchor=north west] at ($(\f.north west)+(.09,-.09)$) {\n};
    \node[anchor=north, inner sep=2.2pt, font=\fontsize{6.5}{7.5}\selectfont\sffamily, text=dInk] at (\f.south) {\l};}
  \begin{scope}[x={(f1.south east)}, y={(f1.north west)}, shift={(f1.south west)}]
    \draw[white, line width=.7pt] (.535,.555) -- (.4,.72);
    \fill[white] (.535,.555) circle [radius=1.5pt]; \fill[qccol] (.535,.555) circle [radius=.95pt];
    \node[dpill=qccol!92!black, anchor=east] at (.415,.74) {arm: slow};
    \draw[white, line width=.7pt] (.47,.29) -- (.62,.2);
    \fill[white] (.47,.29) circle [radius=1.5pt]; \fill[fqccol!85!black] (.47,.29) circle [radius=.95pt];
    \node[dpill=fqccol!78!black, anchor=west] at (.6,.185) {fingers: fast};
  \end{scope}
  \node[anchor=south west, font=\footnotesize\sffamily, inner sep=0pt] at ($(f1.north west)+(0,.13)$) {\textbf{(a)} {\color{inkgrey}Unitree G1 arm with an Inspire hand}};
  \begin{scope}[shift={(10.42,0)}]
    \node[anchor=south west, font=\footnotesize\sffamily, inner sep=0pt] at (-1.36,2.25) {\textbf{(b)} {\color{inkgrey}successes in $20$ episodes}};
    \foreach \y/\a/\b in {1.56/offline/200K steps, .86/+50/online episodes, .16/+100/online episodes} {%
      \node[dhead, anchor=east, font=\fontsize{7}{8}\selectfont\sffamily\bfseries] at (-.16,{\y+.2}) {\a};
      \node[dsub, anchor=east] at (-.16,{\y-.04}) {\b};}
    \RUnits{1.71}{13}{dFQC}{dval}
    \RUnits{1.51}{8}{dOne}{dval, font=\fontsize{7}{8}\selectfont\sffamily, text=dOneInk}
    \RUnits{1.01}{10}{dFQC}{dval}
    \RUnits{.81}{6}{dOne}{dval, font=\fontsize{7}{8}\selectfont\sffamily, text=dOneInk}
    \RUnits{.31}{17}{dFQC}{dval}
    \RUnits{.11}{14}{dOne}{dval, font=\fontsize{7}{8}\selectfont\sffamily, text=dOneInk}
    \fill[dFQC, rounded corners=.5pt] (0,-.31) rectangle +(.1,.1);
    \node[anchor=west, inner sep=0pt, font=\fontsize{6.3}{7.3}\selectfont\sffamily\bfseries, text=dFQCink] at (.16,-.26) {FQC};
    \fill[dOne, rounded corners=.5pt] (.78,-.31) rectangle +(.1,.1);
    \node[anchor=west, inner sep=0pt, font=\fontsize{6.3}{7.3}\selectfont\sffamily, text=dOneInk] at (.94,-.26) {QC\textsubscript{cal}+BoN};
  \end{scope}
\end{tikzpicture}\fi
\caption{\textbf{FQC on a real humanoid arm with a dexterous hand.}
(a)~An FQC episode after online fine-tuning: the arm ($7$ joints) is the
slow factor and four finger motors are the fast factor. (b)~One square per
evaluation episode, filled for a success, at the offline checkpoint and
after $50$ and $100$ online episodes.}
\label{fig:robot}
\end{figure}}

\newcommand{\FigRobotIO}{%
\begin{figure}[h]
\centering
\iflatexml\includegraphics[width=303.7pt]{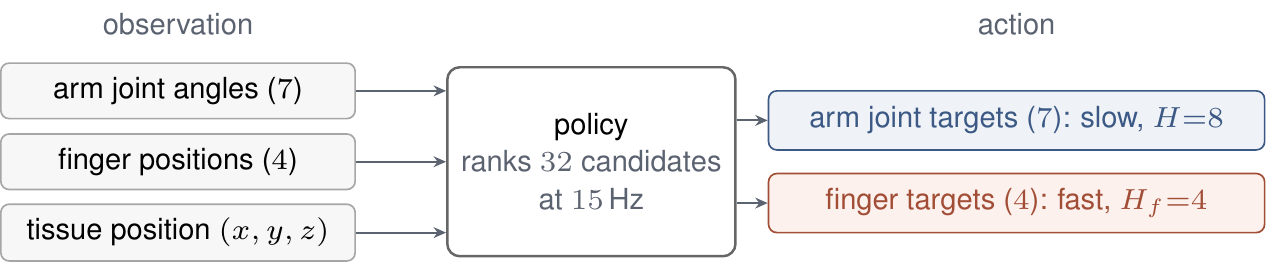}\else\begin{tikzpicture}[font=\scriptsize\sffamily, x=1cm, y=1cm,
  ob/.style={draw=black!35, fill=black!3, rounded corners=2pt, minimum height=.46cm, minimum width=3.0cm, inner xsep=3pt},
  sl/.style={draw=qcdark, fill=qccol!9, rounded corners=2pt, minimum height=.5cm, minimum width=4.2cm, inner xsep=3pt},
  fa/.style={draw=fqcdark, fill=fqccol!10, rounded corners=2pt, minimum height=.5cm, minimum width=4.2cm, inner xsep=3pt},
  ar/.style={-{Stealth[length=3pt, width=2.6pt]}, inkgrey, line width=.5pt}]
  \node[text=inkgrey, anchor=south] at (1.5,1.55) {observation};
  \node[ob] (o1) at (1.5,1.2) {arm joint angles ($7$)};
  \node[ob] (o2) at (1.5,.6) {finger positions ($4$)};
  \node[ob] (o3) at (1.5,0) {tissue position $(x,y,z)$};
  \node[draw=black!60, rounded corners=3pt, minimum width=2.4cm, minimum height=1.6cm, align=center, line width=.6pt] (pi) at (5.0,.6) {policy\\[1pt]{\color{inkgrey}ranks $32$ candidates}\\[1pt]{\color{inkgrey}at $15$\,Hz}};
  \node[text=inkgrey, anchor=south] at (8.6,1.55) {action};
  \node[sl] (a1) at (8.6,.95) {\textcolor{qcdark}{arm joint targets ($7$): slow, $H{=}8$}};
  \node[fa] (a2) at (8.6,.25) {\textcolor{fqcdark}{finger targets ($4$): fast, $H_f{=}4$}};
  \draw[ar] (o1.east) -- (pi.west |- o1.east);
  \draw[ar] (o2.east) -- (pi.west |- o2.east);
  \draw[ar] (o3.east) -- (pi.west |- o3.east);
  \draw[ar] (pi.east |- a1.west) -- (a1.west);
  \draw[ar] (pi.east |- a2.west) -- (a2.west);
\end{tikzpicture}\fi
\caption{Observation and action of the real-robot policy. The slow factor
(the arm) is committed for $H{=}8$ steps ($533$\,ms) and the fast factor
(the four finger motors) re-plans every $H_f{=}4$ steps ($267$\,ms).}
\label{fig:robotio}
\end{figure}}

\newcommand{\HGCell}[4]{%
  \fill[#4, rounded corners=1.5pt] (#1-.62,#2-.27) rectangle (#1+.62,#2+.27);
  \draw[black!25, line width=.35pt, rounded corners=1.5pt] (#1-.62,#2-.27) rectangle (#1+.62,#2+.27);
  \node at (#1,#2) {#3};}
\newcommand{\FigHGrid}{%
\begin{figure}[h]
\centering
\iflatexml\includegraphics[width=310.7pt]{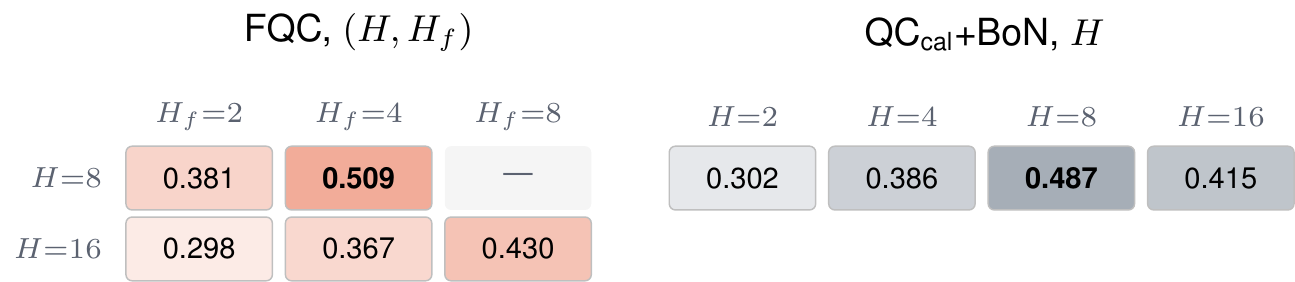}\else\begin{tikzpicture}[x=1cm, y=1cm, font=\scriptsize\sffamily]
  \node[font=\footnotesize\sffamily, anchor=south] at (2.05,1.55) {FQC, $(H, H_f)$};
  \node[text=inkgrey] at (.7,1.12) {$H_f{=}2$}; \node[text=inkgrey] at (2.05,1.12) {$H_f{=}4$}; \node[text=inkgrey] at (3.4,1.12) {$H_f{=}8$};
  \node[text=inkgrey, anchor=east] at (0,.6) {$H{=}8$}; \node[text=inkgrey, anchor=east] at (0,0) {$H{=}16$};
  \HGCell{.7}{.6}{0.381}{dFQC!30}
  \HGCell{2.05}{.6}{\textbf{0.509}}{dFQC!58}
  \fill[black!4, rounded corners=1.5pt] (3.4-.62,.6-.27) rectangle (3.4+.62,.6+.27);
  \node[text=inkgrey] at (3.4,.6) {---};
  \HGCell{.7}{0}{0.298}{dFQC!14}
  \HGCell{2.05}{0}{0.367}{dFQC!27}
  \HGCell{3.4}{0}{0.430}{dFQC!42}
  \node[font=\footnotesize\sffamily, anchor=south] at (7.35,1.55) {QC\textsubscript{cal}+BoN, $H$};
  \node[text=inkgrey] at (5.3,1.12) {$H{=}2$}; \node[text=inkgrey] at (6.65,1.12) {$H{=}4$}; \node[text=inkgrey] at (8.0,1.12) {$H{=}8$}; \node[text=inkgrey] at (9.35,1.12) {$H{=}16$};
  \HGCell{5.3}{.6}{0.302}{dOne!22}
  \HGCell{6.65}{.6}{0.386}{dOne!45}
  \HGCell{8.0}{.6}{\textbf{0.487}}{dOne!78}
  \HGCell{9.35}{.6}{0.415}{dOne!56}
\end{tikzpicture}\fi
\caption{\textbf{Horizon grid on the BiGym pool}, seeds $51001$--$51003$,
$600$K checkpoint. Left: FQC at $(H,H_f)$ ($H_f{=}H$ is not a two-horizon
design); right: QC$_{\mathrm{cal}}$${+}$BoN at horizon $H$. Shading grows
with success; $(8,4)$ and $H{=}8$ are the runs of the main text.}
\label{fig:hgrid}
\end{figure}}

\newcommand{\IQMRow}[7]{%
  \draw[#3, line width=2.2pt, opacity=.45] (axis cs:#4,#1) -- (axis cs:#6,#1);
  \fill[#3] (axis cs:#5,#1) circle (.075cm);
  \node[draw=black!70, fill=white, diamond, inner sep=0pt, minimum size=.17cm, line width=.45pt] at (axis cs:#7,#1) {};
  \node[anchor=east, font=\scriptsize\sffamily] at (axis cs:-.012,#1) {#2};
  \node[anchor=west, font=\fontsize{6.5}{7.5}\selectfont\sffamily, text=inkgrey] at (axis cs:.612,#1) {#5 [#4, #6]};}
\newcommand{\FigStats}{%
\begin{figure}[h]
\centering
\iflatexml\includegraphics[width=288.7pt]{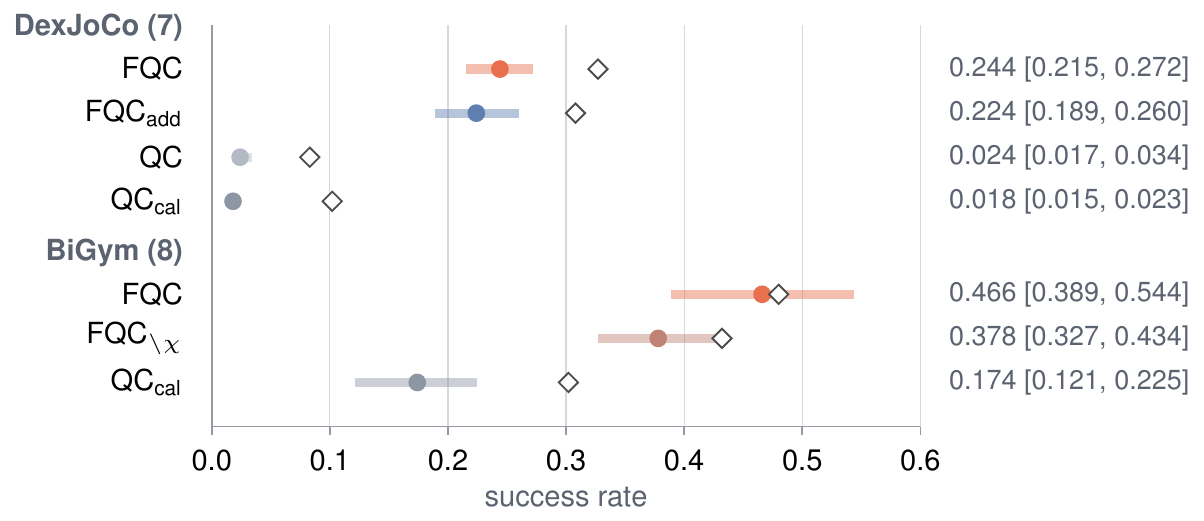}\else\begin{tikzpicture}
\begin{axis}[scale only axis, width=6.0cm, height=3.4cm, clip=false,
  xmin=0, xmax=.6, ymin=.4, ymax=8.6, ytick=\empty,
  xtick={0,.1,.2,.3,.4,.5,.6}, xlabel={success rate}, xlabel style={font=\scriptsize\sffamily, text=inkgrey, yshift=3pt},
  /pgf/number format/assume math mode=true,
  tick label style={font=\scriptsize\sffamily}, xticklabel style={/pgf/number format/.cd, fixed, fixed zerofill, precision=1},
  axis lines*=left, axis line style={inkgrey!65, line width=.4pt}, tick style={inkgrey!65, line width=.4pt},
  tick align=outside, major tick length=2pt, xmajorgrids, grid style={inkgrey!25, line width=.3pt}]
  \node[anchor=east, font=\scriptsize\sffamily\bfseries, text=inkgrey] at (axis cs:-.012,8.55) {DexJoCo (7)};
  \IQMRow{7.7}{FQC}{dFQC}{0.215}{0.244}{0.272}{0.3270}
  \IQMRow{6.8}{FQC\textsubscript{add}}{dAdd}{0.189}{0.224}{0.260}{0.3080}
  \IQMRow{5.9}{QC}{dWeak}{0.017}{0.024}{0.034}{0.0830}
  \IQMRow{5.0}{QC\textsubscript{cal}}{dOne}{0.015}{0.018}{0.023}{0.1020}
  \node[anchor=east, font=\scriptsize\sffamily\bfseries, text=inkgrey] at (axis cs:-.012,3.95) {BiGym (8)};
  \IQMRow{3.1}{FQC}{dFQC}{0.389}{0.466}{0.544}{0.4800}
  \IQMRow{2.2}{FQC\textsubscript{$\setminus\chi$}}{dFQC!55!dOne}{0.327}{0.378}{0.434}{0.4320}
  \IQMRow{1.3}{QC\textsubscript{cal}}{dOne}{0.121}{0.174}{0.225}{0.3020}
\end{axis}
\end{tikzpicture}\fi
\caption{\textbf{Interquartile mean (IQM) on the two headline pools}, five
seeds. Dot and bar: IQM with its stratified bootstrap $95\%$ interval
(boundary cells fractionally weighted; see text); diamond: pooled mean.
FQC's interval is disjoint from QC and QC$_{\mathrm{cal}}$ on DexJoCo and
from QC$_{\mathrm{cal}}$ on BiGym. It is \emph{not} disjoint from
FQC$_{\mathrm{add}}$ on DexJoCo or from FQC$_{\setminus\chi}$ on BiGym.}
\label{fig:stats}
\end{figure}}

\newcommand{\TBar}[3]{%
  \fill[dTrack, rounded corners=.5pt] (.04,{#1-.05}) rectangle (2.62,{#1+.05});
  \pgfmathparse{#2>0.0005 ? 1 : 0}%
  \ifnum\pgfmathresult=1 \fill[#3, rounded corners=.5pt] (.04,{#1-.05}) rectangle ({.04+2.58*#2},{#1+.05});\fi}
\newcommand{\TTile}[6]{%
  \begin{scope}[shift={({#1*3.53},#2)}]
    \begin{scope}
      \clip[rounded corners=3.2pt] (0,0) rectangle (3.36,-3.36);
      \node[anchor=north west, inner sep=0pt] at (0,0) {\includegraphics[width=3.36cm, height=3.36cm]{figs/tasks/#3.jpg}};
    \end{scope}
    \draw[dRule, line width=.4pt, rounded corners=3.2pt] (0,0) rectangle (3.36,-3.36);
    \node[anchor=north west, inner sep=0pt, font=\fontsize{6.8}{8}\selectfont\sffamily, text=dInk] at (.04,-3.47) {#4};
    \TBar{-3.89}{#5}{dFQC}
    \node[anchor=east, inner sep=0pt, font=\fontsize{6.2}{7.2}\selectfont\sffamily\bfseries, text=dInk] at (3.32,-3.89) {#5};
    \TBar{-4.11}{#6}{dOne}
    \node[anchor=east, inner sep=0pt, font=\fontsize{6.2}{7.2}\selectfont\sffamily, text=dOneInk] at (3.32,-4.11) {#6};
  \end{scope}}
\newcommand{\THead}[6]{%
  \node[anchor=base west, inner sep=0pt, font=\fontsize{8.5}{10}\selectfont\sffamily\bfseries, text=dInk] (h) at (0,#1) {#2};
  \node[anchor=base west, inner sep=0pt, font=\fontsize{7}{8}\selectfont\sffamily, text=dMute] at ($(h.base east)+(.18,0)$) {#3};
  \node[anchor=base east, inner sep=0pt, font=\fontsize{7}{8}\selectfont\sffamily, text=dMute] at (13.95,#1)
    {\textcolor{qccol}{\rule[-.2pt]{.62em}{.62em}}\,\textcolor{qcdark}{\textbf{slow}} #4\quad
     \textcolor{fqccol}{\rule[-.2pt]{.62em}{.62em}}\,\textcolor{fqcdark}{\textbf{fast}} #5\quad #6};
  \draw[dInk!75, line width=.5pt] (0,{#1-.17}) -- (13.95,{#1-.17});}
\newcommand{\FigTasks}{%
\begin{figure}[p]
\centering
\iflatexml\includegraphics[width=395.9pt]{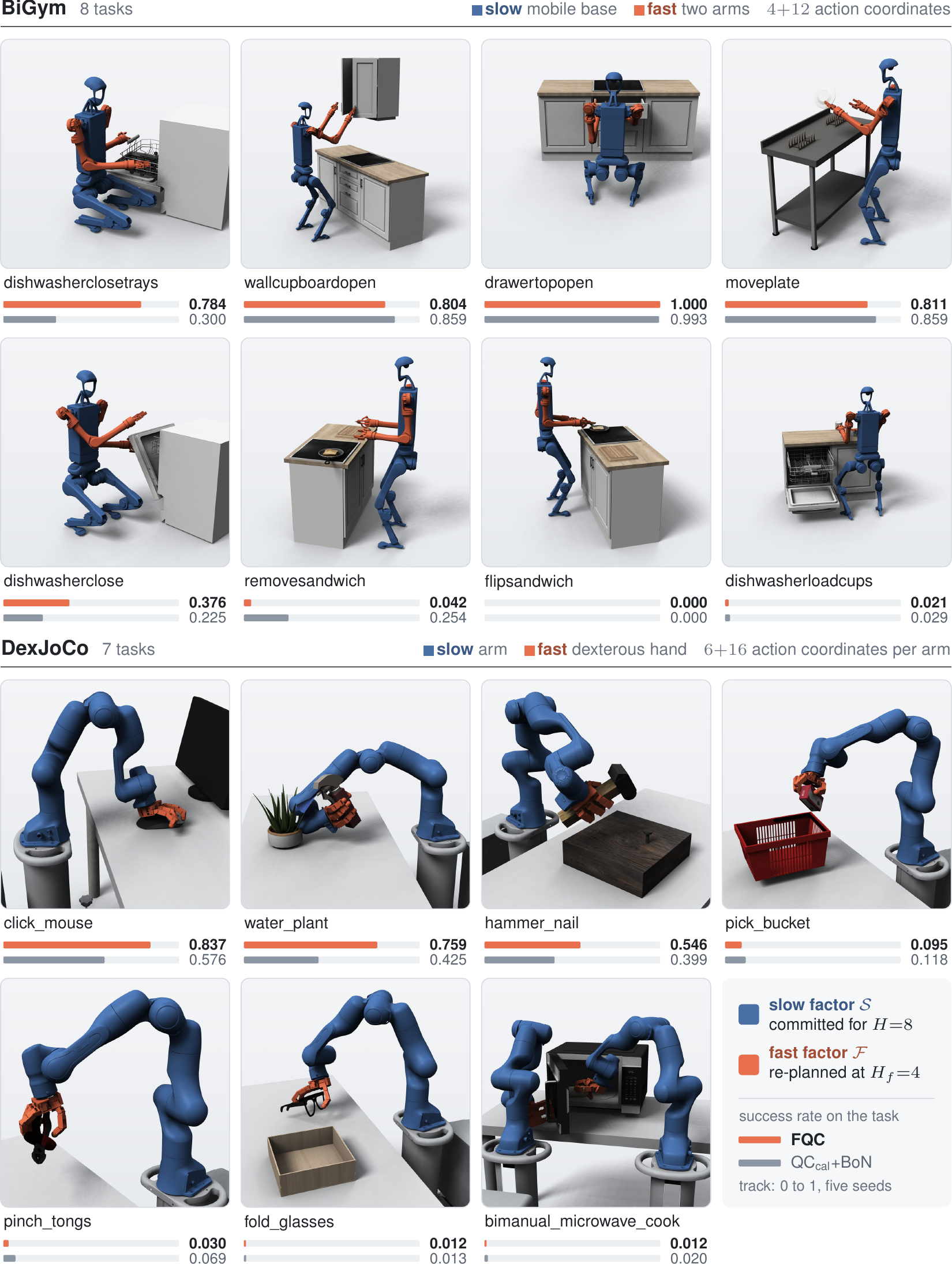}\else\begin{tikzpicture}[x=1cm, y=1cm]
  \THead{0}{BiGym}{8 tasks}{mobile base}{two arms}{$4{+}12$ action coordinates}
  \THead{-9.4}{DexJoCo}{7 tasks}{arm}{dexterous hand}{$6{+}16$ action coordinates per arm}
  \TTile{0}{-.36}{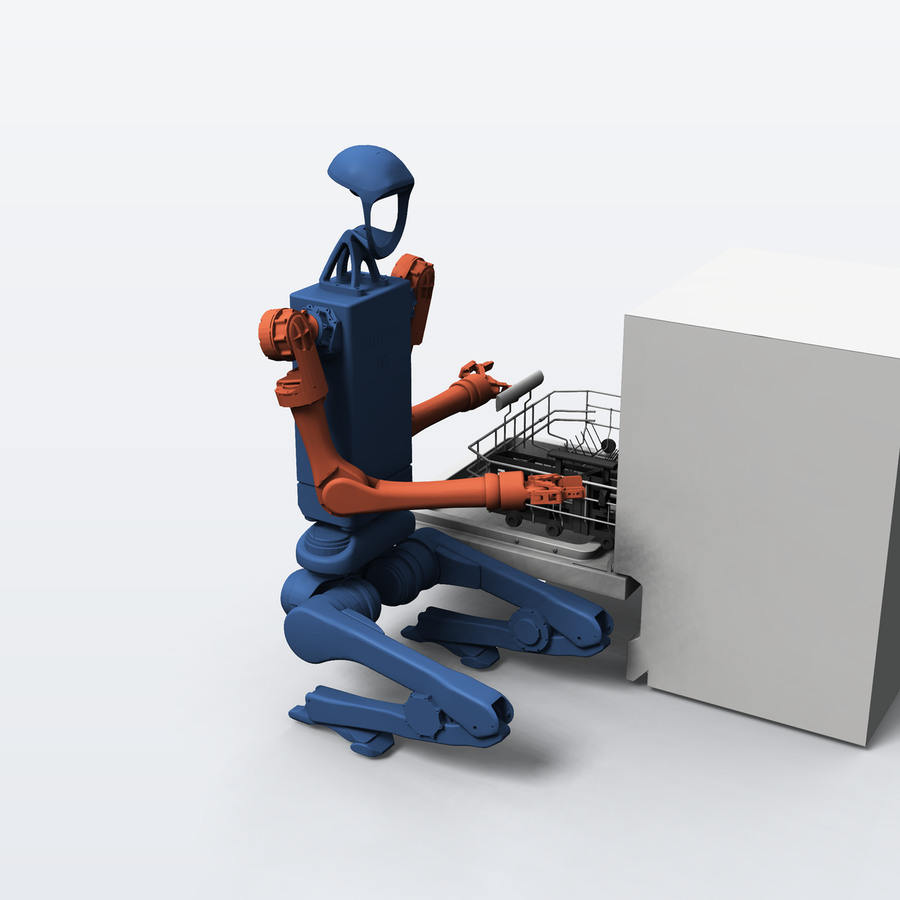}{dishwasherclosetrays}{0.784}{0.300}
  \TTile{1}{-.36}{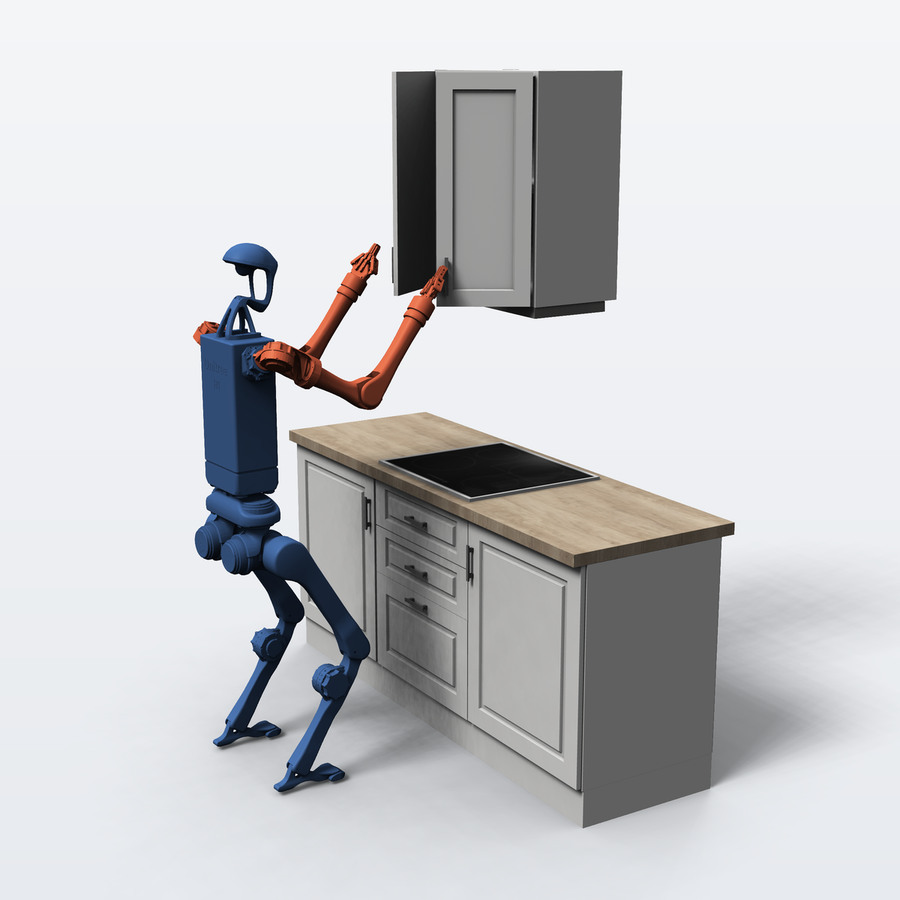}{wallcupboardopen}{0.804}{0.859}
  \TTile{2}{-.36}{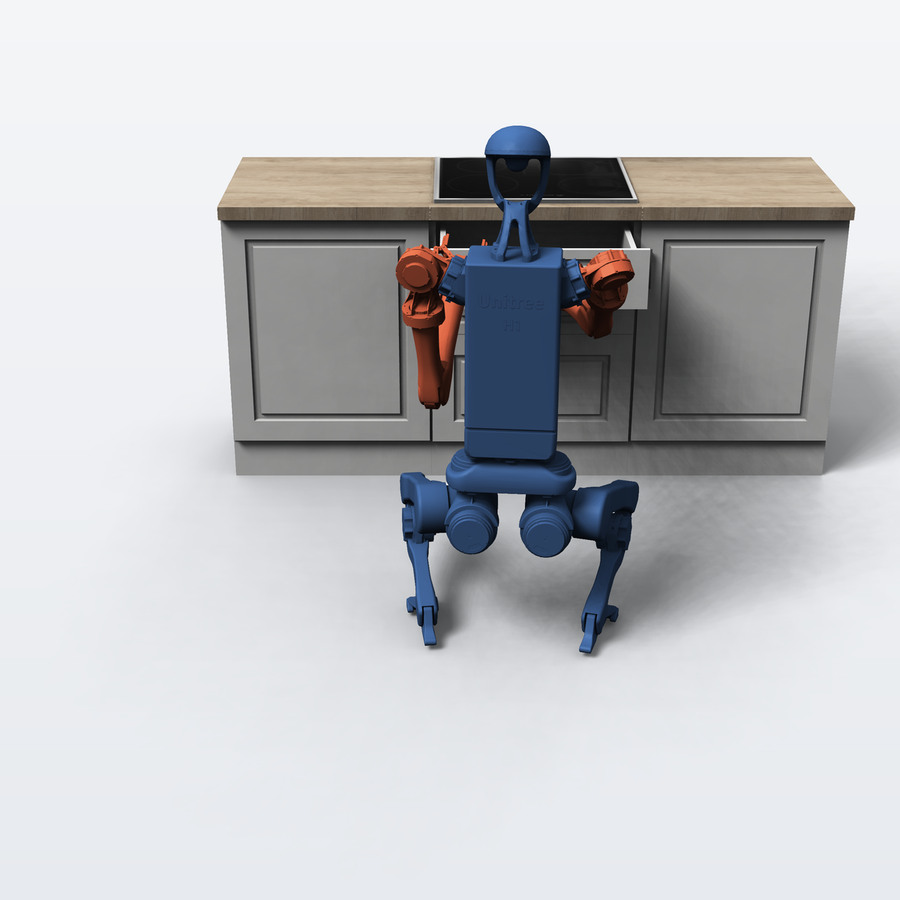}{drawertopopen}{1.000}{0.993}
  \TTile{3}{-.36}{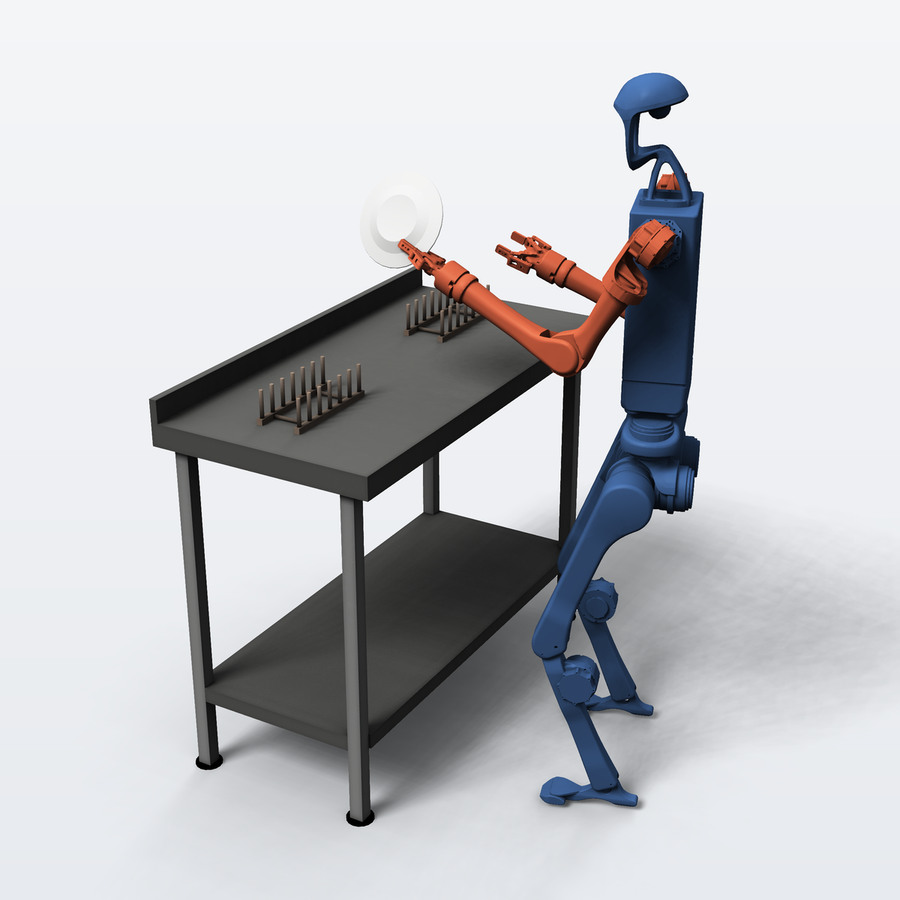}{moveplate}{0.811}{0.859}

  \TTile{0}{-4.74}{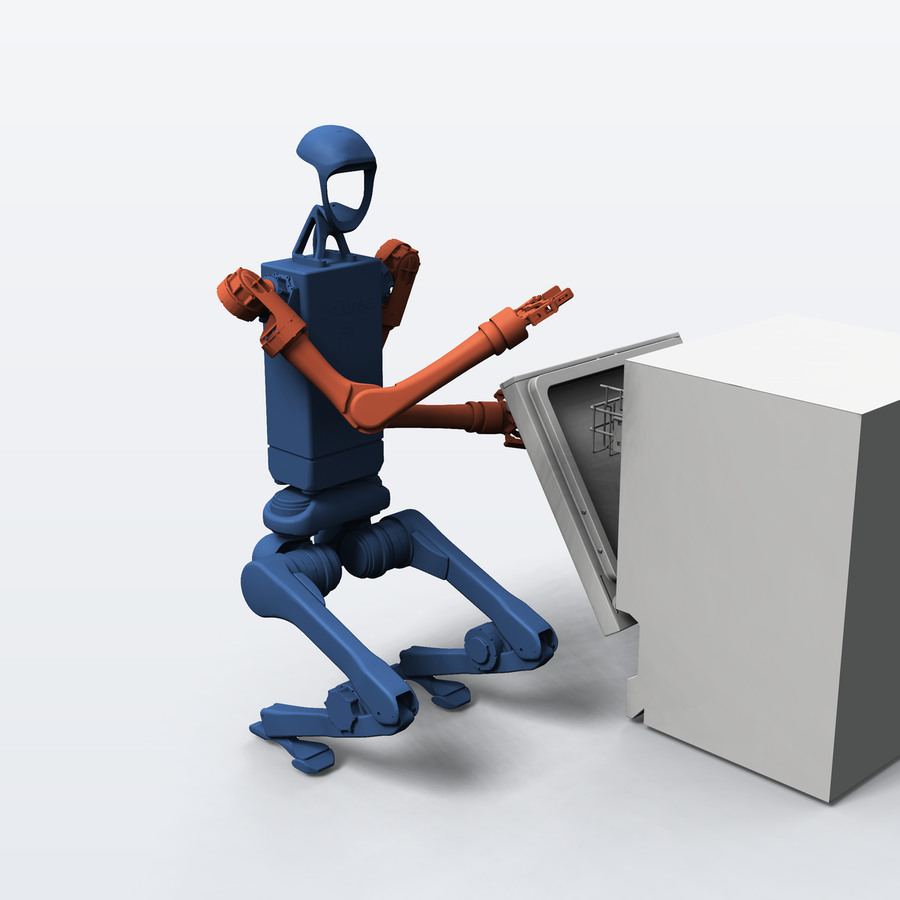}{dishwasherclose}{0.376}{0.225}
  \TTile{1}{-4.74}{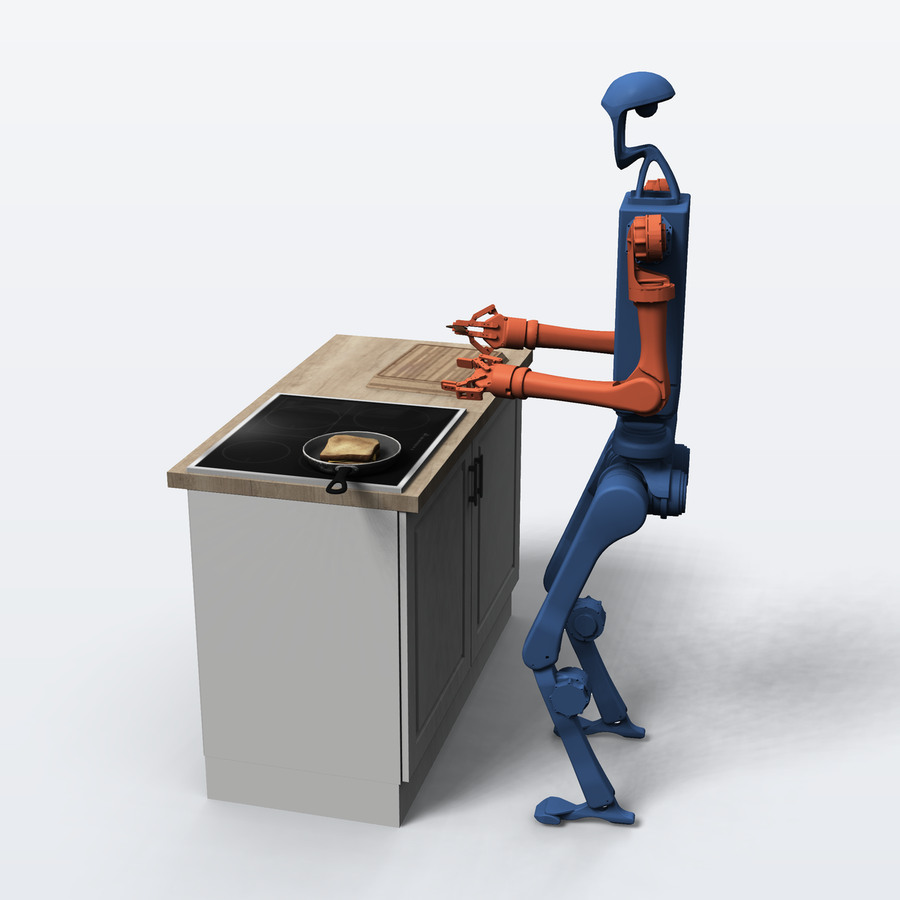}{removesandwich}{0.042}{0.254}
  \TTile{2}{-4.74}{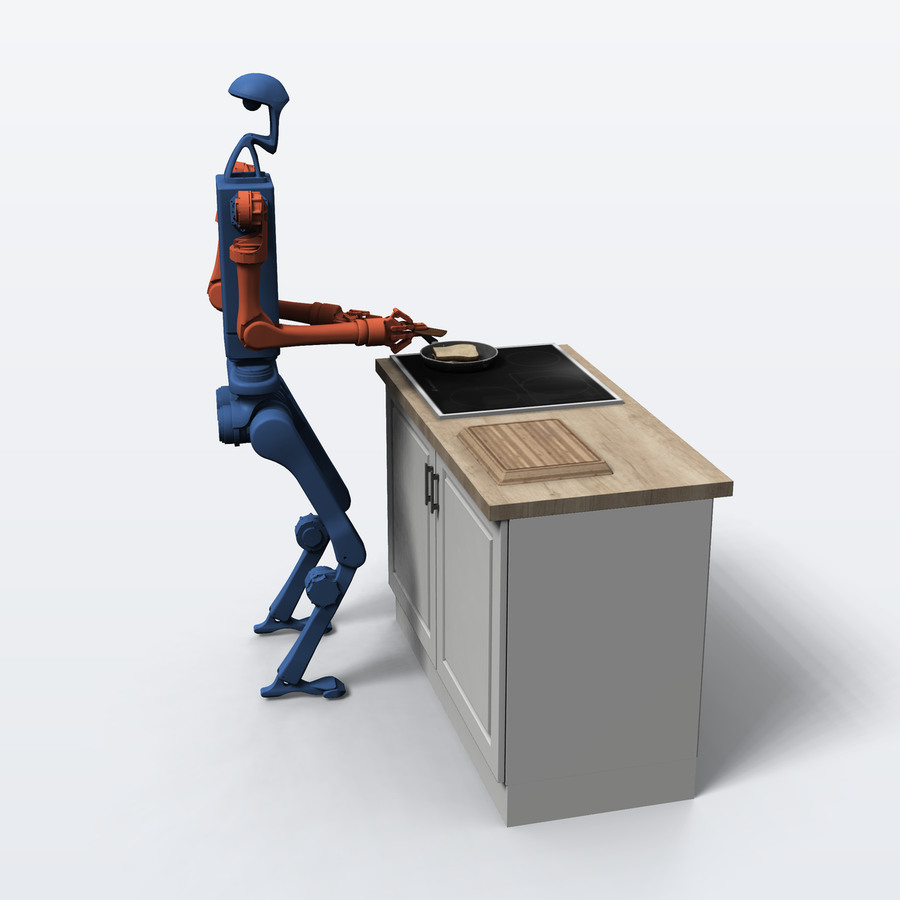}{flipsandwich}{0.000}{0.000}
  \TTile{3}{-4.74}{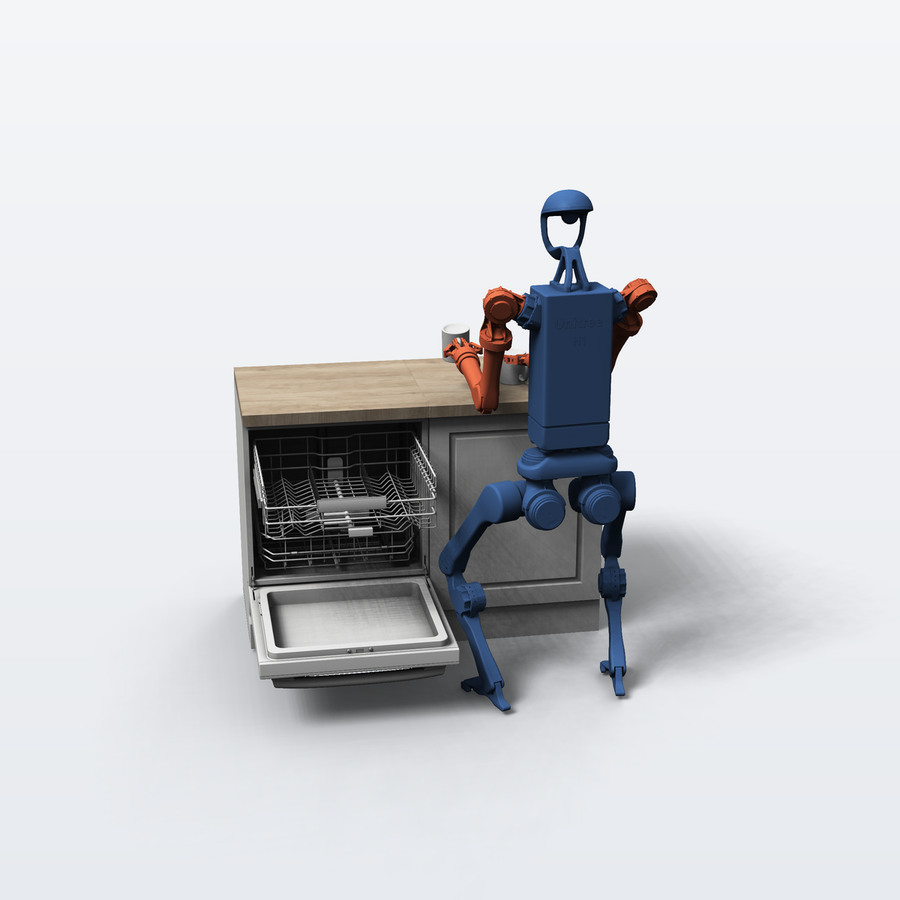}{dishwasherloadcups}{0.021}{0.029}

  \TTile{0}{-9.76}{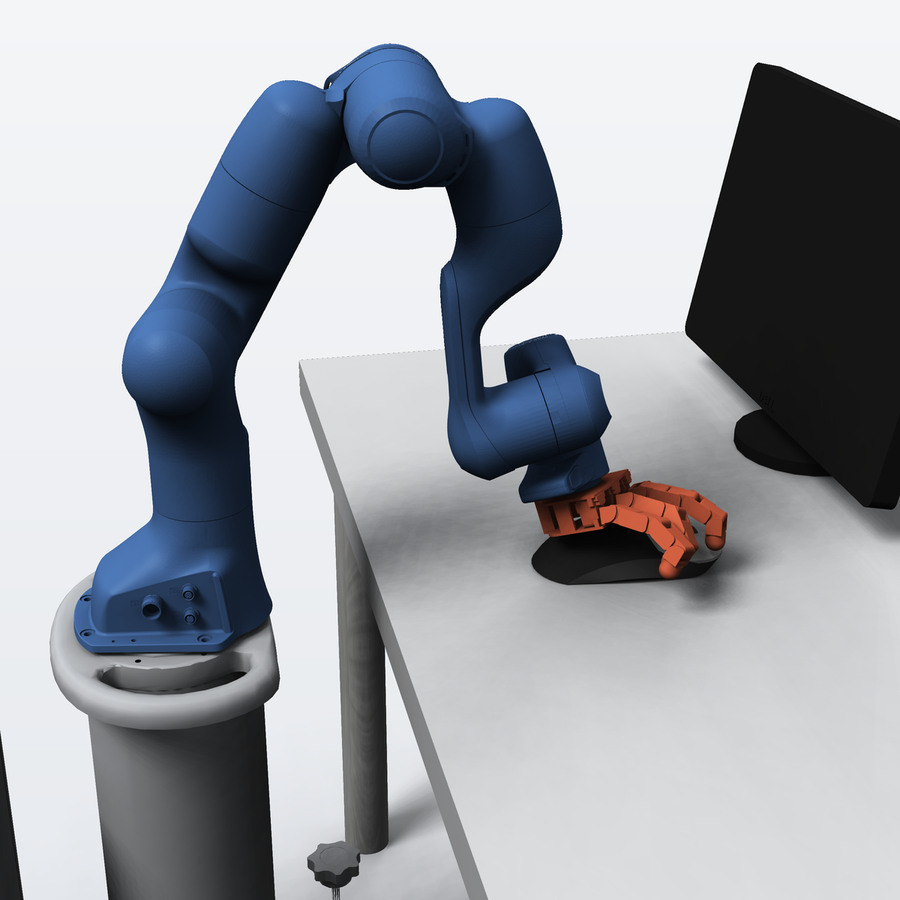}{click\_mouse}{0.837}{0.576}
  \TTile{1}{-9.76}{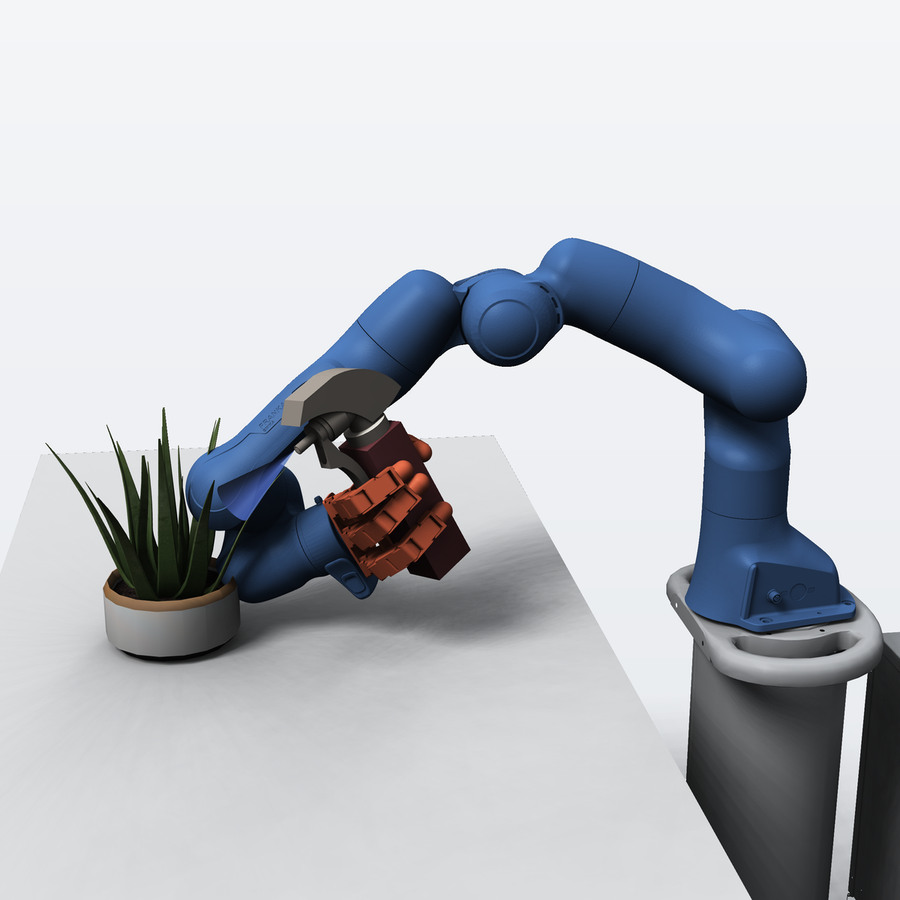}{water\_plant}{0.759}{0.425}
  \TTile{2}{-9.76}{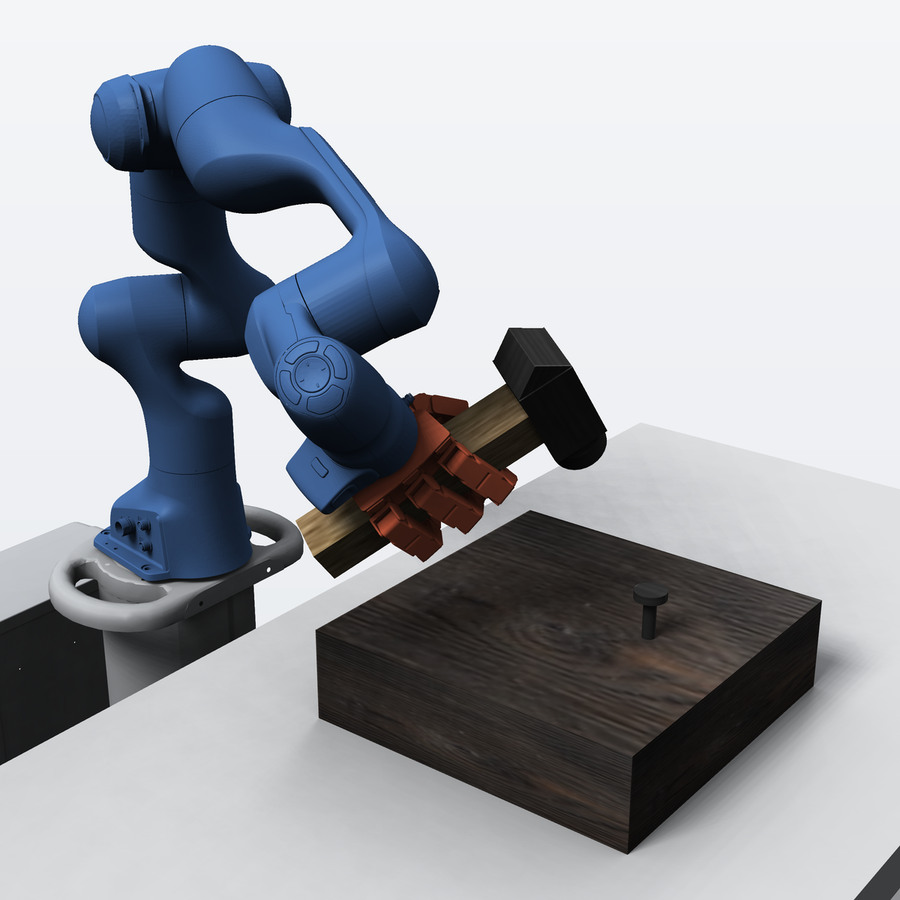}{hammer\_nail}{0.546}{0.399}
  \TTile{3}{-9.76}{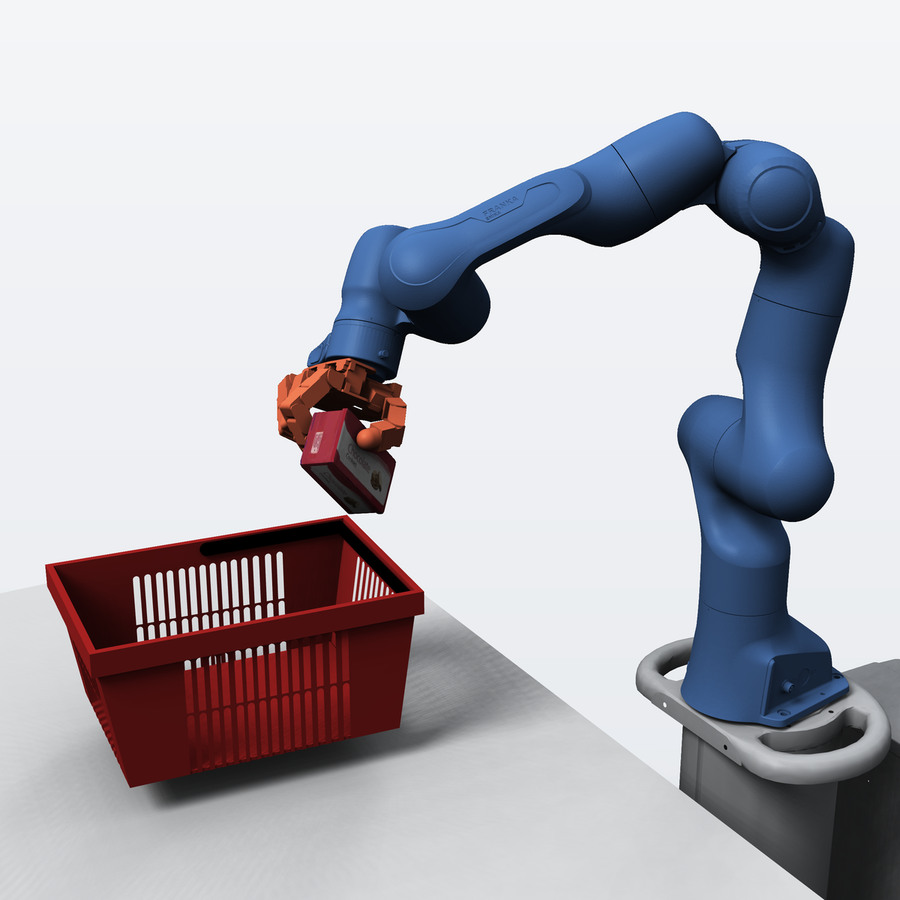}{pick\_bucket}{0.095}{0.118}

  \TTile{0}{-14.14}{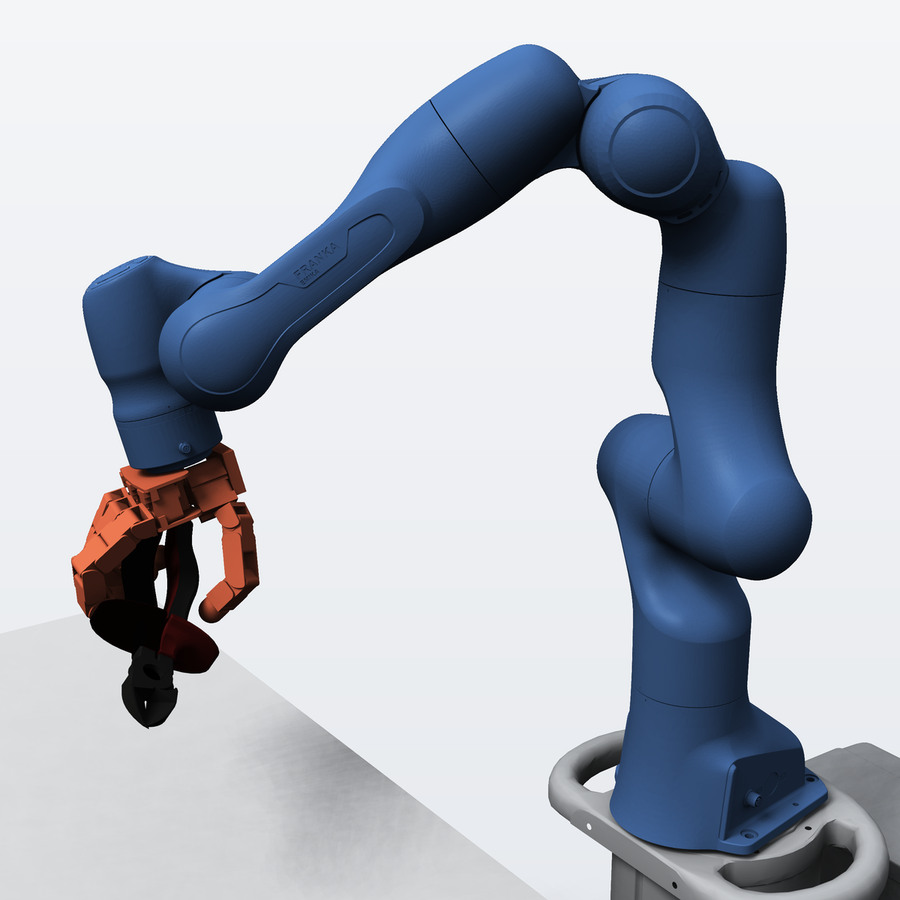}{pinch\_tongs}{0.030}{0.069}
  \TTile{1}{-14.14}{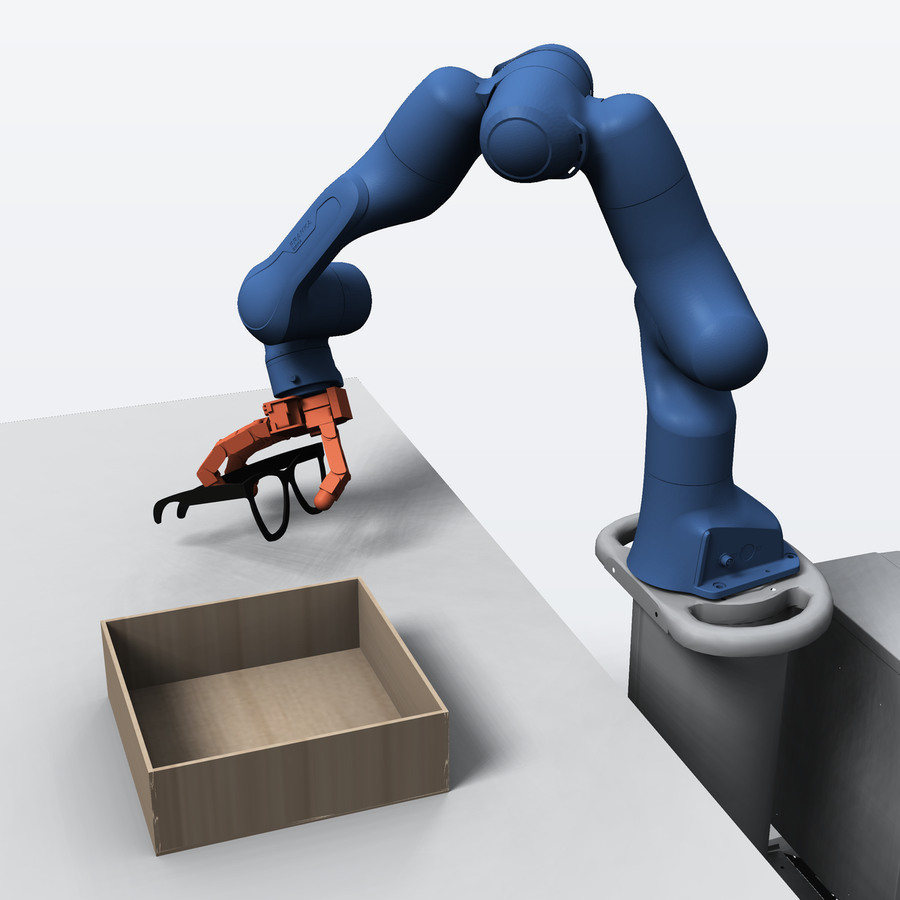}{fold\_glasses}{0.012}{0.013}
  \TTile{2}{-14.14}{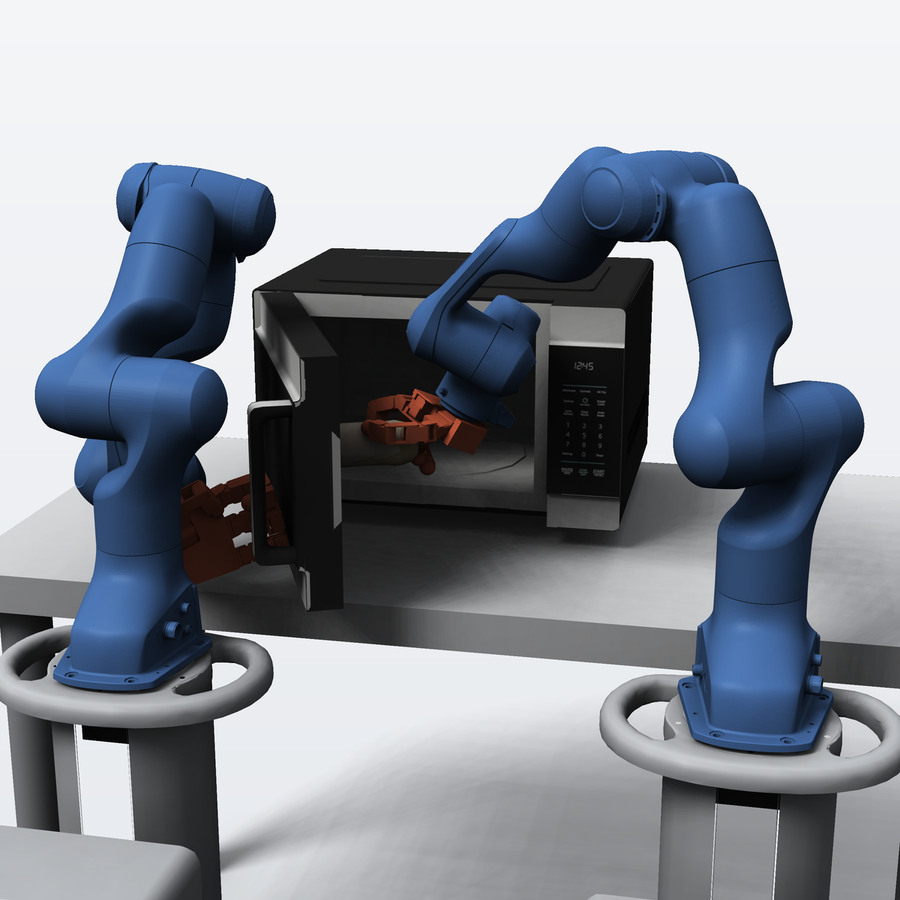}{bimanual\_microwave\_cook}{0.012}{0.020}

  \begin{scope}[shift={(10.59,-14.14)}]
    \fill[dTrack!55, rounded corners=3.2pt] (0,0) rectangle (3.36,-3.36);
    \fill[qccol, rounded corners=1.2pt] (.24,-.38) rectangle +(.3,-.3);
    \node[anchor=west, inner sep=0pt, align=left, font=\fontsize{6.8}{8.2}\selectfont\sffamily, text=dInk] at (.68,-.53)
      {\textcolor{qcdark}{\textbf{slow factor} $\mathcal{S}$}\\committed for $H{=}8$};
    \fill[fqccol, rounded corners=1.2pt] (.24,-1.12) rectangle +(.3,-.3);
    \node[anchor=west, inner sep=0pt, align=left, font=\fontsize{6.8}{8.2}\selectfont\sffamily, text=dInk] at (.68,-1.27)
      {\textcolor{fqcdark}{\textbf{fast factor} $\mathcal{F}$}\\re-planned at $H_f{=}4$};
    \draw[dRule, line width=.4pt] (.24,-1.76) -- (3.12,-1.76);
    \node[anchor=west, inner sep=0pt, font=\fontsize{6.2}{7.2}\selectfont\sffamily, text=dMute] at (.24,-2.02) {success rate on the task};
    \fill[dFQC, rounded corners=.5pt] (.24,-2.42) rectangle +(.62,.1);
    \node[anchor=west, inner sep=0pt, font=\fontsize{6.8}{8}\selectfont\sffamily\bfseries, text=dInk] at (1,-2.37) {FQC};
    \fill[dOne, rounded corners=.5pt] (.24,-2.76) rectangle +(.62,.1);
    \node[anchor=west, inner sep=0pt, font=\fontsize{6.8}{8}\selectfont\sffamily, text=dOneInk] at (1,-2.71) {QC\textsubscript{cal}+BoN};
    \node[anchor=west, inner sep=0pt, font=\fontsize{6.2}{7.2}\selectfont\sffamily, text=dMute] at (.24,-3.06) {track: 0 to 1, five seeds};
  \end{scope}
\end{tikzpicture}\fi
\caption{\textbf{The fifteen pooled tasks}, with the slow factor in blue and
the fast factor in coral (the default split of Section~\ref{sec:cadence}).
Each still is one demonstration frame in which the hand and the object are
both in view; objects and furniture are muted. Bars: success rate of FQC
and of the single critic with the same ranking
(QC$_{\mathrm{cal}}$${+}$BoN), mean over five seeds
(Tables~\ref{tab:nine30} and~\ref{tab:dex}). \texttt{dishwasherclose} and
\texttt{dishwasherclosetrays}, and \texttt{removesandwich} and
\texttt{flipsandwich}, start from the same scene and differ in the goal.
\texttt{moveplate} has three base coordinates, and
\texttt{bimanual\_microwave\_cook} has two arms and two hands.}
\label{fig:tasks}
\end{figure}}

\newtheorem{proposition}{Proposition}
\newtheorem{lemma}{Lemma}

\title{Factored Q-Chunking}

\iflatexml
\providecommand{\iclrfinalcopy}{}
\author{Zecheng Zhu$^{*}$ \\ Department of Computing, Imperial College London \and
Hongze Yu$^{*}$ \\ Department of Computing, Imperial College London \\ WorldLeap \and
Stephen James \\ Department of Computing, Imperial College London}
\date{$^{*}$Equal contribution. \href{https://fqc.zecheng.uk/}{Project page},
\href{https://github.com/zzchhh9/factored-q-chunking}{GitHub}
and \href{https://fqc.zecheng.uk/\#code}{playback}.}
\else
\author{Zecheng Zhu$^{1*}$ \qquad Hongze Yu$^{1,2*}$ \qquad Stephen James$^{1}$\\
$^{1}$Imperial College London \qquad $^{2}$WorldLeap \qquad {\normalfont $^{*}$Equal contribution}\\
{\small\href{https://fqc.zecheng.uk/}{Project: fqc.zecheng.uk}\quad$\cdot$\quad
\href{https://github.com/zzchhh9/factored-q-chunking}{GitHub}\quad$\cdot$\quad
\href{https://fqc.zecheng.uk/\#code}{Playback}}
}
\fi

\iclrfinalcopy
\begin{document}

\maketitle

\begin{abstract}
Reinforcement learning (RL) from demonstrations can teach robots long-horizon manipulation skills despite sparse rewards.
Q-chunking uses one critic to score a sequence of future actions (a chunk) and commits all joints for the same duration.
Yet a robot may need to adjust its grasp while its mobile base stays on course.
If only the arms re-plan mid-chunk, the whole-chunk critic scores arm actions the robot discards.
We propose Factored Q-Chunking (FQC), which commits a slow part of the action for the full chunk, re-plans a fast part halfway through, and gives each part its own critic that scores exactly the actions that part executes.
Switching from open-loop execution to partial re-planning improves pooled success more with two critics than with one.
The difference in gains is $11.6$ percentage points on DexJoCo and $21.1$ points on BiGym.
Ranking candidates accounts for the largest single gain over released Q-chunking, so our baseline uses one critic to rank the same number of candidates per decision.
After online fine-tuning, FQC improves on this baseline on DexJoCo (arm and hand; pooled success $0.231$ to $0.327$) and is on par on BiGym (base and two arms; $0.440$ to $0.480$).
On a real humanoid arm with a dexterous hand, FQC leads at all three evaluation checkpoints, with $40$ successes in $60$ trials overall versus $28$ for the baseline.
\end{abstract}

\FigTeaser

\section{Introduction}
\label{sec:intro}

Reinforcement learning (RL) can in principle learn a skill from its reward
alone, but on long-horizon manipulation with a sparse reward an agent that
explores from scratch rarely reaches it. Offline-to-online RL instead
pre-trains on demonstrations and then fine-tunes online; the question is
how to turn a few demonstrations into exploration that finds the reward.

Q-chunking \citep{li2025qchunking} is a simple and effective recipe for
this setting. Its policy outputs a \emph{chunk} of $H$ future actions and
executes them all before deciding again, and one \emph{critic}, which
estimates the return of an action, scores the whole chunk. Chunks explore
coherently, and the value the critic is trained toward (its target) is
unbiased: it sums the rewards of exactly the $H$ executed actions and adds
the critic's own estimate at the next decision (its \emph{bootstrap}).
Recent work re-plans the whole action vector sooner or picks the chunk
length per state \citep{li2025dqc,gireesh2026aqc,chen2026acsac,shin2026ach},
but every coordinate (every joint) still shares one \emph{horizon}, the
number of steps a decision commits to.

Why should all joints share a horizon? A mobile base can follow its path
to a dishwasher while the arms adjust their grasp of a plate.
If the arms re-plan halfway through, a full-chunk critic scores arm
actions the robot discards. A critic that stops at the re-plan misses
the rest of the base's path.

Factored Q-Chunking (FQC; Figure~\ref{fig:threeway}a) resolves this by
factoring the critic the same way as the action. The policy commits a
\emph{slow factor} (the base, or the arm) for the whole chunk of $H$ steps
and re-plans a \emph{fast factor} once, halfway through. Each factor has
its own critic, which reads exactly the actions that factor executes and
bootstraps where that factor next re-plans, so it never scores an action
that is not executed. At a slow boundary, each critic averages over the
other factor's actions. The fast critic also reads $\chi$, the slow actions
still committed when it re-plans, which makes its mid-chunk target exact
(Proposition~\ref{prop:augmdp}); in practice $\chi$ is optional
(Section~\ref{sec:chiscope}). FQC keeps the actor and losses of QC-FQL
\citep{li2025qchunking,park2025fql}, the Q-chunking variant we compare against, whose
actor is a generative model of chunks that executes one sample; FQC
instead draws $32$ samples at each decision and executes the one its
critics score highest (Section~\ref{sec:extract}).

Ranking candidates is itself the largest single step over released
Q-chunking, also for a single critic. We therefore compare FQC with
the single critic QC$_{\mathrm{cal}}$${+}$BoN with the same actor,
environment-step budget, value clamp (Section~\ref{sec:calib}) and
candidate count per decision. FQC decides twice per chunk rather than
once, so this does not match computation. Our main contributions are:
\begin{itemize}[leftmargin=1.3em, itemsep=1pt, topsep=2pt]
  \item We cross one versus two critics with open-loop execution versus
        partial re-planning. Re-planning helps more with two critics on
        every seed of both suites. The interaction is $+0.116$ on DexJoCo
        and $+0.211$ on BiGym (Table~\ref{tab:pair}). These are differences
        in re-planning gains, not gains over the baseline.
  \item We propose FQC, which pairs per-factor execution with
        execution-matched critics; its fast backup is a Bellman backup on an
        augmented chunk MDP (Proposition~\ref{prop:augmdp}).
  \item With the same ranking, FQC improves online fine-tuning over the
        single critic on DexJoCo (arm and hand), from $0.231$ to $0.327$
        pooled success and on every seed, and is within seed spread of it on
        BiGym (base and two arms; $0.440$ and $0.480$), pooling the tasks
        that are not at the floor or ceiling for every method
        (Section~\ref{sec:exp-setup}). The gain appears online, from a
        comparable start (Figure~\ref{fig:handover}). FQC's mean is higher at
        every number of candidates we tried, and a shorter shared horizon, a
        larger critic, and DQC all stay below it. On a real humanoid arm with
        a dexterous hand, FQC leads at all three checkpoints
        (Section~\ref{sec:robot}). The embodiment gives a
        natural default split, and the gain does not depend on it
        (Section~\ref{sec:partition}).
\end{itemize}

\section{Related Work}
\label{sec:related}

Q-chunking learns a value for an entire action sequence \citep{li2025qchunking}.
Decoupled Q-Chunking lets the policy act on a shorter sequence than the critic
evaluates \citep{li2025dqc}. Adaptive methods vary the length with the state
\citep{gireesh2026aqc,chen2026acsac,shin2026ach}. In both cases all joints
re-plan together. FQC instead varies the horizon across joints at the same
state. Unlike multi-frequency control that repeats an action
\citep{lee2020multifreq}, each factor can execute a sequence of distinct
actions. Appendix~\ref{app:related} compares the backups and other ways
to factor actions.

\paragraph{Whole-body control.}
In BiGym~2.0 \citep{zhang2026bigym2}, a policy commands the body, arms and
grippers of a Unitree G1. A frozen whole-body controller (GR00T-WBC)
handles balance and walking. If the policy revises a reach but keeps its
walking command, the arm critic should not score the discarded arm actions.

\section{Background}
\label{sec:setup}

\paragraph{Problem setting.}
We consider the same setting as Q-chunking \citep{li2025qchunking}: an
infinite-horizon MDP $(\mathcal{X},\mathcal{A},T,r,\gamma)$ with states
$s\in\mathcal{X}$ and actions in $\mathcal{A}=\mathbb{R}^{D}$, equipped with
a demonstration dataset $\mathcal{D}$. The agent is pre-trained on
$\mathcal{D}$ and then fine-tuned with online interaction. The reward is
sparse: $+1$ when the task succeeds, which ends the episode, and $0$
otherwise; the terminal is absorbing, so every value lies in $[0,1]$. We write
$R_{t:t+k}=\sum_{i=0}^{k-1}\gamma^{i}r_{t+i}$ for the $k$-step discounted
return and $m_{t+k}$ for the survival mask, which is zero at the absorbing
terminal. Throughout, $\gamma=0.99$.

\paragraph{Q-chunking.}
A chunked policy outputs $H$ actions $a=(a_0,\dots,a_{H-1})\in\mathbb{R}^{H\times D}$
at once and executes them open-loop. Q-chunking trains a critic on the
whole chunk, $Q(s_t,a[0{:}H])$, with the $H$-step target
\begin{equation}
  y \;=\; R_{t:t+H} \;+\; \gamma^{H}\,m_{t+H}\,
          \bar{Q}\!\left(s_{t+H},\,\pi(s_{t+H})\right),
  \label{eq:qc}
\end{equation}
where $\bar{Q}$ is a delayed target network and $\pi$ is the agent's
action-selection rule. The critic reads exactly the $H$ actions that
produced $R_{t:t+H}$, and the bootstrapped chunk is the next decision the
agent takes, so this backup is an unbiased $H$-step return
\citep[][Prop.~A.1]{li2025qchunking}, unlike an $n$-step return on a
one-step critic. We use the released instantiation QC-FQL
\citep{li2025qchunking}, whose actor is that of FQL \citep{park2025fql}: a
flow-matching \citep{lipman2023flowmatching} behavior-cloning teacher is distilled
into a one-step student $\mu_\psi(s,z)$ (one flow step per chunk) that
maximizes $Q$, and $\pi$ executes
one student sample. Q-chunking's main agent instead executes the best of
$N$ samples of its flow behavior policy under $Q$.

\section{Factored Q-Chunking}
\label{sec:method}

FQC executes the two parts of the action vector on different horizons and
gives each part a critic that scores exactly what it executes. It keeps
Q-chunking's setting, actor, and form of backup; the two changes are
(1)~\emph{per-factor execution}: part of the action vector is committed for
the whole chunk while the rest re-plans mid-chunk
(Section~\ref{sec:cadence}); and (2)~\emph{execution-matched critics}: each
part has its own critic, which reads exactly what that part executes and
bootstraps where that part next re-plans (Section~\ref{sec:critics}).
Section~\ref{sec:extract} then gives the practical implementation: action
selection, the actor, and a value clamp that our baseline shares.

\subsection{Per-factor execution}
\label{sec:cadence}

We partition the $D$ action coordinates into a slow factor and a fast
factor, with index sets $\mathcal{S}\sqcup\mathcal{F}=\{0,\dots,D-1\}$, and
write $a[0{:}k,\mathcal{I}]$ for the first $k$ steps of a chunk on the
coordinates in $\mathcal{I}$. The split is fixed before training. By
default it is read off the action layout: the slow factor is the mobile base
on BiGym and the arm on DexJoCo, and the fast factor is the rest (the two
arms; the hand). The names slow and fast refer to the horizon each factor
is given; Section~\ref{sec:partition} swaps the assignment and draws it at
random.

FQC executes the two factors on different horizons
(Figure~\ref{fig:threeway}a). At a \emph{slow boundary}
($t\equiv 0 \bmod H$) the agent selects a full chunk
$a\in\mathbb{R}^{H\times D}$. Its slow block $a[0{:}H,\mathcal{S}]$ is
committed for all $H$ steps, and its fast block runs for $H_f<H$ steps. At
the \emph{mid-chunk re-plan} ($t\equiv H_f \bmod H$) the agent selects
again, keeps only the new fast block, and holds the rest of the slow block
fixed. We call this committed rest the \emph{slow remainder}:
$\chi=a[H_f{:}H,\mathcal{S}]$ at a mid-chunk re-plan and
$\chi=\varnothing$ at a slow boundary. Throughout, $H=8$ and $H_f=4$, so
the fast factor re-plans once per chunk.

\subsection{Execution-matched critics}
\label{sec:critics}

FQC replaces the single critic with two heads. Each reads only its own
factor's actions, up to that factor's next re-plan; the fast head also
reads the slow remainder:
\begin{equation}
  Q_{\mathrm{slow}}\!\left(s,\, a[0{:}H,\mathcal{S}]\right),
  \qquad
  Q_{\mathrm{fast}}\!\left(s,\, \chi,\, a[0{:}H_f,\mathcal{F}]\right).
  \label{eq:critics}
\end{equation}
Each head bootstraps where its factor next re-plans:
\begin{align}
  y_{\mathrm{slow}} &= R_{t:t+H} + \gamma^{H} m_{t+H}\,
     \bar{Q}_{\mathrm{slow}}\!\left(s_{t+H},\ \pi(s_{t+H})[0{:}H,\mathcal{S}]\right),
     \label{eq:yslow}\\
  y_{\mathrm{fast}} &= R_{t:t+H_f} + \gamma^{H_f} m_{t+H_f}\,
     \bar{Q}_{\mathrm{fast}}\!\left(s_{t+H_f},\ \chi',\ \pi(s_{t+H_f},\chi')[0{:}H_f,\mathcal{F}]\right),
     \label{eq:yfast}
\end{align}
where $\chi'$ is the slow remainder in force at $t{+}H_f$: $a[H_f{:}H,\mathcal{S}]$
after a slow boundary and $\varnothing$ after a mid-chunk re-plan. We call
this alternation the two-phase fast target. Both heads are trained by
squared TD error to these targets.

Why the execution must change with the critic is clearest from the fast
factor's backup. Writing $a_{\mathcal{F}}=a[0{:}H_f,\mathcal{F}]$ for the fast
block a head reads and $a'$ for the block it bootstraps (target networks and
masks omitted):
\begin{equation}
\setlength{\arraycolsep}{0pt}%
\renewcommand{\arraystretch}{1.2}%
\begin{array}{l@{\hspace{8pt}}r@{}l@{\hspace{10pt}}l}
  \text{\footnotesize Q-chunking} &
    Q(s_t,a[0{:}H]) &
    {}\leftarrow R_{t:t+H} + \gamma^{H}\, Q\big(s_{t+H},a'\big) &
    \text{\footnotesize $a'$: next decision}\\
  \text{\footnotesize open-loop split} &
    Q_{\mathrm{fast}}(s_t,a_{\mathcal{F}}) &
    {}\leftarrow R_{t:t+H_f} + \gamma^{H_f} Q_{\mathrm{fast}}\big(s_{t+H_f},a'_{\mathcal{F}}\big) &
    \text{\footnotesize $a'_{\mathcal{F}}$: never executed}\\
  \text{\footnotesize partial re-plan} &
    Q(s_t,a[0{:}H]) &
    {}\leftarrow R_{t:t+H} + \gamma^{H}\, Q\big(s_{t+H},a'\big) &
    \text{\footnotesize $a[H_f{:}H,\mathcal{F}]$: replaced}\\
  \text{\footnotesize FQC} &
    Q_{\mathrm{fast}}(s_t,\chi,a_{\mathcal{F}}) &
    {}\leftarrow R_{t:t+H_f} + \gamma^{H_f} Q_{\mathrm{fast}}\big(s_{t+H_f},\chi',a'_{\mathcal{F}}\big) &
    \text{\footnotesize $a'_{\mathcal{F}}$: next decision}
\end{array}
\label{eq:match}
\end{equation}
Q-chunking's backup is unbiased because its critic reads every executed
action and bootstraps at the next decision. Splitting the critic while
still executing the whole chunk open-loop (the open-loop split) breaks both
properties: the fast actions $a[H_f{:}H,\mathcal{F}]$ are executed but read
by neither head ($48$ of $128$ executed coordinates per chunk on a $16$-D BiGym task;
Appendix~\ref{app:base}), and the bootstrapped fast block is a decision the
executor never takes, since it plays the committed tail instead. Re-planning
the fast factor at $H_f$ restores both: every executed fast action is read,
and the bootstrapped block is the re-plan the agent actually makes.
Re-planning under the whole-chunk critic instead (the partial re-plan,
third line) breaks the first property: the chunk it reads still holds the
fast actions $a[H_f{:}H,\mathcal{F}]$ that the re-plan replaced, while the
rewards come from their replacements. The
slow head needs no change, since its factor is committed for exactly $H$
steps and~\eqref{eq:yslow} bootstraps at the next slow boundary. At a slow
boundary each head does not read the other factor's actions executed
alongside, and averages over them. We formalize the fast backup below.

\begin{proposition}[The fast backup is a Bellman backup on an augmented
chunk MDP]
\label{prop:augmdp}
Fix the FQC executor, take its decision epochs to be the steps
$t\equiv 0 \pmod{H_f}$, and define the augmented state
$\tilde{s}_t=(s_t,\chi_t)$. Then:
\begin{enumerate}[label=(\roman*), leftmargin=2.2em, itemsep=1pt, topsep=2pt]
  \item the decision-epoch process is a Markov decision process over
        $\tilde{s}$, and the FQC executor is a stationary policy on it;
  \item at a mid-chunk re-plan, \eqref{eq:yfast} with $Q_{\mathrm{fast}}$
        reading $\tilde{s}$ is the exact $H_f$-step Bellman consistency
        condition for that policy;
  \item a fast head that reads $s$ alone converges in the least-squares
        sense to the $\chi$-marginal
        $Q^{\mathrm{marg}}(s,a_{\mathcal{F}})
          =\mathbb{E}\!\left[\,Q(\tilde{s},a_{\mathcal{F}})\mid
            s,a_{\mathcal{F}}\right]$
        under the on-policy distribution of $\chi$ given $s$, and ranking by
        $Q^{\mathrm{marg}}$ instead of $Q$ at a mid-chunk re-plan loses at most
        $2\max_{a_{\mathcal{F}}}\operatorname{osc}_{\chi}Q(s,\chi,a_{\mathcal{F}})$,
        where $\operatorname{osc}_{\chi}$ is the range of $Q$ over $\chi$.
\end{enumerate}
\end{proposition}

The proof is in Appendix~\ref{app:proofs}. Default FQC trains the
conditional head of part~(ii). Without $\chi$ the fast head learns the
marginal of part~(iii), whose regret bound we measure to be small; the two
are within seed noise (Section~\ref{sec:chiscope}), so $\chi$ is optional.
The two-phase target assumes one mid-chunk re-plan per chunk, hence
$H{=}2H_f$; this tie comes from the $\chi$ backup, not from running two
horizons. Appendix~\ref{app:hgrid} runs other ratios, with the slow
factor committed for all $H$ steps and the fast factor re-planned every
$H_f$ steps.

\subsection{Practical implementation}
\label{sec:extract}

\paragraph{Action selection by ranking.}
Like Q-chunking's main agent, FQC selects actions by ranking samples under
its critics, and uses the same rule both to act and as $\pi$
in~\eqref{eq:yslow}--\eqref{eq:yfast}; it samples the one-step student. At a
slow boundary it draws $N{=}32$ candidates $a^{(k)}\sim\mu_\psi(\cdot\mid s)$
and picks $a^{\star}=\arg\max_{k} J(s,a^{(k)})$, where
\begin{equation}
  J(s,a) \;=\; \tfrac12\!\left[Q_{\mathrm{slow}}(s,a[0{:}H,\mathcal{S}])
                + Q_{\mathrm{fast}}(s,\varnothing,a[0{:}H_f,\mathcal{F}])\right].
  \label{eq:score}
\end{equation}
At a mid-chunk re-plan it draws new candidates, keeps $\chi$ fixed, and
picks the fast block with the largest $Q_{\mathrm{fast}}(s,\chi,a_{\mathcal{F}})$.
Both heads estimate the same discounted return and differ only in the
coordinates they read and how far they back up, so their average is well
scaled; ranking with either head alone moves the BiGym pool by at most
about two points (Appendix~\ref{app:rank}). Released QC-FQL executes one
student sample; since ranking alone changes the policy,
Section~\ref{sec:ablate} gives the single critic the same rule.

\paragraph{Actor.}
The actor is QC-FQL's, with its flow-matching and distillation losses
unchanged; its value term uses $J$ in place of the single critic's $Q$
($\alpha=100$, $w=2$; Appendix~\ref{app:algo}).

\paragraph{Value clamp.}
\label{sec:calib}
Matching execution does not bound the bootstrap. Under the sparse absorbing
reward $V^{\star}(s)\in[0,1]$, and on a successful demonstration with $k(s)$
steps left the Monte-Carlo return is $\gamma^{k(s)}$; yet at the $100$K
offline endpoint an earlier unclamped two-head critic, averaged over its
two heads on held-out demonstrations, already exceeds $1$ near the goal on
\texttt{dishwasherclosetrays} (median $1.23$) and \texttt{wallcupboardopen}
($2.54$). FQC therefore clamps \emph{each} head's bootstrap, not the $Q$
prediction:
\begin{equation}
  \hat V(s')
    \;=\; \mathrm{clip}\!\big(V(s'),\,\underline{v}(s'),\,1\big),
  \qquad
  \underline{v}(s')
    \;=\;
    \begin{cases}
      \gamma^{k(s')} & s'\in\mathcal{D},\\
      0 & \text{otherwise,}
    \end{cases}
  \label{eq:calib}
\end{equation}
where $V$ is the head's target-network bootstrap in~\eqref{eq:yslow}
or~\eqref{eq:yfast}. The floor is Cal-QL's bound \citep{nakamoto2023calql}
specialized to sparse success, and requires successful demonstrations. The
prefix carries at most the one terminal reward, so bounding $V(s')$ bounds
the whole target. The clamped target operator remains a contraction, and
clamping never moves the bootstrap away from a value the bounds admit
(Lemma~\ref{lem:clip}). QC$_{\mathrm{cal}}$ applies the same clamp to the
single critic, so the clamp alone does not separate the two
(Section~\ref{sec:dex}).

\paragraph{Training data.}
Both heads are trained on a $50/50$ demonstration/replay mixture as
two-member ensembles with mean aggregation, matching the released
Q-chunking critic. Demonstration chunks are split the same way as executed
ones, with $\chi$ read off the recorded chunk; since they were not generated
by this executor, their targets are off-policy, as in any offline backup.
Network inputs and the full execution loop are in Appendix~\ref{app:algo}.

\section{Experiments}
\label{sec:exp}

We evaluate FQC on two sparse-reward manipulation suites whose embodiments
combine distinct parts, and on a real robot, and answer four questions:
\begin{enumerate}[label=\textbf{(Q\arabic*)}, leftmargin=2.6em, itemsep=1pt, topsep=2pt, midpenalty=10000]
  \item Must the critics match execution: does re-planning part of the
        chunk help under one whole-chunk critic, or splitting the critic
        without re-planning?
  \item How does FQC compare with Q-chunking under the same actor, budget,
        and value clamp, and how much of the gain comes from ranking
        candidates, from critic capacity, from a shorter horizon, or from
        two execution-matched horizons?
    \item How do the choice of slow factor and the input $\chi$ affect
        performance?
  \item Does the gain carry over to a real robot with a dexterous hand?
\end{enumerate}

\subsection{Environments and datasets}
\label{sec:exp-setup}

\textbf{DexJoCo} \citep{wang2026dexjoco} is an arm with a dexterous hand:
state-based RL from a few demonstrations, $22$-D actions (slow: the
$6$-DoF arm; fast: the $16$-DoF hand), sparse terminal reward, and $500$K
offline ${+}$ $1$M online steps. Four of its eleven tasks stay at the floor
for every agent we ran on them, and we pool the other seven.
We use the original \textbf{BiGym} \citep{chernyadev2024bigym}, a mobile base with two arms:
$70$--$80$-D state, $16$-D actions (slow: the $4$ base coordinates; fast:
the $12$ arm coordinates; $15$-D with $3$ base coordinates on
\texttt{moveplate}), $2$--$64$ human
demonstrations per task, sparse terminal reward, and $100$K offline ${+}$
$500$K online steps. Of its $39$ tasks, $26$ stay near zero and $5$ at or
above $0.95$ for every method compared, and we pool the other eight. On
DexJoCo every method uses the same enlarged flow actor ($1024^{\times4}$,
$30$ flow steps). Task lists, the pooling rule, and hyperparameters are in
Appendices~\ref{app:inventory} and~\ref{app:hyper}.

\subsection{Comparisons}
\label{sec:comparisons}

All agents share the QC-FQL actor (network, flow-matching and distillation
losses), optimizer, and environment-step budget; they differ in the critic,
in how the chunk is executed, and in the number $N$ of ranked candidates.

\textbf{QC} is QC-FQL, executing one student sample: on BiGym the
released, unclamped agent; on DexJoCo we trained only the clamped agent, so
QC there is an earlier batch of QC$_{\mathrm{cal}}$.
\textbf{QC$_{\mathrm{cal}}$} adds FQC's value clamp.
\textbf{QC$_{\mathrm{cal}}$${+}$BoN} also ranks $32$ student candidates with
the single critic, both to act and in the target, as FQC does; it isolates
ranking from factoring.
The \textbf{open-loop split} trains FQC's two critics and ranks the same
candidates but executes the whole chunk open-loop (second line
of~\eqref{eq:match}). The \textbf{partial re-plan} is its mirror:
QC$_{\mathrm{cal}}$${+}$BoN's critic, clamp, and ranking with FQC's
executor, which at the mid-chunk re-plan ranks full chunks with the one
critic; its buffer stores the chunk proposed at the slow boundary (third
line of~\eqref{eq:match}). With QC$_{\mathrm{cal}}$${+}$BoN and FQC, these
two cross one or two critics with one or two execution horizons
(Figure~\ref{fig:match}a).
\textbf{FQC$_{\setminus\chi}$} drops only $\chi$ from the fast head.
\textbf{FQC$_{\mathrm{add}}$} is an additive variant that differs from FQC
in three places: its fast head does not read $\chi$, its fast target is
single-phase, and its mid-chunk bootstrap averages the values of two
candidate continuations instead of using the one the executor plays; it is
therefore not the $\chi$ ablation. Each remaining control in
Table~\ref{tab:ablate8} changes one thing: critic capacity
(\textbf{QC$_{\mathrm{cm}}$}, a four-member instead of a two-member ensemble,
approximately matching FQC's two heads in parameter count), a shorter shared
horizon (\textbf{QC$_{\mathrm{cal}}$${+}$replan $4$} re-plans every coordinate
every $4$ steps; \textbf{$H{=}4$} retrains at horizon $4$), ranking for these
controls (${+}$BoN) or none for FQC ($N{=}1$), the executor without the
clamp or $\chi$ (\textbf{FQC-cadence}), and the split (the
\textbf{complementary split} swaps $\mathcal{S}$ and $\mathcal{F}$; the
\textbf{random partition} is one fixed draw, and Section~\ref{sec:partition}
adds two more). We also run \textbf{DQC} \citep{li2025dqc} with its original
recipe and at our budget (Section~\ref{sec:dqc}), and same-budget RLPD and
IQL (Appendix~\ref{app:neighbors}).

\paragraph{Protocol.}
Every cell is a $200$-episode evaluation. Tables report the mean $\pm$ $1$
s.d.\ over five training seeds ($51001$--$51005$) of the per-seed pooled
mean: on DexJoCo the mean of the last five online evaluations, on BiGym the
$600$K checkpoint. Grey cells use seeds $51001$--$51003$. We call the
switch from offline to online training the handover.

\begin{table}[t]
\caption{\textbf{Single-critic controls and other variants.} $N$: candidate
chunks ranked per decision ($1$: the released QC-FQL sample); the two-by-two
designs are in Figure~\ref{fig:match}(a). Pooled success, protocol of
Section~\ref{sec:comparisons}: mean $\pm$ $1$ s.d.\ over five seeds (per
task in Appendix~\ref{app:pertask}, per seed in Appendix~\ref{app:seeds});
grey: seeds $51001$--$51003$, mean only. $^\ddagger$~On BiGym, evaluation
only, on the $H{=}8$ QC$_{\mathrm{cal}}$ checkpoints. $^{\S}$~An earlier
batch of the clamped QC$_{\mathrm{cal}}$ agent; no unclamped QC was trained
on DexJoCo. ---: not run.}
\centering\footnotesize
\setlength{\tabcolsep}{4.4pt}
\newcommand{\three}[1]{\textcolor{black!50}{#1}}
\newcommand{\grp}[1]{\multicolumn{5}{@{}l}{\scriptsize\itshape #1}\\[1pt]}
\begin{tabular}{@{}llccc@{}}
\toprule
variant & what it changes & $N$ & DexJoCo (7) & BiGym (8) \\
\midrule
\textbf{FQC} & two critics, two horizons & $32$ & $\mathbf{0.327\pm0.014}$ & $\mathbf{0.480\pm0.076}$ \\
\midrule
\grp{one critic with the same ranking}
QC$_{\mathrm{cal}}$${+}$BoN & one critic, one horizon & $32$ & $0.231\pm0.038$ & $0.440\pm0.067$ \\
QC$_{\mathrm{cal}}$${+}$BoN, $H{=}4$ & retrained at horizon $4$ & $32$ & $0.232\pm0.039$ & $0.364\pm0.040$ \\
QC$_{\mathrm{cm}}$${+}$BoN & capacity-matched critic & $32$ & $0.271\pm0.039$ & $0.441\pm0.092$ \\
\midrule
\grp{Q-chunking: one critic, one horizon, one sample}
QC & QC-FQL, no clamp on BiGym & $1$ & $0.083\pm0.017^{\S}$ & $0.292\pm0.011$ \\
QC$_{\mathrm{cal}}$ & $+$ FQC's clamp & $1$ & $0.102\pm0.007$ & $0.302\pm0.027$ \\
QC$_{\mathrm{cm}}$ & $+$ capacity-matched critic & $1$ & $0.117\pm0.009$ & $0.318\pm0.060$ \\
QC$_{\mathrm{cal}}$${+}$replan $4$ & every coordinate re-planned every $4$ steps & $1$ & $0.065\pm0.013$ & $0.279\pm0.054$$^\ddagger$ \\
QC$_{\mathrm{cal}}$, $H{=}4$ & retrained at horizon $4$ & $1$ & --- & $0.060\pm0.014$ \\
QC, $H{=}4$ & retrained at horizon $4$ & $1$ & --- & $0.047\pm0.036$ \\
\midrule
\grp{other two-horizon variants}
FQC, $N{=}1$ & FQC without ranking & $1$ & $0.137\pm0.008$ & \three{$0.352$} \\
FQC-cadence & keeps the executor; no clamp, no $\chi$ & $32$ & $0.295\pm0.028$ & \three{$0.370$} \\
FQC$_{\mathrm{add}}$ & additive fast head (Section~\ref{sec:comparisons}) & $32$ & $0.308\pm0.033$ & $0.400\pm0.042$ \\
FQC$_{\setminus\chi}$ & no $\chi$ & $32$ & $0.340\pm0.018$ & $0.432\pm0.047$ \\
complementary split & hand slow / arms slow & $32$ & $0.314\pm0.026$ & $0.482\pm0.039$ \\
random partition & one fixed draw ($|\mathcal{S}|$-matched on DexJoCo) & $32$ & $0.292\pm0.031$ & $0.477\pm0.062$ \\
\midrule
\grp{decoupled Q-chunking (Section~\ref{sec:dqc})}
DQC, original recipe & $1$M offline ${+}$ $500$K online & $32$ & \three{$0.136$} & \three{$0.125$} \\
DQC, matched budget & this paper's budget & $32$ & \three{$0.072$} & $0.049\pm0.034$ \\
\bottomrule
\end{tabular}
\label{tab:ablate8}
\label{tab:dexladder}
\label{tab:partition}
\end{table}

\subsection{Must the critics match execution?}
\label{sec:match}

\FigMatch
Figure~\ref{fig:match}(a) crosses one or two critics with one or two
execution horizons under the same actor, clamp, and ranking. Re-planning the
fast factor pays off only with two critics, and splitting the critic without
the re-plan does not help either: the open-loop split sits below
QC$_{\mathrm{cal}}$${+}$BoN on both suites. The difference between the two
re-planning gains is positive on every seed of both suites,
as~\eqref{eq:match} predicts. On BiGym,
deploying the QC$_{\mathrm{cal}}$${+}$BoN checkpoints with the partial
re-plan already gives $0.369$, so there most of the loss appears when the
whole-chunk critic ranks re-planned candidates.

\subsection{How does FQC compare with Q-chunking?}
\label{sec:dex}
\label{sec:bigym}

With $32$ candidates per decision, FQC reaches $0.327$ on
DexJoCo against $0.231$ for the single critic
(QC$_{\mathrm{cal}}$${+}$BoN), ahead on every seed, and $0.480$ against
$0.440$ on BiGym, within seed spread (Table~\ref{tab:ablate8}; learning
curves in Figure~\ref{fig:handover}; per task in
Appendix~\ref{app:pertask}). Figure~\ref{fig:match}(b) repeats the
comparison at other numbers of candidates: FQC's mean is higher at every $N$
on both suites, and on DexJoCo the paired $95\%$ interval excludes zero at
$N{=}1$, $4$ and $32$ (Appendix~\ref{app:equalrank}). Against Q-chunking with
one sample (QC$_{\mathrm{cal}}$), every FQC seed scores above every
QC$_{\mathrm{cal}}$ seed on both suites (exact two-sided Mann--Whitney test,
$p=0.008$, the smallest attainable with five seeds per arm), and the IQM
intervals are disjoint (Appendix~\ref{app:stats}); FQC's seed spread on
BiGym is larger. On DexJoCo the earlier batch of the same clamped agent (QC
in Table~\ref{tab:ablate8}) shows the run-to-run variation on this suite.
Over all $39$ BiGym tasks the order is the same, and the $31$ tasks outside
the pool tie (Appendix~\ref{app:inventory}).

\paragraph{The gain appears during online fine-tuning.}
\label{sec:giveback}
\FigHandover
On DexJoCo every agent reaches the handover from a comparable offline
checkpoint (Figure~\ref{fig:handoveradd}). The million online steps then add
$+0.234$ to FQC and $-0.003$ to QC, which falls below its own offline checkpoint on
\texttt{click\_mouse}, \texttt{pick\_bucket} and \texttt{fold\_glasses}
while FQC shows no comparable drop
(Appendix~\ref{app:pertask}). On BiGym, FQC likewise separates from
QC$_{\mathrm{cal}}$ after the handover. Every curve carries the clamp, so
the clamp does not produce the rise.

\paragraph{Ranking accounts for part of the gain.}
\label{sec:ablate}
In the one-sample block of Table~\ref{tab:ablate8}, every single-horizon
variant that executes one student sample --- long or
short, clamped or not (unclamped only on BiGym), larger or not --- sits near
or below QC$_{\mathrm{cal}}$. Extra critic capacity (QC$_{\mathrm{cm}}$)
does not produce the FQC margin at one sample, and with ranking
(QC$_{\mathrm{cm}}$${+}$BoN) it recovers less than half of it on DexJoCo and
none on BiGym; re-planning every coordinate every $4$
steps (eval-only on BiGym, trained on DexJoCo) stays with the single-sample
variants; and retraining at horizon $4$ collapses the BiGym pool at one
sample, since one
short horizon for every coordinate backs up over fewer steps; with
ranking, horizon $4$ is level with horizon $8$ on DexJoCo and below it on
BiGym. Giving the
single critic FQC's ranking is the largest single step on both suites:
QC$_{\mathrm{cal}}$${+}$BoN reaches $0.231$ on DexJoCo and $0.440$ on BiGym.

\paragraph{Two execution-matched horizons add to ranking on DexJoCo.}
With the same ranking, FQC stays above QC$_{\mathrm{cal}}$${+}$BoN on all
five DexJoCo seeds, by more than the two batches of the clamped single
critic differ, and every variant in the two-horizon block of Table~\ref{tab:ablate8} does so seed for seed
(FQC-cadence, without the clamp, on four of five). In
Figure~\ref{fig:handover}(a) QC$_{\mathrm{cal}}$${+}$BoN also climbs online,
and FQC pulls away from it after the first online evaluation. On BiGym FQC
and the complementary and random splits sit above it within seed spread, with
FQC ahead on three of five seeds, while FQC$_{\mathrm{add}}$ and
FQC$_{\setminus\chi}$ do not; there the effect of two horizons depends on
the task rather than on the split: on \texttt{dishwasherclosetrays} FQC and
the complementary and random splits all lead it by a wide margin, and on
\texttt{removesandwich} all three trail it. With ten seeds on
\texttt{dishwasherclosetrays}, FQC stays ahead (Welch $p=0.025$) and its mean
is higher at every $N$ on this task; without this task, FQC's seven-task
BiGym mean is below the single critic's (Appendix~\ref{app:equalrank}).

\paragraph{DQC and same-budget neighbors stay below FQC.}
\label{sec:dqc}
DQC \citep{li2025dqc} re-plans every coordinate together on the shorter
horizon with its own critic and value losses, and ranks $32$ candidates.
With its original recipe ($1$M offline steps at batch size $4096$,
followed by our $500$K online steps; three seeds) and at this paper's
budget, it is below FQC on every seed (Table~\ref{tab:ablate8},
Appendix~\ref{app:dqc}). DQC is the strongest method at the end of the
offline phase and does not gain online, where FQC gains most of its
success. The single-critic control that re-plans every coordinate on the
short horizon with FQC's ranking, QC$_{\mathrm{cal}}$${+}$BoN at
$H{=}4$, is also below FQC on both suites. Same-budget RLPD and IQL
sit below QC on both suites (Appendix~\ref{app:neighbors}).

\subsection{How do the split and $\chi$ affect performance?}
\label{sec:partition}

\paragraph{The embodiment split is a good default, not a requirement.}
The complementary runs swap $\mathcal{S}$ and $\mathcal{F}$ and change
nothing else; the random partition is one fixed draw, $|\mathcal{S}|$-matched
on DexJoCo. On DexJoCo the default sits slightly above the complementary
swap, which sits above the random split, and every assignment is still
carried by \texttt{click\_mouse}, \texttt{water\_plant} and
\texttt{hammer\_nail}. On BiGym the three assignments are within seed
spread of one another and of QC$_{\mathrm{cal}}$${+}$BoN. On DexJoCo
all three stay above it seed for seed, consistent with the gain coming
from two execution-matched horizons rather than from which part is slow;
the embodiment default adds a little there. Per task, the default split leads on
\texttt{water\_plant}, \texttt{hammer\_nail} and \texttt{dishwasherclose};
on \texttt{click\_mouse} and \texttt{dishwasherclosetrays}, the tasks with
the largest gains, the swap does at least as well. Two further
random draws per suite (three seeds each) do not exceed the default on
either suite, and on DexJoCo every split stays above
QC$_{\mathrm{cal}}$${+}$BoN (Appendix~\ref{app:equalrank}).

\paragraph{The input $\chi$ is optional.}
\label{sec:chiscope}
FQC$_{\setminus\chi}$ keeps the two-phase target, the clamp, and the
executor. At five seeds it is within
one seed-s.d.\ of FQC on BiGym and ahead of it on DexJoCo, so $\chi$ is not
resolved from the rest of the package. This agrees with the saved BiGym
critics: the fast head's value moves with $\chi$ by a few percent of how
much it moves with the fast block (Table~\ref{tab:osc}), so $\chi$ rarely changes the $\arg\max$. We
therefore treat $\chi$ as optional; the headline FQC keeps it because
Proposition~\ref{prop:augmdp}(ii) is exact for it.

\subsection{Real-robot experiment}
\label{sec:robot}

\FigRobot
We ran FQC and QC$_{\mathrm{cal}}$${+}$BoN on a Unitree G1 humanoid with an
Inspire dexterous hand (Figure~\ref{fig:robot}). The task is to pull one tissue out of a pop-up
tissue box: the right arm ($7$ joints, the slow factor) moves the hand
above the box, four finger motors (the fast factor) pinch the top tissue,
and the arm pulls it out. The policy observes the robot state and the
position $(x,y,z)$ of the tissue relative to the robot, and runs at $15$\,Hz. Both methods use the same $20$ teleoperated demonstrations, the
same actor, $200$K offline steps, and $32$ candidates per decision.
We freeze each policy for $20$ trials before online training and after
$50$ and $100$ online episodes. FQC leads at all three checkpoints:
$13$ versus $8$, $10$ versus $6$, and $17$ versus $14$ successes,
respectively ($40$ versus $28$ in total; Figure~\ref{fig:robot}b). One
decision takes at most $2.8$\,ms of the $66.7$\,ms control period
(Appendix~\ref{app:robot}); videos of FQC are on the project page, \url{https://fqc.zecheng.uk}.

\section{Discussion}
\label{sec:conclusion}

A robot can revise its grip without changing its arm trajectory. FQC
scores each part of that plan up to its next decision. Neither splitting
the critic alone nor re-planning alone reliably improves pooled success.
Together they improve on the ranked baseline on DexJoCo, but we cannot
resolve a difference on BiGym.

\paragraph{Limitations.}
\begin{itemize}[leftmargin=1.3em, itemsep=1pt, topsep=1pt]
  \item The split and the horizons are fixed before training. We test the
        embodiment split, its swap, and three random draws per suite
        (Section~\ref{sec:partition}), and a grid of horizon pairs
        (Appendix~\ref{app:hgrid}): $(H,H_f)=(8,4)$ is the best pair on both
        suites, and with $H{=}16$ or $H_f{=}2$ FQC is on par with or below the
        single critic. Learning the split, choosing each factor's horizon per
        state as adaptive chunking does for the whole vector, and a third
        factor with its own critic are natural next steps.
  \item At a slow boundary, each critic marginalizes over the other factor's
        simultaneously selected actions. This may limit how well the critics
        capture coordination between factors, particularly for long chunks
        or tightly coupled manipulation.
  \item The slow commitment has no termination condition, so tasks in which
        the base or the arm must react within $H$ steps are outside its
        scope; and we ran FQC only with the QC-FQL actor.
  \item The evidence is concentrated: the DexJoCo margin is carried by three
        of the seven pooled tasks, FQC does not lift the $26$ jointly floored
        BiGym tasks (Appendix~\ref{app:floored}), a sign test over tasks is
        not significant (Appendix~\ref{app:stats}), two horizons add to
        ranking on DexJoCo but not measurably on BiGym, and at five seeds
        $\chi$ is not resolved from the rest of the package
        (Section~\ref{sec:chiscope}).
\end{itemize}

\clearpage
\subsection*{Acknowledgements}

We thank WorldLeap for the GPUs used in the experiments.

\subsection*{AI use statement}

In this work we used generative AI tools (Cursor agents) to help
implement the method and interpret results against the evaluation logs.
We have not used generative AI tools to develop the theoretical
framing, formulate the mathematical claims, write the proofs, generate
synthetic datasets, or translate the manuscript; qualitative data
analysis does not apply.
Additionally, we used generative AI tools to draft and edit the
paper, to create and modify the TikZ/pgfplots figures, to write and
edit training, evaluation, and table-recompute code, and to search
and format literature.
Every reported number was recomputed from the raw evaluation logs;
AI-assisted code and prose were checked by the authors before
inclusion.
We take responsibility for the final content of this work, including
text, claims, and artifacts produced with the aid of generative AI.

\subsection*{Reproducibility statement}

The algorithm is specified in Appendix~\ref{app:algo}; the proofs
are in Appendix~\ref{app:proofs}; shared hyperparameters are in
Appendix~\ref{app:hyper}. The DexJoCo and BiGym task inventories are
Appendix~\ref{app:inventory}. See \href{https://fqc.zecheng.uk/\#code}{the project page}
for FQC training, evaluation and playback resources. The public QC-FQL
release \citep{li2025qchunking} executes one sample. Our main comparison
adds the clamp and best-of-$32$ ranking (Section~\ref{sec:comparisons}).

\appendix
\section*{Appendix overview}
\begin{tabular}{@{}l@{\hspace{8pt}}p{.9\linewidth}@{}}
\ref{app:algo} & Implementation details: networks, the execution loop, and the losses.\\
\ref{app:hyper} & Hyperparameters.\\
\ref{app:proofs} & Proofs of Proposition~\ref{prop:augmdp} and Lemma~\ref{lem:clip}.\\
\ref{app:rank} & Ranking with one head instead of $J$.\\
\ref{app:inventory} & Task inventories, the pooling rule, and renders of the pooled tasks.\\
\ref{app:prov} & Evaluation protocol of the BiGym cells.\\
\ref{app:floored} & Floored tasks.\\
\ref{app:base} & Critics $\times$ execution horizons: what each design executes and scores, and paired contrasts.\\
\ref{app:pertask} & Per-task results.\\
\ref{app:seeds} & Per-seed pooled means.\\
\ref{app:stats} & Aggregate statistics: tests, interquartile means, and a sign test.\\
\ref{app:equalrank} & Equal ranking, capacity, random partitions, and ten seeds on two tasks.\\
\ref{app:hgrid} & Horizon grid.\\
\ref{app:dqc} & Decoupled Q-chunking with its original recipe and at our budget.\\
\ref{app:neighbors} & Same-budget non-QC neighbors (RLPD and IQL).\\
\ref{app:bc} & Displacement from behavior cloning.\\
\ref{app:extrafigs} & Additional figures: learning curves per task, FQC$_{\mathrm{add}}$ during training, and OGBench.\\
\ref{app:robot} & Real-robot experiment: hardware, data, latency, and a probe of the two critics.\\
\ref{app:related} & Extended related work.
\end{tabular}

\section{Implementation details}
\label{app:algo}

\paragraph{Networks.}
Each critic is the released Q-chunking value network: concatenate the
observation with a flattened action block, then a $512^{\times 4}$ MLP
with LayerNorm. $Q_{\mathrm{slow}}$ takes
$\dim(s)+H|\mathcal{S}|$ inputs and $Q_{\mathrm{fast}}$ takes
$\dim(s)+H_f|\mathcal{S}|+1+H_f|\mathcal{F}|$
(Figure~\ref{fig:criticio}): $\chi=a[H_f{:}H,\mathcal{S}]$ is always an
$H_f\times|\mathcal{S}|$ slot, a scalar $c\in\{0,1\}$ marks whether that slot
is committed, and $a_{\mathcal{F}}$ is the $H_f$-step fast block. On BiGym
($\dim(s)=70$, $|\mathcal{S}|=4$, $|\mathcal{F}|=12$) that is $102$ and
$70+16+1+48=135$; on DexJoCo \texttt{hammer\_nail}
($\dim(s)=38$, $|\mathcal{S}|=6$, $|\mathcal{F}|=16$) it is $86$ and
$38+24+1+64=127$. At a
slow boundary $\chi=\varnothing$ is encoded by zero-filling the slot
and setting $c=0$; at a mid-chunk re-plan the slot holds the committed
slow remainder and $c=1$. This is one network of fixed width, not two
nets and not the student's proposed slow tail. Neither head sees the
other factor's columns, so neither has an action-gradient on them; the
disjointness is structural. The flow teacher and one-step student are
those of QC-FQL, trained with the same flow-matching and distillation losses,
with the single critic's $Q$ in the student objective replaced by
$J$ from~\eqref{eq:score}:
\begin{equation}
  \mathcal{L}_{\mathrm{actor}}(\psi,\xi)
    = \mathcal{L}_{\mathrm{flow\text{-}BC}}(\xi)
      + \alpha\,\mathcal{L}_{\mathrm{distill}}(\psi,\xi)
      - w\cdot\mathbb{E}_{s,z}\!\left[J\big(s,\mu_\psi(s,z)\big)\right],
  \label{eq:actor}
\end{equation}
with $\alpha=100$ and $w=2$.

\FigCriticIO

\paragraph{Execution, more completely.}
Let $\mu_\psi(s,z)\in\mathbb{R}^{H\times D}$ denote the one-step student. At a
slow boundary:
\begin{enumerate}[leftmargin=*, itemsep=1pt]
  \item Draw $32$ candidates from the student, score them
        by~\eqref{eq:score}, and keep $a^{\star}$.
  \item Commit $a^{\star}[0{:}H,\mathcal{S}]$. Execute
        $\big(a^{\star}[0{:}H_f,\mathcal{S}],\,a^{\star}[0{:}H_f,\mathcal{F}]\big)$
        for $H_f$ steps.
  \item At $s_{t+H_f}$, draw $32$ new candidates, freeze the committed slow
        remainder $\chi$, and $\arg\max$ over $Q_{\mathrm{fast}}(s,\chi,\cdot)$. Execute the
        new fast sub-block together with the remaining slow sub-block
        $a^{\star}[H_f{:}H,\mathcal{S}]$.
\end{enumerate}
The open-loop split is the same pipeline with step 3 deleted: the
original $a^{\star}[H_f{:}H,\mathcal{F}]$ is executed open-loop, which is
the unscored block in Figure~\ref{fig:anatomy} (Appendix~\ref{app:base}).
QC$_{\mathrm{cal}}$${+}$BoN runs step 1 with its single critic in place of
$J$, executes the whole chunk open-loop for $H$ steps, and uses the same
rule as $\pi$ in its target. The partial re-plan runs all three steps
with its single critic: step 1 as QC$_{\mathrm{cal}}$${+}$BoN, and in step 3
it overwrites each candidate's first $H{-}H_f$ slow rows with $\chi$ and
ranks the full chunks by $Q(s,a[0{:}H])$; its buffer stores the chunk
proposed in step 1. QC and QC$_{\mathrm{cal}}$ execute one student
sample, as released.

\section{Hyperparameters}
\label{app:hyper}

\begin{table}[h]
\centering\small
\begin{tabular}{lp{0.42\linewidth}}
\toprule
& value \\
\midrule
discount $\gamma$ & $0.99$ \\
slow / QC chunk length $H$ & $8$ \\
fast chunk length $H_f$ & $4$ \\
flow-BC distillation weight $\alpha$ & $100$ \\
value weight $w$ in~\eqref{eq:actor} & $2$ \\
critic ensemble & $2$, mean aggregation \\
batch size & $256$ \\
demo / replay mixture & $50/50$ \\
offline ${+}$ online steps (BiGym) & $100$K ${+}$ $500$K \\
offline ${+}$ online steps (DexJoCo) & $500$K ${+}$ $1$M \\
training seeds (BiGym / DexJoCo) & $5$ / $5$ ($51001$--$51005$; curve seeds in the figure captions) \\
evaluation episodes (BiGym) & $200$, seeds $53000$--$53199$ \\
evaluation episodes (DexJoCo) & $200$ per checkpoint ($100$K offline grid and $\sim100$K online); the table statistic is the last-five online mean \\
OGBench eval & $10$ episodes, seed $51001$; plotted arms $H{=}5$ (suite default) \\
actor (DexJoCo only, both methods) & $1024^{\times4}$ flow actor, $30$ steps \\
critic MLP & $512^{\times 4}$ ${+}$ LayerNorm \\
optimizer / actor-critic lrs & as in released QC-FQL \\
candidates ranked per decision $N$ & $32$: FQC and its variants, open-loop split, partial re-plan, QC$_{\mathrm{cal}}$${+}$BoN, DQC; $1$: QC, QC$_{\mathrm{cal}}$, QC$_{\mathrm{cm}}$, replan $4$, $H{=}4$ \\
\bottomrule
\end{tabular}
\caption{Hyperparameters shared with released QC-FQL unless noted. FQC does not
tune a separate learning rate, ensemble size, or $\alpha$.}
\label{tab:hyper}
\end{table}

\paragraph{Extending FQC to whole-body manipulation.}
HumanoidBench \citep{sferrazza2024humanoidbench} supports whole-body
manipulation but lacks the demonstrations our training procedure requires.
By contrast, BiGym~2.0 \citep{zhang2026bigym2} provides 60 human VR
demonstrations per task. The same frozen controller runs during data
collection, training and evaluation. This setting would let us test whether
three decision horizons, one each for body motion, reaching and grasping,
improve on two.

\section{Proofs}
\label{app:proofs}

\subsection{Proof of Proposition~\ref{prop:augmdp}}

\emph{(i).} Between consecutive decision epochs the system is driven by a
fixed rule of the current augmented state and the decision. At a slow boundary
($\chi=\varnothing$) the decision is a full chunk $a\in\mathbb{R}^{H\times D}$;
the executor plays $\big(a[0{:}H_f,\mathcal{S}],a[0{:}H_f,\mathcal{F}]\big)$
for $H_f$ environment steps and stores $\chi'=a[H_f{:}H,\mathcal{S}]$. At a
mid-chunk epoch the decision is a fast block
$a_{\mathcal{F}}\in\mathbb{R}^{H_f\times|\mathcal{F}|}$; the executor plays
$(\chi,a_{\mathcal{F}})$ for $H_f$ steps and the next epoch is a slow boundary
($\chi'=\varnothing$). In both cases the distribution of the next augmented
state depends only on $(\tilde{s},\text{decision})$, through the environment
kernel and this bookkeeping, so the decision-epoch process is an MDP over
$\tilde{s}$ with an alternating epoch type readable from $\chi$. The FQC
executor selects each decision by a fixed rule of $\tilde{s}$ (candidates
drawn from $\mu_\psi(\cdot\mid s)$, slow remainder frozen when
$\chi\neq\varnothing$, ranked by the deployed score), hence it is a stationary
policy on this MDP. \hfill$\square$

\emph{(ii).} At a mid-chunk epoch with state $\tilde{s}=(s,\chi)$, playing
$a_{\mathcal{F}}$ yields the reward prefix $R_{t:t+H_f}$ and the next epoch
state $(s_{t+H_f},\varnothing)$, at which the deployed rule takes the decision
whose fast block is $\pi(s_{t+H_f},\varnothing)[0{:}H_f,\mathcal{F}]$. The
one-epoch Bellman consistency condition for the deployed policy is therefore
exactly~\eqref{eq:yfast} with the critic reading
$(\tilde{s},a_{\mathcal{F}})$: every executed fast coordinate is part of the
decision, every executed slow coordinate is part of $\tilde{s}$ (the
remainder $\chi$), and the bootstrapped continuation is the decision actually
taken at the next epoch. At a slow boundary the decision is the whole chunk
and the fast head reads only its fast block, so there it fits the average of
the target over the slow block selected with it, as in part~(iii). Without
per-factor execution no decision occurs at $t+H_f$, and the target evaluates a
continuation the executor never plays (second line of~\eqref{eq:match}). \hfill$\square$

\emph{(iii).} This is the $\chi$-omitted fast head
(FQC$_{\setminus\chi}$ in Table~\ref{tab:ablate8}), not
FQC$_{\mathrm{add}}$ (Section~\ref{sec:comparisons}). Squared-loss regression of the targets on inputs
$(s,a_{\mathcal{F}})$ converges, over the training distribution, to the
conditional mean of the target given those inputs. Conditioning on
$\tilde{s}=(s,\chi)$ refines this to $Q(\tilde{s},a_{\mathcal{F}})$; omitting
$\chi$ yields
$Q^{\mathrm{marg}}(s,a_{\mathcal{F}})
 =\mathbb{E}\big[Q(\tilde{s},a_{\mathcal{F}})\mid s,a_{\mathcal{F}}\big]$
with $\chi$ drawn from its conditional distribution under the data-generating
policy. For the regret bound, write
$\varepsilon(a_{\mathcal{F}})
 =\operatorname{osc}_{\chi}Q(s,\chi,a_{\mathcal{F}})$
over the support of $\chi\mid s$. Since $Q^{\mathrm{marg}}(s,a_{\mathcal{F}})$ is an
average of $Q(s,\cdot,a_{\mathcal{F}})$ over that support,
$|Q(s,\chi,a_{\mathcal{F}})-Q^{\mathrm{marg}}(s,a_{\mathcal{F}})|
 \le\varepsilon(a_{\mathcal{F}})$ for every $\chi$ in the support. Let
$\hat{a}=\arg\max Q^{\mathrm{marg}}$ and $a^{*}=\arg\max_{a}Q(s,\chi,a)$ over the same
candidate set. Then
$Q(s,\chi,\hat{a})
 \ge Q^{\mathrm{marg}}(s,\hat{a})-\varepsilon(\hat{a})
 \ge Q^{\mathrm{marg}}(s,a^{*})-\varepsilon(\hat{a})
 \ge Q(s,\chi,a^{*})-\varepsilon(a^{*})-\varepsilon(\hat{a})
 \ge Q(s,\chi,a^{*})-2\max_{a}\varepsilon(a)$. \hfill$\square$

\begin{lemma}[Valid clipping is never a step away from the target]
\label{lem:clip}
Let $V^{\dagger}$ be any value function satisfying the bounds pointwise,
$\underline{v}(s')\le V^{\dagger}(s')\le 1$. Then
(a) the target operator with the clipped bootstrap~\eqref{eq:calib} remains a
$\gamma^{H_f}$-contraction in $\|\cdot\|_{\infty}$;
(b) for every $s'$,
$\;|\mathrm{clip}(V(s'),\underline{v}(s'),1)-V^{\dagger}(s')|
   \le |V(s')-V^{\dagger}(s')|$,
so clipping never moves the bootstrap away from any value the bounds admit;
and (c) on demonstration states the floor $\gamma^{k(s')}$ is the Monte-Carlo
return of the demonstrating policy, which lower-bounds $V^{\star}$ under the
sparse absorbing reward --- the Cal-QL bound \citep{nakamoto2023calql}
specialized to sparse success, so the bounds are valid whenever the
demonstrations succeed.
\end{lemma}

\paragraph{Is the bound vacuous? A measurement.}
Under the paper's reward model $V^{\star}\in[0,1]$, so the trivial bound on
one-step selection regret is $1$ and part~(iii) says nothing unless the
oscillation is far below $0.5$. The quantity is cheap to evaluate from a saved
critic, so we evaluate it. For each of $64$ demonstration states we draw
proposals from the deployed one-step student, read off the committed
slow remainders $\chi^{(j)}=a^{(j)}[H_f{:}H,\mathcal{S}]$ and the
fast blocks $a_{\mathcal{F}}^{(k)}$, and evaluate
$Q_{\mathrm{fast}}(s,\chi^{(j)},a_{\mathcal{F}}^{(k)})$ on the product
grid of remainders and fast blocks.

\begin{table}[h]
\centering\footnotesize
\begin{tabular}{lccc}
\toprule
task (seed $51001$ unless noted) & $\max_{a}\operatorname{osc}_{\chi}Q$ (median) & bound $2\max\operatorname{osc}$ & spread over $a_{\mathcal{F}}$ at fixed $\chi$ \\
\midrule
\texttt{moveplate}            & $0.0007$ & $0.0015$ & $0.0154$ \\
\texttt{moveplate} (s$51002$) & $0.0005$ & $0.0011$ & $0.0116$ \\
\texttt{wallcupboardopen}     & $0.0011$ & $0.0022$ & $0.0417$ \\
\texttt{dishwasherclosetrays} & $0.0006$ & $0.0012$ & $0.0065$ \\
\texttt{drawertopopen}        & $0.0004$ & $0.0008$ & $0.0101$ \\
\texttt{dishwasherclose}      & $0.0007$ & $0.0014$ & $0.0119$ \\
\bottomrule
\end{tabular}
\caption{Measured oscillation of the $\chi$-conditioned fast head, $600$K
checkpoints, $64$ demonstration states. Computed from the saved $600$K
critics on $64$ demonstration states.}
\label{tab:osc}
\end{table}

Two readings, and we take both. The bound is \emph{not} vacuous: at
$2\max\operatorname{osc}\approx 10^{-3}$ it is three orders of magnitude below
the trivial bound, so Proposition~\ref{prop:augmdp}(iii) does constrain the
$\chi$-omitted head's selection regret here. But the same measurement says the
constraint is loose in the direction that matters for us: the value moves
$4$--$11\%$ as much when the committed slow plan changes as when the fast block
does, so conditioning on $\chi$ should rarely change the $\arg\max$.
Dropping only $\chi$ is FQC$_{\setminus\chi}$ in Table~\ref{tab:ablate8}.
The measurement is over demonstration states with
$\chi$ drawn from the deployed proposal rule rather than from a rollout
distribution, so it is a proxy for the on-policy oscillation, not that quantity
itself.

\subsection{Proof of Lemma~\ref{lem:clip}}

\emph{(a).} $x\mapsto\mathrm{clip}(x,\ell,u)$ is $1$-Lipschitz for any fixed
$\ell\le u$, so for two bootstrap functions $V_{1},V_{2}$ the clipped targets
differ by at most
$\gamma^{H_f}\|V_{1}-V_{2}\|_{\infty}$ pointwise; the operator inherits the
$\gamma^{H_f}$ modulus of the unclipped one. \hfill$\square$

\emph{(b).} $\mathrm{clip}(\cdot,\ell(s'),1)$ is the projection onto the
interval $[\ell(s'),1]$, which by assumption contains $V^{\dagger}(s')$.
Projection onto an interval can only decrease the distance to any point of the
interval: if $V(s')$ lies inside, the clip is the identity; if outside, the
clip moves $V(s')$ to the nearest endpoint, which lies weakly between $V(s')$
and $V^{\dagger}(s')$. \hfill$\square$

\emph{(c).} On a successful demonstration state $s'$ with $k(s')$ steps to the
absorbing $+1$ terminal, the demonstrating policy's Monte-Carlo return is
exactly $\gamma^{k(s')}$, and $V^{\star}(s')\ge V^{\mathrm{demo}}(s')
=\gamma^{k(s')}$. The ceiling holds because the episode return is at most one
terminal $+1$: $V^{\star}(s')\le 1$. Both bounds require the demonstration to
actually succeed. \hfill$\square$

\section{Ranking by one head}
\label{app:rank}

On the saved $600$K FQC critics of seeds $51001$--$51003$ we change only
the deployed ranking rule: at a slow boundary candidates are ranked by
$Q_{\mathrm{slow}}$ alone or by $Q_{\mathrm{fast}}$ alone instead of
$J$; the mid-chunk rule, the critics, and the actor are unchanged.
Training still used $J$. Table~\ref{tab:rank} is the result: either head
alone lands within about two points of $J$ on the pool. Whether candidates
are ranked at all matters more (QC$_{\mathrm{cal}}$ against
QC$_{\mathrm{cal}}$${+}$BoN in Table~\ref{tab:ablate8}).

\begin{table}[h]
\centering\footnotesize
\begin{tabular}{lccc}
\toprule
task & $Q_{\mathrm{fast}}$ only & $Q_{\mathrm{slow}}$ only & $J$ \\
\midrule
\texttt{dishwasherclosetrays} & $0.835$ & $0.835$ & $0.860$ \\
\texttt{wallcupboardopen} & $0.853$ & $0.823$ & $0.883$ \\
\texttt{drawertopopen} & $1.000$ & $1.000$ & $1.000$ \\
\texttt{moveplate} & $0.815$ & $0.802$ & $0.817$ \\
\texttt{dishwasherclose} & $0.355$ & $0.473$ & $0.452$ \\
\texttt{removesandwich} & $0.025$ & $0.025$ & $0.042$ \\
\texttt{flipsandwich} & $0.000$ & $0.000$ & $0.000$ \\
\texttt{dishwasherloadcups} & $0.017$ & $0.028$ & $0.020$ \\
\midrule
pooled (8) & $0.487$ & $0.498$ & $0.509$ \\
\bottomrule
\end{tabular}
\caption{Deploy-time ranking rule on the BiGym pool, same trained FQC
critics, seeds $51001$--$51003$, $200$ episodes.}
\label{tab:rank}
\end{table}

\section{Task inventories}
\label{app:inventory}

\FigTasks

\paragraph{Relation to each benchmark's published numbers.}
Readers will want to compare our absolute rates against the numbers the two
suites report, so we state why that comparison does not hold. BiGym
\citep{chernyadev2024bigym} reports demonstration-driven baselines averaged over
its full task set, with imitation methods (ACT, Diffusion Policy) well above the
reinforcement-learning ones (DrQ-v2, IQL, AWAC, CQN); DexJoCo
\citep{wang2026dexjoco} reports \emph{only} imitation baselines and no
reinforcement-learning baseline at all, with the strongest around $50\%$
averaged over its suite. Three things differ from our setting: those numbers
average over the whole benchmark while we pool a subset chosen by a
floored/saturated rule; several of them are pixel-based while every agent here
is state-based; and the imitation baselines are trained on far larger
demonstration sets than the $2$--$64$ episodes per task used here. Our
absolute rates therefore measure value models against each other under one
budget, not progress against those published systems, and we do not claim
otherwise.

\paragraph{BiGym, $39$ tasks.}
Table~\ref{tab:bigym39all} is the $39$-task sweep behind
Table~\ref{tab:nine30}.
The main text pools only the eight rows marked \emph{pool}.
Each algorithm has its own column. Pool rows of FQC,
QC$_{\mathrm{cal}}$, and released QC are the five-seed cells of
Table~\ref{tab:nine30}; the eight pool cells of FQC$_{\mathrm{add}}$
are the same five seeds (eight-task mean $0.400\pm0.042$ in
Table~\ref{tab:ablate8}). Every other cell is seeds $51001$--$51003$.
Sat and floor FQC$_{\mathrm{add}}$ cells are the additive variant of
Section~\ref{sec:comparisons}.
Released unclamped QC is complete on all $39$ tasks.
Averaging all $39$ rows, FQC is $0.227$ and QC$_{\mathrm{cal}}$ is
$0.191$. The five saturated tasks are at or near $1$ for both, and the
floor tasks near $0$ for both, so the whole difference comes from the
eight pool tasks.

\begin{table}[ht]
\centering\scriptsize
\setlength{\tabcolsep}{3pt}
\begin{tabular}{lccccc}
\toprule
task & FQC & FQC$_{\mathrm{add}}$ & QC$_{\mathrm{cal}}$ & QC & status \\
\midrule
\texttt{dishwasherclosetrays} & $0.784$ & $0.516$ & $0.095$ & $0.019$ & pool \\
\texttt{wallcupboardopen} & $0.804$ & $0.754$ & $0.479$ & $0.622$ & pool \\
\texttt{drawertopopen} & $1.000$ & $1.000$ & $0.903$ & $0.880$ & pool \\
\texttt{moveplate} & $0.811$ & $0.684$ & $0.815$ & $0.763$ & pool \\
\texttt{dishwasherclose} & $0.376$ & $0.135$ & $0.034$ & $0.021$ & pool \\
\texttt{removesandwich} & $0.042$ & $0.083$ & $0.015$ & $0.004$ & pool \\
\texttt{flipsandwich} & $0.000$ & $0.018$ & $0.000$ & $0.001$ & pool \\
\texttt{dishwasherloadcups} & $0.021$ & $0.008$ & $0.073$ & $0.028$ & pool \\
\midrule
\texttt{drawersallclose} & $1.000$ & $1.000$ & $1.000$ & $1.000$ & sat \\
\texttt{drawertopclose} & $1.000$ & $1.000$ & $1.000$ & $1.000$ & sat \\
\texttt{reachtarget} & $1.000$ & $1.000$ & $1.000$ & $1.000$ & sat \\
\texttt{reachtargetdual} & $0.985$ & $1.000$ & $1.000$ & $1.000$ & sat \\
\texttt{wallcupboardclose} & $1.000$ & $1.000$ & $1.000$ & $1.000$ & sat \\
\midrule
\texttt{cupboardscloseall} & $0.000$ & $0.000$ & $0.000$ & $0.000$ & floor \\
\texttt{cupboardsopenall} & $0.000$ & $0.000$ & $0.000$ & $0.000$ & floor \\
\texttt{dishwasherloadcutlery} & $0.000$ & $0.000$ & $0.000$ & $0.000$ & floor \\
\texttt{dishwasherloadplates} & $0.000$ & $0.000$ & $0.002$ & $0.000$ & floor \\
\texttt{dishwasheropen} & $0.000$ & $0.000$ & $0.000$ & $0.002$ & floor \\
\texttt{dishwasheropentrays} & $0.000$ & $0.000$ & $0.000$ & $0.000$ & floor \\
\texttt{dishwasherunloadcups} & $0.013$ & $0.002$ & $0.012$ & $0.000$ & floor \\
\texttt{dishwasherunloadcupslong} & $0.000$ & $0.000$ & $0.000$ & $0.000$ & floor \\
\texttt{dishwasherunloadcutlery} & $0.000$ & $0.000$ & $0.000$ & $0.000$ & floor \\
\texttt{dishwasherunloadcutlerylong} & $0.000$ & $0.000$ & $0.000$ & $0.000$ & floor \\
\texttt{dishwasherunloadplates} & $0.000$ & $0.000$ & $0.000$ & $0.000$ & floor \\
\texttt{dishwasherunloadplateslong} & $0.000$ & $0.000$ & $0.000$ & $0.000$ & floor \\
\texttt{drawersallopen} & $0.000$ & $0.000$ & $0.000$ & $0.000$ & floor \\
\texttt{flipcup} & $0.000$ & $0.000$ & $0.002$ & $0.003$ & floor \\
\texttt{flipcutlery} & $0.003$ & $0.000$ & $0.005$ & $0.002$ & floor \\
\texttt{groceriesstorelower} & $0.000$ & $0.000$ & $0.000$ & $0.000$ & floor \\
\texttt{groceriesstoreupper} & $0.000$ & $0.000$ & $0.000$ & $0.000$ & floor \\
\texttt{movetwoplates} & $0.003$ & $0.002$ & $0.005$ & $0.005$ & floor \\
\texttt{pickbox} & $0.000$ & $0.000$ & $0.000$ & $0.000$ & floor \\
\texttt{putcups} & $0.002$ & $0.000$ & $0.000$ & $0.000$ & floor \\
\texttt{saucepantohob} & $0.000$ & $0.000$ & $0.000$ & $0.000$ & floor \\
\texttt{stackblocks} & $0.000$ & $0.000$ & $0.000$ & $0.000$ & floor \\
\texttt{storebox} & $0.000$ & $0.000$ & $0.000$ & $0.000$ & floor \\
\texttt{storekitchenware} & $0.000$ & $0.000$ & $0.000$ & $0.000$ & floor \\
\texttt{takecups} & $0.000$ & $0.000$ & $0.000$ & $0.000$ & floor \\
\texttt{toastsandwich} & $0.000$ & $0.000$ & $0.000$ & $0.000$ & floor \\
\bottomrule
\end{tabular}
\caption{All $39$ BiGym tasks at $600$K, $200$ episodes. Pool rows of
FQC, FQC$_{\mathrm{add}}$, QC$_{\mathrm{cal}}$, and released QC: five
seeds; all other cells: seeds $51001$--$51003$. One algorithm per
column. FQC: $\chi$-conditioned agent of Table~\ref{tab:nine30}.
FQC$_{\mathrm{add}}$: additive variant of Section~\ref{sec:comparisons}
(eight-task mean $0.400$).
Status \emph{pool} is the eight-task mean $0.480$ vs.\ $0.302$
(QC$_{\mathrm{cal}}$); the $39$-row means are $0.227$ vs.\ $0.191$.
\emph{sat} $=$ every compared method $\ge 0.95$.
\emph{floor} $=$ every compared method $\le 0.01$, with two borderline
cases: \texttt{dishwasherunloadcups} (FQC $0.013$, QC$_{\mathrm{cal}}$
$0.012$) is floored with the other unload tasks, and
\texttt{flipsandwich}, above $0.01$ for FQC$_{\mathrm{add}}$ only
($0.018$), is kept in the pool as a contact task of the eight.
QC is released QC-FQL.
QC$_{\mathrm{cal}}$${+}$BoN was run on the eight pool tasks only
(Table~\ref{tab:nine30}).}
\label{tab:bigym39all}
\end{table}

\paragraph{DexJoCo.}
Table~\ref{tab:dex11} is all eleven tasks. The main-text pool is the
seven tasks that are not at the floor. On \texttt{bimanual\_photograph},
FQC, FQC$_{\mathrm{add}}$ and QC were run under the protocol of
Table~\ref{tab:dex} for seeds $51001$--$51003$, and every evaluation of every run is $0$.
\texttt{bimanual\_assembly}, \texttt{bimanual\_hanoi}, and
\texttt{bimanual\_unlock\_ipad} were not run under that protocol; their
rows are three-seed runs of the same agents with an extended observation
that adds dynamic object state, whose last-five means are at most $0.001$.
The other variants of Table~\ref{tab:ablate8} were not run on these four
tasks. With these rows counted as $0$, an eleven-task mean is
seven-elevenths of the corresponding seven-task mean.

\begin{table}[ht]
\centering\scriptsize
\setlength{\tabcolsep}{4pt}
\begin{tabular}{lcccc}
\toprule
task & \textbf{FQC} & FQC$_{\mathrm{add}}$ & QC & status \\
\midrule
\texttt{click\_mouse} & $0.837$ & $0.821$ & $0.024$ & pool \\
\texttt{water\_plant} & $0.759$ & $0.679$ & $0.425$ & pool \\
\texttt{hammer\_nail} & $0.546$ & $0.476$ & $0.000$ & pool \\
\texttt{pick\_bucket} & $0.095$ & $0.096$ & $0.023$ & pool \\
\texttt{pinch\_tongs} & $0.030$ & $0.056$ & $0.028$ & pool \\
\texttt{fold\_glasses} & $0.012$ & $0.009$ & $0.013$ & pool \\
\texttt{bimanual\_microwave\_cook} & $0.012$ & $0.017$ & $0.068$ & pool \\
\midrule
\texttt{bimanual\_photograph} & $0$ & $0$ & $0$ & floor \\
\texttt{bimanual\_assembly} & $0^{*}$ & $0^{*}$ & $0^{*}$ & floor \\
\texttt{bimanual\_hanoi} & $0^{*}$ & $0^{*}$ & $0^{*}$ & floor \\
\texttt{bimanual\_unlock\_ipad} & $0^{*}$ & $0^{*}$ & $0^{*}$ & floor \\
\bottomrule
\end{tabular}
\caption{All $11$ DexJoCo tasks, last-five online mean. Pool rows: five
seeds, the means of Table~\ref{tab:dex} (s.d.\ there).
\texttt{bimanual\_photograph}: seeds $51001$--$51003$ under the protocol of
Table~\ref{tab:dex}; every evaluation is $0$. $^{*}$Seeds $51001$--$51003$
with an extended (dynamic-object) observation; these tasks were not run
with the stock observation. The other variants of Table~\ref{tab:ablate8}
were not run on the four floor tasks.}
\label{tab:dex11}
\end{table}

\section{Evaluation protocol}
\label{app:prov}

Every BiGym cell in the main tables and this appendix uses the shared
$200$-episode protocol of Section~\ref{sec:comparisons}: evaluation seeds
$53000$--$53199$, the $600$K checkpoint, and one deployment setting per
method.

In Figure~\ref{fig:handover}(b), QC$_{\mathrm{cal}}$${+}$BoN and
QC$_{\mathrm{cal}}$ are evaluated every $50$K steps and FQC every $100$K
steps and at $250$K. QC$_{\mathrm{cal}}$${+}$BoN has five seeds throughout;
FQC and QC$_{\mathrm{cal}}$ have five at $600$K, the cells of
Table~\ref{tab:ablate8}, and three before, because their seeds $51004$ and
$51005$ kept only the $600$K checkpoint.
The tables add seeds $51004$ and $51005$ for FQC,
FQC$_{\setminus\chi}$, FQC$_{\mathrm{add}}$ ($0.400\pm0.042$),
QC$_{\mathrm{cal}}$ ($0.302\pm0.027$), QC$_{\mathrm{cm}}$, released QC
($0.292\pm0.011$), QC$_{\mathrm{cal}}$${+}$replan $4$ ($0.279\pm0.054$),
the open-loop split ($0.346\pm0.055$), the complementary and random
partitions, and the two horizon-$4$ rows. QC$_{\mathrm{cal}}$${+}$BoN
($0.440\pm0.067$) and the partial re-plan ($0.362\pm0.076$) were run for
seeds $51001$--$51005$ on the eight pool tasks only. FQC-cadence remains
seeds $51001$--$51003$.
Every DexJoCo entry of Table~\ref{tab:dexladder} is last-five online on
the same seven-task pool, five seeds.

\section{Floored tasks}
\label{app:floored}

Three tasks sit at the floor for every method --- \texttt{pickbox} ($0.000$),
\texttt{flipcup} ($\le 0.003$), \texttt{flipcutlery} ($\le 0.005$). Instrumented
rollouts of the $600$K checkpoints ($3$ tasks $\times$ $3$ methods $\times$ $3$
seeds $\times$ $50$ episodes) put the cause well upstream of anything FQC
changes. The gripper is in contact with the target object on $0.01$--$1.4\%$ of
steps, and in most episodes never touches it at all
(Table~\ref{tab:grasp}).

\begin{table}[h]
\centering\small
\begin{tabular}{lcccccc}
\toprule
 & \multicolumn{3}{c}{\% of steps in contact} & \multicolumn{3}{c}{\% of episodes ever in contact} \\
\cmidrule(lr){2-4}\cmidrule(lr){5-7}
task & QC & open-loop & FQC$^\dagger$ & QC & open-loop & FQC$^\dagger$ \\
\midrule
\texttt{flipcup}     & $1.37$ & $0.63$ & $1.20$ & $15.3$ & $14.7$ & $24.7$ \\
\texttt{flipcutlery} & $0.25$ & $0.37$ & $0.04$ &  $4.7$ &  $8.0$ &  $9.3$ \\
\texttt{pickbox}     & $0.01$ & $0.11$ & $0.18$ &  $1.3$ &  $2.7$ &  $3.3$ \\
\bottomrule
\end{tabular}
\caption{Contact on the floored tasks, $1350$ episodes.
$\dagger$ these rollouts predate the clamp of Section~\ref{sec:calib} and were
collected on FQC-cadence; FQC in Table~\ref{tab:bigym39all} scores
$0.000$, $0.003$ and $0.000$ on these three tasks, still at the floor.}
\label{tab:grasp}
\end{table}

Evaluating the offline endpoint of the eight-task pool
(Figure~\ref{fig:handover}(b), the $100$K point) puts it near but not at the
floor: five of the eight tasks are non-zero on at least one seed, and
\texttt{dishwasherclosetrays} reaches $0.46$ on one seed before any online
interaction, while \texttt{drawertopopen} is exactly $0$ there and $1.000$
after online training. A behaviour-cloning bound therefore cannot distinguish
``the demonstrations are the ceiling'' from ``solvable, but only online'':
essentially all of the pooled capability is created online, but not
literally all of it. What would make these three tasks informative is reach-and-grasp
(contact-conditioned shaping, more demonstrations, or a scripted grasp
primitive). \texttt{pickbox} would then be the sharpest test of the fast
head's blindness to the committed slow plan
(Proposition~\ref{prop:augmdp}(iii)), being the most strongly bimanual task
in the suite.

The other $23$ jointly floored BiGym tasks have no contact log;
they are named in Table~\ref{tab:bigym39all}.

\section{Critics $\times$ execution horizons}
\label{app:base}

The four ranked designs of Figure~\ref{fig:match}(a)
share the actor, the clamp, and the ranking of $32$ candidates, and differ
only in the critic and the executor. QC$_{\mathrm{cal}}$${+}$BoN has one
critic over the whole chunk and executes it open-loop. The open-loop split
uses~\eqref{eq:critics} with the same $H$-step executor: one decision, no
mid-chunk re-plan, and ranking by $J$ (each head's target draws its own
candidates). The partial re-plan keeps the single critic and uses FQC's
executor (Appendix~\ref{app:algo}); its buffer stores the chunk proposed
at the slow boundary, so its critic reads fast actions that were replaced.
FQC matches both factors. The two mismatched designs are controls, not
methods: each keeps one of FQC's two changes. In the open-loop split, the factored
critics read FQC's two horizons; a factored critic matched to a single
open-loop horizon, with both heads reading all $H$ steps, is not run.
Write $H_k$ for the number
of steps factor $k$ executes between decisions and $H_k^{Q}$ for the number
of steps its critic reads. Table~\ref{tab:horizons} is the resulting
support, and Table~\ref{tab:pair} the paired contrasts.

\begin{table}[h]
\centering\small
\begin{tabular}{llccl}
\toprule
method & factor & executes & critic reads & \\
\midrule
QC$_{\mathrm{cal}}$${+}$BoN & all $16$ coords & $8$ & $8$ & matched \\
open-loop split & base $\times 4$ & $8$ & $8$ & matched \\
open-loop split & \textbf{arms $\times 12$} & \textbf{$8$} & \textbf{$4$} &
   \textcolor{badcol}{\textbf{$2\times$ mismatch}} \\
partial re-plan & base $\times 4$ & $8$ & $8$ & matched \\
partial re-plan & \textbf{arms $\times 12$} & \textbf{$4{+}4$} & \textbf{$8$} &
   \textcolor{badcol}{\textbf{reads replaced block}} \\
\textbf{FQC} & base $\times 4$ & $8$ & $8$ & matched \\
\textbf{FQC} & \textbf{arms $\times 12$} & \textbf{$4{+}4$} & \textbf{$4$} & matched \\
\bottomrule
\end{tabular}
\caption{Executor horizon versus critic horizon, per factor, on a $16$-D BiGym task. In the open-loop
split the fast critic is defined on $H_f$ while the executor still runs
$H$; in the partial re-plan the one critic reads all $H$ fast steps of the
proposed chunk, of which the last $H{-}H_f$ were replaced.}
\label{tab:horizons}
\end{table}

Concretely, on a $16$-D task the open-loop split executes
\begin{equation}
  |\mathcal{F}|\cdot(H-H_f) \;=\; 12\times 4 \;=\; 48
  \quad\text{of}\quad H\!\cdot\!D=128 \ \text{coordinates}
  \label{eq:gap}
\end{equation}
that enter neither head (red block in Figure~\ref{fig:anatomy}). Ranking
therefore compares candidates on their first four arm steps only. Per-factor
execution closes that gap.

\begin{table}[h]
\centering\small
\setlength{\tabcolsep}{4pt}
\begin{tabular}{lcccccc}
\toprule
 & \multicolumn{3}{c}{DexJoCo (7)} & \multicolumn{3}{c}{BiGym (8)} \\
\cmidrule(lr){2-4}\cmidrule(l){5-7}
contrast & difference & positive & $p$ & difference & positive & $p$ \\
\midrule
FQC $-$ open-loop split & $+0.122$ & $5/5$ & $0.0003$ & $+0.134$ & $5/5$ & $0.020$ \\
partial re-plan $-$ QC$_{\mathrm{cal}}$${+}$BoN & $+0.006$ & $3/5$ & $0.83$ & $-0.077$ & $0/5$ & $0.009$ \\
interaction (first minus second) & $+0.116$ & $5/5$ & $0.013$ & $+0.211$ & $5/5$ & $0.008$ \\
FQC $-$ partial re-plan & $+0.090$ & $5/5$ & $0.007$ & $+0.117$ & $5/5$ & $0.009$ \\
open-loop split $-$ QC$_{\mathrm{cal}}$${+}$BoN & $-0.026$ & $1/5$ & $0.15$ & $-0.094$ & $1/5$ & $0.093$ \\
\bottomrule
\end{tabular}
\caption{Paired contrasts in the two-by-two of Figure~\ref{fig:match}(a),
on per-seed pooled means (five seeds). The first two rows are the gain from
re-planning the fast factor with two critics and with one; ``positive''
counts seeds with a positive difference; $p$: two-sided paired $t$-test.}
\label{tab:pair}
\end{table}

\paragraph{DexJoCo training of the mismatched designs.}
On DexJoCo the open-loop split and the partial re-plan were trained after
the other arms, with the same flags, budget, and evaluation, on a revision
of the training loop that tracks each environment's position in its chunk.
Before that revision an environment that reset could execute up to seven
actions left over from its previous episode, so the fix touches only data
collection and, if anything, favours these two arms.

\paragraph{Deployment-only probe.}
On BiGym, deploying the $600$K QC$_{\mathrm{cal}}$${+}$BoN checkpoints with
the partial re-plan, without retraining, gives $0.369\pm0.080$ ($200$
episodes, five seeds), close to the trained partial re-plan ($0.362$): the
whole-chunk critic already ranks re-planned candidates poorly at
deployment.

\FigChunkAnatomy

\section{Per-task results}
\label{app:pertask}

Table~\ref{tab:dex} and Table~\ref{tab:nine30} give the per-task cells
behind the pooled columns of Table~\ref{tab:ablate8}.

\paragraph{The gain is concentrated.}
On DexJoCo the margin is carried by \texttt{click\_mouse},
\texttt{water\_plant} and \texttt{hammer\_nail}; on the other four pooled
tasks every agent sits near the floor, and QC is ahead on
\texttt{bimanual\_microwave\_cook}. On BiGym FQC is ahead of
QC$_{\mathrm{cal}}$ on five of the eight tasks, ties on \texttt{moveplate}
and \texttt{flipsandwich}, and is behind only on
\texttt{dishwasherloadcups}, near the floor.

\paragraph{DexJoCo.}
\begin{table}[h]
\centering\scriptsize
\setlength{\tabcolsep}{3pt}
\resizebox{\linewidth}{!}{%
\begin{tabular}{lcccccc}
\toprule
task & \textbf{FQC} & FQC$_{\mathrm{add}}$ & QC$_{\mathrm{cal}}$${+}$BoN & \begin{tabular}[b]{@{}c@{}}partial\\re-plan\end{tabular} & \begin{tabular}[b]{@{}c@{}}open-loop\\split\end{tabular} & QC \\
\midrule
\texttt{click\_mouse} & $\mathbf{0.837\pm0.074}$ & $0.821\pm0.087$ & $0.576\pm0.116$ & $0.578\pm0.100$ & $0.509\pm0.064$ & $0.024\pm0.036$ \\
\texttt{water\_plant} & $\mathbf{0.759\pm0.061}$ & $0.679\pm0.065$ & $0.425\pm0.122$ & $0.516\pm0.050$ & $0.435\pm0.060$ & $0.425\pm0.162$ \\
\texttt{hammer\_nail} & $\mathbf{0.546\pm0.125}$ & $0.476\pm0.156$ & $0.399\pm0.154$ & $0.399\pm0.063$ & $0.342\pm0.053$ & $0.000\pm0.000$ \\
\texttt{pick\_bucket} & $0.095\pm0.024$ & $0.096\pm0.011$ & $\mathbf{0.118\pm0.018}$ & $0.096\pm0.021$ & $0.090\pm0.017$ & $0.023\pm0.015$ \\
\texttt{pinch\_tongs} & $0.030\pm0.020$ & $0.056\pm0.013$ & $\mathbf{0.069\pm0.029}$ & $0.043\pm0.006$ & $0.038\pm0.016$ & $0.028\pm0.021$ \\
\texttt{fold\_glasses} & $0.012\pm0.002$ & $0.009\pm0.004$ & $\mathbf{0.013\pm0.007}$ & $0.012\pm0.004$ & $0.009\pm0.001$ & $\mathbf{0.013\pm0.007}$ \\
\texttt{bimanual\_microwave\_cook} & $0.012\pm0.008$ & $0.017\pm0.004$ & $0.020\pm0.004$ & $0.018\pm0.007$ & $0.013\pm0.005$ & $\mathbf{0.068\pm0.048}$ \\
\midrule
pooled (7)      & $\mathbf{0.327\pm0.014}$ & $0.308\pm0.033$ & $0.231\pm0.038$ & $0.237\pm0.031$ & $0.205\pm0.015$ & $0.083\pm0.017$ \\
\bottomrule
\end{tabular}}
\caption{DexJoCo ($500$K${+}$ $1$M), last-five online mean of
$200$-episode evals, mean $\pm$ s.d.\ over five seeds. QC is QC-FQL
with the enlarged actor and FQC's clamp; on DexJoCo it is the same agent as
QC$_{\mathrm{cal}}$, and no unclamped QC was trained. QC$_{\mathrm{cal}}$${+}$BoN
gives that clamped critic FQC's ranking of $32$ candidates; the partial
re-plan and the open-loop split complete the two-by-two of Figure~\ref{fig:match}(a) (Appendix~\ref{app:base}). A second five-seed
batch of the clamped agent (QC$_{\mathrm{cal}}$, pooled $0.102$) and the other
variants are in Table~\ref{tab:ablate8}.}
\label{tab:dex}
\end{table}
Giving the clamped single critic FQC's ranking of $32$ candidates
(QC$_{\mathrm{cal}}$${+}$BoN) recovers over half of the gap to FQC.
Every seed's seven-task mean favours FQC and FQC$_{\mathrm{add}}$ over QC.
The four unpooled tasks are at the floor for the three agents we ran on
them (Appendix~\ref{app:inventory}). On three pooled tasks QC's
online success falls below its offline checkpoint (seeds $51001$--$51003$:
\texttt{click\_mouse} $0.128\to 0.034$, \texttt{pick\_bucket} $0.070\to 0.021$,
\texttt{fold\_glasses} $0.060\to 0.013$; the \texttt{fold\_glasses}
offline value is from a separate offline-only run of the same
configuration, and the run's own checkpoint gives the same picture), and
FQC shows no comparable drop: on \texttt{click\_mouse} both dip within the
first $100$K online steps (QC to $0.023$, FQC $0.218\to 0.122$), and of the
two only FQC recovers, to $0.851$. QC$_{\mathrm{cal}}$ (dotted in Figure~\ref{fig:handover}(a)), a
second batch of the same clamped agent, also stays far below FQC.
Offline checkpoints at $100$K--$500$K and every $\sim 100$K online
checkpoint are evaluated for $200$ episodes on these seven tasks.
Fifteen DexJoCo runs were trained twice with the same configuration, once
on each of our two machines (FQC, FQC$_{\mathrm{add}}$ and QC on
\texttt{hammer\_nail}, \texttt{fold\_glasses} and
\texttt{bimanual\_microwave\_cook}, seeds $51003$--$51005$). For each task
we read every arm's five seeds from the one machine that holds five complete
seeds for every arm on that task: for \texttt{hammer\_nail} the machine that
trained its first three seeds, and for the other two tasks the machine whose
copies are complete. Reading the other complete copies instead moves no
pooled mean by more than $0.006$ and changes no comparison.

\paragraph{BiGym.}
\begin{table}[h]
\centering\footnotesize
\setlength{\tabcolsep}{3.5pt}
\newcommand{\sdrow}[1]{{\scriptsize\color{black!55}#1}}
\begin{tabular}{lccccccccc}
\toprule
 & dsTrays & dsClose & wcOpen & dtOpen & rmSand & flipSand & moveplate & loadCups & \textbf{pool (8)} \\
\midrule
\textbf{FQC} & $\mathbf{0.784}$ & $\mathbf{0.376}$ & $0.804$ & $\mathbf{1.000}$ & $0.042$ & $0.000$ & $0.811$ & $0.021$ & $\mathbf{0.480}$ \\[-1pt]
 & \sdrow{$\pm0.305$} & \sdrow{$\pm0.279$} & \sdrow{$\pm0.147$} & \sdrow{$\pm0.000$} & \sdrow{$\pm0.028$} & \sdrow{$\pm0.000$} & \sdrow{$\pm0.050$} & \sdrow{$\pm0.021$} & \sdrow{$\pm0.076$} \\
QC$_{\mathrm{cal}}$${+}$BoN & $0.300$ & $0.225$ & $\mathbf{0.859}$ & $0.993$ & $\mathbf{0.254}$ & $0.000$ & $\mathbf{0.859}$ & $0.029$ & $0.440$ \\[-1pt]
 & \sdrow{$\pm0.339$} & \sdrow{$\pm0.394$} & \sdrow{$\pm0.101$} & \sdrow{$\pm0.007$} & \sdrow{$\pm0.126$} & \sdrow{$\pm0.000$} & \sdrow{$\pm0.025$} & \sdrow{$\pm0.024$} & \sdrow{$\pm0.067$} \\
partial re-plan & $0.343$ & $0.318$ & $0.361$ & $\mathbf{1.000}$ & $0.024$ & $0.000$ & $0.846$ & $0.008$ & $0.362$ \\[-1pt]
 & \sdrow{$\pm0.390$} & \sdrow{$\pm0.409$} & \sdrow{$\pm0.130$} & \sdrow{$\pm0.000$} & \sdrow{$\pm0.030$} & \sdrow{$\pm0.000$} & \sdrow{$\pm0.054$} & \sdrow{$\pm0.007$} & \sdrow{$\pm0.076$} \\
open-loop split & $0.649$ & $0.201$ & $0.127$ & $0.973$ & $0.076$ & $0.000$ & $0.738$ & $0.003$ & $0.346$ \\[-1pt]
 & \sdrow{$\pm0.289$} & \sdrow{$\pm0.197$} & \sdrow{$\pm0.134$} & \sdrow{$\pm0.040$} & \sdrow{$\pm0.148$} & \sdrow{$\pm0.000$} & \sdrow{$\pm0.036$} & \sdrow{$\pm0.004$} & \sdrow{$\pm0.055$} \\
QC$_{\mathrm{cal}}$ & $0.095$ & $0.034$ & $0.479$ & $0.903$ & $0.015$ & $0.000$ & $0.815$ & $\mathbf{0.073}$ & $0.302$ \\[-1pt]
 & \sdrow{$\pm0.111$} & \sdrow{$\pm0.046$} & \sdrow{$\pm0.239$} & \sdrow{$\pm0.128$} & \sdrow{$\pm0.018$} & \sdrow{$\pm0.000$} & \sdrow{$\pm0.057$} & \sdrow{$\pm0.024$} & \sdrow{$\pm0.027$} \\
QC & $0.019$ & $0.021$ & $0.622$ & $0.880$ & $0.004$ & $\mathbf{0.001}$ & $0.763$ & $0.028$ & $0.292$ \\[-1pt]
 & \sdrow{$\pm0.034$} & \sdrow{$\pm0.029$} & \sdrow{$\pm0.121$} & \sdrow{$\pm0.179$} & \sdrow{$\pm0.007$} & \sdrow{$\pm0.002$} & \sdrow{$\pm0.055$} & \sdrow{$\pm0.023$} & \sdrow{$\pm0.011$} \\
\bottomrule
\end{tabular}
\caption{BiGym eight-task pool at $600$K; $200$ episodes, mean with $\pm$
$1$ s.d.\ over five seeds beneath. FQC and both QC$_{\mathrm{cal}}$ rows
share the clamp; QC$_{\mathrm{cal}}$${+}$BoN adds FQC's ranking of $32$
candidates, and the partial re-plan and the open-loop split complete the
two-by-two (Appendix~\ref{app:base}); QC is the released QC-FQL agent,
unclamped. Short labels
abbreviate the task names of Table~\ref{tab:bigym39all}; per-task learning
curves in Figure~\ref{fig:pertaskcurves}.}
\label{tab:nine30}
\end{table}
Every BiGym cell uses the same evaluation protocol
(Appendix~\ref{app:prov}). Tasks on which every compared method stays near
zero ($26$) or at or above $0.95$ ($5$) are not pooled;
Appendix~\ref{app:inventory} names them and gives the one-percent rule with
its two borderline cases.

\section{Per-seed pooled means}
\label{app:seeds}

Table~\ref{tab:seeds} lists each seed's pooled mean for the arms of
Table~\ref{tab:ablate8} that have five seeds; the tables of the main text
pool seeds $51001$--$51005$. FQC is ahead of QC$_{\mathrm{cal}}$ and
QC$_{\mathrm{cm}}$ on every seed of both suites, and of
QC$_{\mathrm{cal}}$${+}$BoN on all five DexJoCo seeds and three of five
BiGym seeds. It is ahead of FQC$_{\setminus\chi}$ on four of five BiGym
seeds and one of five DexJoCo seeds, and of the complementary and random
BiGym partitions on three and two of five.

\begin{table}[h]
\centering\scriptsize
\setlength{\tabcolsep}{3pt}
\begin{tabular}{llcccccc}
\toprule
suite & arm & $51001$ & $51002$ & $51003$ & $51004$ & $51005$ & pooled $51001$--$51005$ \\
\midrule
BiGym (8) & FQC & $0.504$ & $0.522$ & $0.501$ & $0.526$ & $0.345$ & $0.480\pm0.076$ \\
 & FQC$_{\mathrm{add}}$ & $0.416$ & $0.331$ & $0.391$ & $0.429$ & $0.432$ & $0.400\pm0.042$ \\
 & FQC$_{\setminus\chi}$ & $0.482$ & $0.378$ & $0.459$ & $0.455$ & $0.388$ & $0.432\pm0.047$ \\
 & QC & $0.308$ & $0.299$ & $0.280$ & $0.288$ & $0.286$ & $0.292\pm0.011$ \\
 & QC$_{\mathrm{cal}}$ & $0.331$ & $0.298$ & $0.321$ & $0.297$ & $0.262$ & $0.302\pm0.027$ \\
 & QC$_{\mathrm{cal}}$${+}$replan $4$ & $0.226$ & $0.334$ & $0.301$ & $0.219$ & $0.318$ & $0.279\pm0.054$ \\
 & QC$_{\mathrm{cm}}$ & $0.286$ & $0.325$ & $0.250$ & $0.412$ & $0.316$ & $0.318\pm0.060$ \\
 & QC$_{\mathrm{cal}}$${+}$BoN & $0.464$ & $0.496$ & $0.502$ & $0.382$ & $0.355$ & $0.440\pm0.067$ \\
 & open-loop split & $0.283$ & $0.322$ & $0.379$ & $0.422$ & $0.323$ & $0.346\pm0.055$ \\
 & partial re-plan & $0.334$ & $0.428$ & $0.446$ & $0.344$ & $0.259$ & $0.362\pm0.076$ \\
 & complementary & $0.441$ & $0.522$ & $0.512$ & $0.440$ & $0.494$ & $0.482\pm0.039$ \\
 & random & $0.403$ & $0.421$ & $0.527$ & $0.537$ & $0.496$ & $0.477\pm0.062$ \\
\midrule
DexJoCo (7) & FQC & $0.325$ & $0.343$ & $0.305$ & $0.330$ & $0.335$ & $0.327\pm0.014$ \\
 & FQC$_{\mathrm{add}}$ & $0.316$ & $0.279$ & $0.269$ & $0.330$ & $0.346$ & $0.308\pm0.033$ \\
 & FQC$_{\setminus\chi}$ & $0.334$ & $0.348$ & $0.337$ & $0.315$ & $0.364$ & $0.340\pm0.018$ \\
 & QC & $0.064$ & $0.080$ & $0.074$ & $0.088$ & $0.109$ & $0.083\pm0.017$ \\
 & QC$_{\mathrm{cal}}$ & $0.093$ & $0.105$ & $0.108$ & $0.096$ & $0.109$ & $0.102\pm0.007$ \\
 & QC$_{\mathrm{cm}}$ & $0.100$ & $0.120$ & $0.118$ & $0.123$ & $0.122$ & $0.117\pm0.009$ \\
 & QC$_{\mathrm{cal}}$${+}$BoN & $0.248$ & $0.201$ & $0.191$ & $0.232$ & $0.285$ & $0.231\pm0.038$ \\
 & open-loop split & $0.197$ & $0.192$ & $0.214$ & $0.195$ & $0.227$ & $0.205\pm0.015$ \\
 & partial re-plan & $0.229$ & $0.216$ & $0.253$ & $0.282$ & $0.207$ & $0.237\pm0.031$ \\
 & QC$_{\mathrm{cal}}$${+}$replan $4$ & $0.076$ & $0.081$ & $0.057$ & $0.056$ & $0.055$ & $0.065\pm0.013$ \\
 & FQC-cadence & $0.331$ & $0.288$ & $0.304$ & $0.297$ & $0.254$ & $0.295\pm0.028$ \\
 & complementary & $0.281$ & $0.301$ & $0.313$ & $0.331$ & $0.347$ & $0.314\pm0.026$ \\
 & random & $0.285$ & $0.268$ & $0.260$ & $0.332$ & $0.316$ & $0.292\pm0.031$ \\
\bottomrule
\end{tabular}
\caption{Per-seed pooled means, $200$-episode evals; BiGym at $600$K,
DexJoCo last-five online. The last column is the mean $\pm$ $1$ s.d.\
reported in the main text. On DexJoCo, QC and QC$_{\mathrm{cal}}$ are two
independent batches of the same clamped agent.}
\label{tab:seeds}
\end{table}

\section{Aggregate statistics}
\label{app:stats}

Five seeds resolve the differences the paper claims and not the ones it
leaves open. Table~\ref{tab:tests} compares FQC with each arm on the
per-seed pooled means of Table~\ref{tab:seeds}, treating each arm's five
training seeds as independent samples. Against QC$_{\mathrm{cal}}$ on both
suites and against QC$_{\mathrm{cal}}$${+}$BoN on DexJoCo, every FQC seed
scores above every seed of the other arm, which gives the smallest $p$ an
exact two-sided Mann--Whitney test can reach with five seeds per arm
($0.008$); two or three seeds per arm would already give $80\%$ power at the
observed difference. FQC's $4$-point lead over QC$_{\mathrm{cal}}$${+}$BoN
on BiGym would need about $50$ seeds per arm, and its differences from the
other two-horizon variants $11$ to $30$; the paper claims none of these. For
a $10$-point difference at the measured spread, $80\%$ power needs about
$2$--$3$ seeds per arm on DexJoCo and $7$--$10$ on BiGym.

\begin{table}[h]
\centering\footnotesize
\begin{tabular}{llcccc}
\toprule
suite & FQC vs.\ & difference & Welch $p$ & Mann--Whitney $p$ & seeds for $80\%$ power \\
\midrule
DexJoCo (7) & QC$_{\mathrm{cal}}$ & $+0.225$ & $<10^{-6}$ & $0.008$ & $2$ \\
            & QC$_{\mathrm{cal}}$${+}$BoN & $+0.096$ & $0.003$ & $0.008$ & $3$ \\
            & FQC$_{\mathrm{add}}$ & $+0.020$ & $0.271$ & $0.421$ & $28$ \\
            & FQC$_{\setminus\chi}$ & $-0.012$ & $0.277$ & $0.310$ & $30$ \\
\midrule
BiGym (8)   & QC$_{\mathrm{cal}}$ & $+0.178$ & $0.004$ & $0.008$ & $3$ \\
            & QC$_{\mathrm{cal}}$${+}$BoN & $+0.040$ & $0.406$ & $0.222$ & $52$ \\
            & FQC$_{\mathrm{add}}$ & $+0.080$ & $0.084$ & $0.095$ & $11$ \\
            & FQC$_{\setminus\chi}$ & $+0.047$ & $0.278$ & $0.151$ & $30$ \\
\bottomrule
\end{tabular}
\caption{Two-sided tests of FQC against each arm on per-seed pooled means,
five seeds per arm (Table~\ref{tab:seeds}). Last column: seeds per arm for
$80\%$ power at $\alpha=0.05$, at the observed difference and the measured
spread. Of these rows the paper claims only the three with Mann--Whitney
$p=0.008$; the two-by-two contrasts are paired over seeds
(Table~\ref{tab:pair}).}
\label{tab:tests}
\end{table}

We also report the interquartile mean over all (task, seed) cells, i.e.\
the mean of the middle $50\%$ of cells (DexJoCo has $35$ cells, so the two
boundary cells enter with weight $1/4$; BiGym's $40$ cells need no weighting),
with a stratified bootstrap interval (seeds resampled within task, $20$k
draws), which is the aggregation \citet{agarwal2021rliable} recommend for
exactly this regime. The rliable implementation instead trims a whole number of
cells ($8$ of $35$ per side); on DexJoCo it gives FQC $0.254$ $[0.227,0.281]$,
FQC$_{\mathrm{add}}$ $0.234$ $[0.200,0.267]$ and QC $0.024$ $[0.018,0.035]$,
which leaves every comparison below unchanged. On BiGym the two conventions
coincide.
Both pools are dominated by cells at the floor, which is why the IQM sits below
the pooled mean.

\FigStats

Paired over seeds, all five seeds' pooled means favour FQC over QC and
QC$_{\mathrm{cal}}$ on DexJoCo and over QC$_{\mathrm{cal}}$ and
QC$_{\mathrm{cm}}$ on BiGym, with no per-seed reversal
(Appendix~\ref{app:seeds}). Against
QC$_{\mathrm{cal}}$${+}$BoN, FQC is ahead on all five DexJoCo seeds and on
three of five BiGym seeds.
A sign test over tasks is
non-significant on both suites ($5/7$, $p=0.45$ each), which is what one
should expect: most tasks in each pool are at the
floor for every method, so they carry no sign, and tasks are not independent
replicates of one effect. We report it so the reader does not have to guess.
These numbers are computed from the same per-(task, seed) cells as
Tables~\ref{tab:dex} and~\ref{tab:seeds}.

\section{Equal ranking, capacity, partitions, and a ten-seed check}
\label{app:equalrank}

All runs use the protocol of Section~\ref{sec:comparisons}. Differences are
paired over shared seeds, with $95\%$ $t$-intervals.

\paragraph{Equal number of candidates.}
Table~\ref{tab:nsweep_ci} gives FQC and the single critic at the same $N$,
used both to act and in the targets. FQC's mean is higher in all eight
comparisons. On DexJoCo the interval excludes zero at $N{=}1$, $4$ and
$32$, where FQC is higher on every seed.

\begin{table}[h]
\centering\small
\begin{tabular}{lccccc}
\toprule
suite & $N$ & seeds & FQC & single critic & difference [$95\%$ CI] \\
\midrule
DexJoCo (7) & $1$ & $5$ & $0.137$ & $0.102$ & $+0.034$ $[+0.021,+0.048]$ \\
 & $4$ & $3$ & $0.305$ & $0.227$ & $+0.078$ $[+0.006,+0.150]$ \\
 & $8$ & $3$ & $0.324$ & $0.279$ & $+0.045$ $[-0.082,+0.172]$ \\
 & $32$ & $5$ & $0.327$ & $0.231$ & $+0.096$ $[+0.053,+0.140]$ \\
BiGym (8) & $1$ & $3$ & $0.352$ & $0.317$ & $+0.035$ $[-0.174,+0.244]$ \\
 & $4$ & $3$ & $0.386$ & $0.354$ & $+0.032$ $[-0.058,+0.121]$ \\
 & $8$ & $3$ & $0.385$ & $0.359$ & $+0.027$ $[-0.176,+0.230]$ \\
 & $32$ & $5$ & $0.480$ & $0.440$ & $+0.040$ $[-0.036,+0.116]$ \\
\bottomrule
\end{tabular}
\caption{FQC against the single critic at the same number of ranked
candidates. At $N{=}1$ the single critic is QC$_{\mathrm{cal}}$.}
\label{tab:nsweep_ci}
\end{table}

\paragraph{Shorter horizon and larger critic, with ranking.}
QC$_{\mathrm{cal}}$${+}$BoN at $H{=}4$ reaches $0.232\pm0.039$ on DexJoCo
and $0.364\pm0.040$ on BiGym (five seeds). FQC is above it on DexJoCo
($+0.095$ $[+0.045,+0.146]$, every seed) and higher by $+0.116$
$[+0.011,+0.221]$ on BiGym (four of five seeds; Welch $p=0.023$).
QC$_{\mathrm{cm}}$${+}$BoN, the four-member critic with the same ranking,
reaches $0.271\pm0.039$ and $0.441\pm0.092$ (five seeds).

\paragraph{Random partitions.}
Table~\ref{tab:partitions} adds two random draws of the slow set, of the
same size as the default, to the draw of Table~\ref{tab:ablate8}. The slow
sets are $(0,2,5,11)$ and $(4,7,9,12)$ on $16$-D BiGym tasks, $(0,5,11)$
and $(4,7,9)$ on \texttt{moveplate}, $(0,2,6,9,14,21)$ and
$(5,9,12,15,20,21)$ on single-arm DexJoCo tasks, and
$(1,3,5,9,11,15,16,17,27,36,39,41)$ and
$(10,14,15,16,22,23,26,27,33,34,37,38)$ on the bimanual task. On DexJoCo
every partition has a higher mean than QC$_{\mathrm{cal}}$${+}$BoN, and no
random draw exceeds the default on either suite.

\begin{table}[h]
\centering\footnotesize
\setlength{\tabcolsep}{4pt}
\begin{tabular}{lcccccc}
\toprule
pooled success & default & complementary & random 1 & random 2 & random 3 & QC$_{\mathrm{cal}}$${+}$BoN \\
\midrule
DexJoCo (7), 5 seeds & $0.327$ & $0.314$ & $0.292$ & --- & --- & $0.231$ \\
DexJoCo (7), 3 seeds & $0.324$ & --- & --- & $0.318$ & $0.263$ & $0.213$ \\
BiGym (8), 5 seeds & $0.480$ & $0.482$ & $0.477$ & --- & --- & $0.440$ \\
BiGym (8), 3 seeds & $0.509$ & --- & --- & $0.420$ & $0.420$ & $0.487$ \\
\bottomrule
\end{tabular}
\caption{FQC under five partitions of the action coordinates. Random 1 is
the draw of Table~\ref{tab:ablate8}; random 2 and 3 are new. Five seeds:
$51001$--$51005$; three seeds: $51001$--$51003$.}
\label{tab:partitions}
\end{table}

\paragraph{Ten seeds on two BiGym tasks.}
Table~\ref{tab:tenseed} adds seeds $51006$--$51010$ on
\texttt{dishwasherclosetrays}, the task with the largest gain of FQC, and
on \texttt{removesandwich}, the task with the largest difference in the
other direction. On \texttt{dishwasherclosetrays} FQC's mean is higher
than the single critic's at every $N$: $0.748$, $0.705$ and $0.413$ at
$N{=}1$, $4$ and $8$ (three seeds), against $0.095$ (QC$_{\mathrm{cal}}$,
five seeds), $0.217$ and $0.157$; QC$_{\mathrm{cm}}$${+}$BoN reaches
$0.579$. Without this task the seven-task BiGym means are $0.436$ for FQC
and $0.460$ for QC$_{\mathrm{cal}}$${+}$BoN.

\begin{table}[h]
\centering\footnotesize
\setlength{\tabcolsep}{4pt}
\begin{tabular}{lcccc}
\toprule
task & FQC & QC$_{\mathrm{cal}}$${+}$BoN & difference [$95\%$ CI] & Welch $p$ \\
\midrule
\texttt{dishwasherclosetrays} & $0.669\pm0.373$ & $0.282\pm0.334$ & $+0.387$ $[+0.054,+0.720]$ & $0.025$ \\
\texttt{removesandwich} & $0.077\pm0.124$ & $0.204\pm0.180$ & $-0.126$ $[-0.273,+0.021]$ & $0.087$ \\
\bottomrule
\end{tabular}
\caption{Ten seeds ($51001$--$51010$) on two BiGym tasks, $600$K
checkpoint, $200$ episodes.}
\label{tab:tenseed}
\end{table}

\section{Horizon grid}
\label{app:hgrid}

We vary $(H,H_f)$ for FQC and $H$ for QC$_{\mathrm{cal}}$${+}$BoN (seeds
$51001$--$51003$; $(8,4)$ and $H{=}8$ are the runs of the main text). At
$H{=}2H_f$ the fast critic uses the two-phase target of
Section~\ref{sec:critics}. At $H{=}4H_f$ and $H{=}8H_f$ the slow factor
stays committed for all $H$ steps, the fast factor re-plans every $H_f$
steps, and the fast critic reads the slow actions that are still
committed; nothing else changes.

On BiGym (Figure~\ref{fig:hgrid}), $(8,4)$ is the best FQC pair and is
level with the best single-critic horizon ($H{=}8$; $+0.022$
$[-0.029,+0.073]$). A long commitment ($H{=}16$) lowers both methods, and
FQC at $(8,2)$ is below the single critic at $H{=}8$ ($-0.106$
$[-0.140,-0.072]$). On DexJoCo, FQC at $(8,4)$ is above the single critic
at $H{=}8$ ($+0.098$ $[+0.029,+0.167]$), and its mean is higher than that
of FQC at $(8,2)$.

\FigHGrid

\section{Decoupled Q-Chunking}
\label{app:dqc}

We run Decoupled Q-Chunking \citep{li2025dqc} in two ways.

\paragraph{Original recipe.}
The losses follow the authors' released code, and the configuration is the
one of \citet{li2025dqc} for \texttt{cube-triple} and
\texttt{cube-quadruple} (their Tables~5 and~7): batch size $4096$;
$1024^{\times4}$ networks with layer normalization for the critics and the
actor; two critics aggregated by the minimum; $32$ candidates; $10$ flow
steps; a chunked critic trained with binary cross-entropy on logits; a
partial critic distilled from it with a $\kappa_d{=}0.8$-weighted loss; a
value function backed up from the target partial critic with a
$\kappa_b{=}0.93$ quantile loss; and a behavior-cloned flow over the first
$h_a$ actions, of which the best of $32$ samples under the partial critic
is executed. A unit test checks each loss against the released formulas.
Training is $1$M offline steps. \citet{li2025dqc} evaluate DQC offline and
the released code has no online phase; we add our $500$K online steps with
the protocol of every other method here. We keep our discount ($0.99$) and
use $h{=}8$ and $h_a{=}4$, the critic horizon and the re-planning interval
of FQC, mask the losses by the validity flags of the sampled chunk, and
clip probabilities to $[10^{-5},1-10^{-5}]$ before taking logits. Three
seeds, all $15$ pooled tasks.

\paragraph{Matched budget.}
Algorithm~1 of \citet{li2025dqc} at the budget of every other method (BiGym
$100$K${+}$ $500$K, five seeds; DexJoCo $500$K${+}$ $1$M, three seeds),
with $h{=}8$, $h_a{=}4$ and $32$ candidates.

Table~\ref{tab:dqc_full} compares both with FQC. FQC is above DQC on every
seed in every row, and the best single evaluation along each
original-recipe run ($0.243$ on BiGym, $0.229$ on DexJoCo) is also below
FQC. On three BiGym tasks (\texttt{dishwasherclosetrays},
\texttt{wallcupboardopen}, \texttt{drawertopopen}) the original recipe with
$h/h_a=16/4$ and with $25/5$, the chunk lengths of \citet{li2025dqc} for
their cube tasks, reaches $0.046$ and $0.111$, against $0.078$ at $8/4$ and
$0.914$ for FQC.

\begin{table}[h]
\centering\small
\begin{tabular}{llccc}
\toprule
pool & DQC version, readout & DQC & FQC & DQC $-$ FQC [$95\%$ CI] \\
\midrule
BiGym (8), five seeds & matched budget, $600$K & $0.049$ & $0.480$ & $-0.431$ $[-0.561,-0.300]$ \\
BiGym (8), three seeds & original recipe, end of offline & $0.136$ & $0.509$ & $-0.373$ $[-0.454,-0.292]$ \\
BiGym (8), three seeds & original recipe, final & $0.125$ & $0.509$ & $-0.384$ $[-0.490,-0.278]$ \\
DexJoCo (7), three seeds & matched budget, last five & $0.072$ & $0.324$ & $-0.252$ $[-0.282,-0.222]$ \\
DexJoCo (7), three seeds & original recipe, end of offline & $0.194$ & $0.324$ & $-0.130$ $[-0.189,-0.072]$ \\
DexJoCo (7), three seeds & original recipe, last five & $0.136$ & $0.324$ & $-0.188$ $[-0.269,-0.106]$ \\
\bottomrule
\end{tabular}
\caption{DQC against FQC on per-seed pooled means: paired differences with
$95\%$ $t$-intervals.}
\label{tab:dqc_full}
\end{table}

\paragraph{Offline and online.}
DQC is the strongest method at the end of the offline phase and does not
gain online (Table~\ref{tab:dqc_phase}). This agrees with the setting it
was built for: \citet{li2025dqc} evaluate it on offline datasets of $3$M to
$1$B transitions and note that the large datasets and a large batch are
important, whereas our tasks start from a few demonstrations and are solved
online. It is also consistent with how each method obtains its candidates.
In DQC the critic ranks the samples of a behavior-cloned flow and does not
train that flow. In QC-FQL and FQC the candidates come from a student that
is trained to maximize the critic.

\paragraph{Re-planning needs a matching critic.}
\citet{li2025dqc} report that executing only the first part of a chunk
without a critic for that part (their DQC-na\"ive ablation) recovers little
of DQC's gain. The two-by-two ablation of Figure~\ref{fig:match}(a) is the
same finding for factors: re-planning the fast factor under the single
whole-chunk critic does not help, and it helps once the fast factor has a
critic that matches what it executes.

\begin{table}[h]
\centering\small
\begin{tabular}{llcc}
\toprule
suite & method & end of offline phase & end of training \\
\midrule
DexJoCo (7) & DQC, original recipe & $0.194$ & $0.136$ \\
 & QC$_{\mathrm{cal}}$${+}$BoN & $0.086$ & $0.213$ \\
 & FQC & $0.090$ & $0.324$ \\
BiGym (8) & DQC, original recipe & $0.136$ & $0.125$ \\
 & QC$_{\mathrm{cal}}$${+}$BoN & $0.014$ & $0.440$ \\
 & FQC & $0.030$ & $0.480$ \\
\bottomrule
\end{tabular}
\caption{Pooled success at the end of the offline phase and at the end of
training. DQC: $1$M offline steps at batch size $4096$, three seeds. Other
rows: offline values of Figure~\ref{fig:handover}; end of training as in
Table~\ref{tab:ablate8} on BiGym and over seeds $51001$--$51003$ on
DexJoCo.}
\label{tab:dqc_phase}
\end{table}

\section{Same-budget non-QC neighbors}
\label{app:neighbors}

RLPD and IQL \citep{ball2023rlpd,kostrikov2021iql} are public
offline-to-online recipes at the paper's env-step budget, not
FLOP-matched, and not QC variants. BiGym uses native open-loop
$H{=}8$ evaluation ($200$ episodes at $600$K); DexJoCo uses the last-five
online mean of Table~\ref{tab:dex}. Both sit below QC, so they do not
explain the FQC--QC gap and are not columns of Tables~\ref{tab:dex}
or~\ref{tab:nine30}.

\begin{table}[h]
\centering\footnotesize
\begin{tabular}{llcc}
\toprule
suite & method & protocol & pool \\
\midrule
BiGym (8) & RLPD & open-loop $H{=}8$, $200$ ep & $0.215\pm0.055$ \\
          & IQL  & same & $0.062\pm0.017$ \\
          & QC (released) & Table~\ref{tab:nine30} & $0.292$ \\
DexJoCo (7) & RLPD & last-five online & $0.002\pm0.002$ \\
            & IQL  & same & $0.001\pm0.000$ \\
            & QC & Table~\ref{tab:dex} & $0.083$ \\
\bottomrule
\end{tabular}
\caption{Same-budget non-QC neighbors, five seeds.
Data and horizon matched; not FLOP-matched.}
\label{tab:neighbors}
\end{table}

A collector-reset control that re-samples the committed slow remainder at
every fast replan is harmful on the eight-task pool ($0.451$ vs.\ FQC
$0.509$ on seeds $51001$--$51003$) and is not a method column of
Table~\ref{tab:ablate8}.

\section{Displacement from behavior cloning}
\label{app:bc}

The actor~\eqref{eq:actor} is the released QC-FQL flow-BC teacher distilled
into a one-step student, shared by FQC and QC. On demonstration states that
student sits $3$--$4\%$ of action-norm from its teacher for both methods
(Table~\ref{tab:mostlybc}). That displacement is the known behaviour of this
FQL actor, not a factored-critic effect: the two methods match, and it does not
explain Section~\ref{sec:giveback}, where the clamped single critic falls
below its offline checkpoint on three tasks and FQC shows no comparable drop.
The measurement is one seed on demonstration rather than on-policy states,
and action-space distance is a proxy for behavioral difference.

\begin{table}[h]
\centering\footnotesize
\setlength{\tabcolsep}{4pt}
\begin{tabular}{lccc}
\toprule
 & student $-$ BC teacher & score spread & $\arg\max$ vs.\ random \\
 & (\% of action norm) & (median, rel.) & (dist.\ to demo) \\
\midrule
QC, \texttt{wallcupboardopen}                & $\mathbf{4.2\%}$ & $0.037$ & $+0.072$ \\
FQC-cadence, \texttt{wallcupboardopen}       & $\mathbf{4.1\%}$ & $0.033$ & $+0.032$ \\
FQC-cadence, \texttt{dishwasherclosetrays}   & $\mathbf{3.1\%}$ & $0.009$ & $+0.012$ \\
\bottomrule
\end{tabular}
\caption{Shared FQL one-step student vs.\ its BC teacher, demonstration
states at $600$K (seed $51001$, $150$ states). Both arms displace
$3$--$4\%$ of action-norm. Measured on FQC-cadence; QC uses the same
actor class.}
\label{tab:mostlybc}
\end{table}

\section{Additional experimental figures}
\label{app:extrafigs}

\FigHandoverAdd

\begin{figure}[h]
\centering
\includegraphics[width=\linewidth]{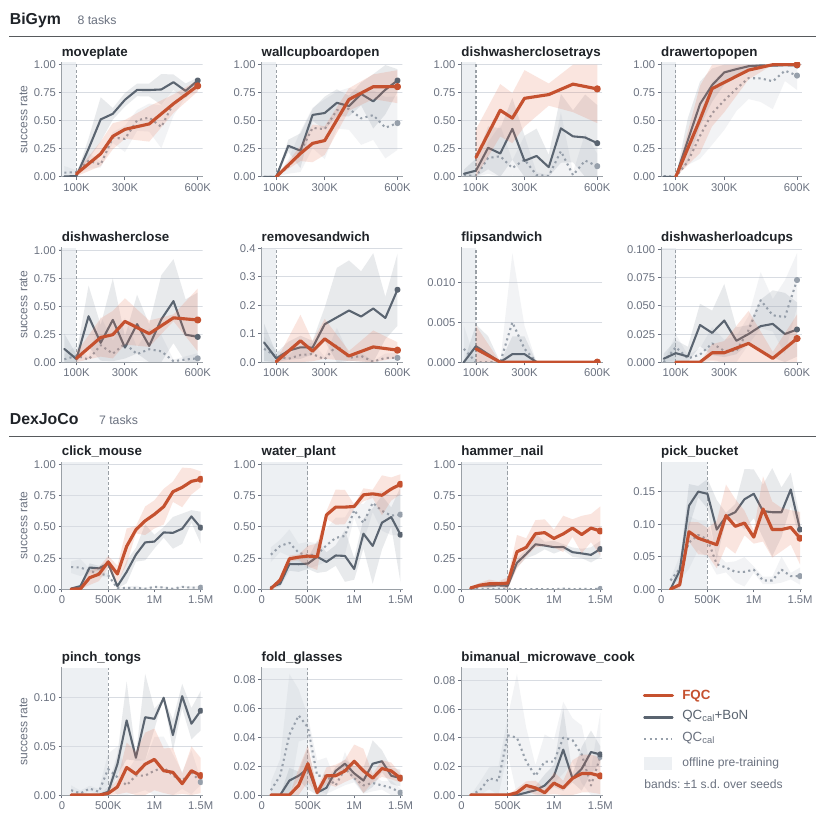}
\caption{\textbf{Per-task learning curves.} QC$_{\mathrm{cal}}$,
QC$_{\mathrm{cal}}$${+}$BoN and FQC on the eight pooled BiGym tasks (top)
and the seven pooled DexJoCo tasks (bottom), drawn as in
Figure~\ref{fig:handover}: mean over seeds with $\pm1$ s.d.\ bands; grey:
offline pre-training; dashed rule: the handover. BiGym: five seeds for
QC$_{\mathrm{cal}}$${+}$BoN; FQC and QC$_{\mathrm{cal}}$ three before $600$K
and five at $600$K. DexJoCo: seeds $51001$--$51003$. Each panel has its own
vertical scale.}
\label{fig:pertaskcurves}
\end{figure}

The pooled learning curves are Figure~\ref{fig:handover} in the main text;
Figure~\ref{fig:pertaskcurves} draws the same curves per task.

\FigOGBench

Figure~\ref{fig:ogbench} is a third-suite probe, not a result. At one seed and
ten episodes per point the resolution is $0.1$, so we report only the direction:
on OGBench the factored value model wins the three navigation tasks that move
and does not inherit QC's \texttt{cube-triple}. We plot only the two
horizon-matched arms; the $\chi$-conditioned agent would have to run at
$H{=}4$ against the suite default $H{=}5$, and its clamp is invalid on
OGBench's dense negative returns, so no $\chi$ comparison is available here.
The factored agent also ranks $32$ candidates while QC executes one sample,
so this probe does not separate ranking from factoring.

\section{Real-robot experiment: details}
\label{app:robot}

\paragraph{Hardware and task.}
The robot is a Unitree G1 humanoid, standing; the policy controls the
right arm ($7$ joints). The hand is an Inspire dexterous hand ($12$ joints
driven by $6$ motors); the policy controls four motors (thumb flexion,
index, middle and ring finger). The task is to pull one tissue out of a
pop-up tissue box: the arm
moves the hand from its start pose to a point above the box, the thumb and
index finger pinch the top tissue, the arm pulls the tissue out to the
side, and the hand releases it. An episode succeeds when one whole tissue
has left the box.

\paragraph{Observation, action, and data.}
The observation is the robot state ($7$ arm joint angles and $4$ finger
positions) and the position $(x,y,z)$ of the tissue relative to the
robot. The action has $11$
dimensions ($7$ arm joint targets and $4$ finger targets), at $15$\,Hz. The
slow factor is the arm ($H{=}8$) and the fast factor is the fingers
($H_f{=}4$, or $267$\,ms; the fingers start to move $73$--$122$\,ms after a
command). Both methods use the same $20$ teleoperated demonstrations
($5{,}525$ transitions), the same sparse reward, the same actor, $200$K
offline steps, and $N{=}32$ candidates. We then fine-tune both online on
the robot, and evaluate the frozen policy for $20$ episodes at the offline
checkpoint and after $50$ and $100$ online episodes
(Figure~\ref{fig:robot}b). Figure~\ref{fig:robotio} shows the observation and
the action.

\FigRobotIO

\paragraph{Latency.}
Table~\ref{tab:latency} times every decision in the control loop (RTX
5090), from the call of the policy until the action is back on the CPU. No
decision exceeded the $66.7$\,ms control period. The actor is a one-step
student, so the $32$ candidates are one batched forward pass.

\paragraph{A probe of the two critics.}
On demonstration states where the palm is within $3$\,cm of the pinch
point, the action that FQC selects among its $32$ candidates closes the
fingers in $64\%$ of cases, against $44\%$ for QC$_{\mathrm{cal}}$${+}$BoN.
When only the finger dimensions of the selected action are set to closed
or to open, FQC's critics score the closed hand higher at every distance,
while the single whole-chunk critic scores the open hand higher within
$8$\,cm of the pinch point.

\begin{table}[h]
\centering\small
\begin{tabular}{lccc}
\toprule
decision & median (ms) & $99$th percentile (ms) & maximum (ms) \\
\midrule
FQC, at the slow boundary & $0.488$ & $1.210$ & $1.655$ \\
FQC, mid-chunk re-plan & $0.708$ & $1.745$ & $2.792$ \\
QC$_{\mathrm{cal}}$${+}$BoN & $0.430$ & $1.188$ & $1.412$ \\
\bottomrule
\end{tabular}
\caption{Per-decision latency in the control loop of the robot.}
\label{tab:latency}
\end{table}

\section{Extended related work}
\label{app:related}
\paragraph{Offline-to-online RL.}
Pre-training with an offline objective and continuing it online
\citep{kumar2020cql,nair2020awac} tends to give values that are pessimistic
on actions outside the dataset, which slows exploration. Cal-QL \citep{nakamoto2023calql} calibrates them by
lower-bounding values with Monte-Carlo returns, and RLPD
\citep{ball2023rlpd} instead learns online from scratch and treats the
offline data as extra replay. FQC works on a different axis: it
changes how actions are committed and valued, not how the offline data is
used. Its value clamp (Section~\ref{sec:calib}) specializes Cal-QL's bound
to sparse terminals and is shared with the clamped baseline; we run RLPD and
IQL \citep{kostrikov2021iql} at our budget (Appendix~\ref{app:neighbors}).

\paragraph{Action chunking in RL.}
Predicting a block $a=(a_0,\dots,a_{H-1})$ and executing it open-loop was
popularized in imitation learning \citep{zhao2023act,chi2023diffusionpolicy};
fine-tuning such a policy with RL is a separate line \citep{ren2024dppo}.
Q-chunking \citep{li2025qchunking} runs RL directly in the chunked action
space: a critic $Q(s,a[0{:}H])$ yields unbiased $n$-step backups, and
chunks give temporally coherent exploration. FQC keeps this recipe's actor
and changes how the chunk is executed and valued. The main Q-chunking agent executes the best of $N{=}32$ samples
of its flow behavior policy under the critic, as in EMaQ and IDQL
\citep{ghasemipour2021emaq,hansenestruch2023idql}, and so does DQC; the QC-FQL variant
(the FQL actor of \citealp{park2025fql}), our baseline, executes one distilled sample. FQC ranks
$32$ samples of that one-step student, and Section~\ref{sec:ablate} gives
the baseline the same ranking. Other chunked critics condition on short action
sequences with a one-step actor \citep{tian2025chunkcritic}, use intra-chunk
$n$-step returns (AC3, \citealp{yang2026ac3}), or re-plan early and train on
the executed prefix (SEAR, \citealp{nagy2026sear}; \citealp{lee2026receding});
all of them commit every coordinate together. CQN and CQN-AS \citep{seo2024cqn,seo2025cqnas} factor a
critic over discretized action dimensions, coarse to fine and over action
sequences, to make maximization tractable, with results on BiGym and RLBench;
FQC keeps the chunk continuous and factors it by horizon.

\paragraph{Choosing the horizon.}
The closest prior work is Decoupled Q-Chunking \citep[DQC;][]{li2025dqc}.
DQC notes that a policy which must execute a long chunk open-loop can lack
reactivity and is hard to model, and decouples the policy's chunk length
from the critic's: a long-chunk critic propagates value over many steps,
and the policy acts on a shorter partial chunk, scored by a distilled
critic that backs up optimistically to the best completion of that partial
chunk. FQC shares the goal of keeping the long backup while re-planning
sooner, but decouples along the action vector rather than in time: DQC
re-plans every coordinate together on the shorter horizon, whereas FQC
keeps part of the vector committed while the rest re-plans
(Figure~\ref{fig:threeway}a). The two also value a re-planned action
differently: DQC scores a partial chunk by its best completion, while FQC's
fast critic bootstraps where its factor next re-plans, given the slow
actions already committed. DQC is evaluated on offline goal-conditioned
tasks; we run it with its original recipe and at our budget in Section~\ref{sec:dqc} and
Appendix~\ref{app:dqc}. Adaptive Q-Chunking \citep[AQC;][]{gireesh2026aqc}
trains critics for several chunk lengths and picks one per state by a
discount-normalized advantage, using short chunks near contact and long
ones in free motion; ACSAC and ACH \citep{chen2026acsac,shin2026ach} score
several lengths with a transformer critic and pick one per state. These
methods vary the horizon across states and FQC across the action vector;
the two are complementary, since a per-state selector could choose each
factor's horizon.

\paragraph{Multiple control frequencies and temporal abstraction.}
Closest in structure to FQC, \citet{lee2020multifreq} formalize action
variables with different control frequencies as a factored-action MDP with
multiple action persistences, show that making a stationary policy
action-persistent can be arbitrarily suboptimal, and propose
action-persistent policy iteration and actor-critic methods. FQC shares the
premise that coordinates can act on different time scales; it commits each
factor to a chunk of varying actions rather than holding one action, learns
from offline data, and gives each factor a critic at its own horizon.
Concurrent options \citep{rohanimanesh2001concurrent} run temporally
extended actions on disjoint state variables in parallel. Hierarchical RL instead
learns temporal abstraction over the whole action, through options
\citep{sutton1999options,bacon2017optioncritic}, open-loop macro-actions
\citep{durugkar2016macro}, or learned action repetition
\citep{sharma2017figar,biedenkapp2021temporl}. FQC assigns its two time
scales to disjoint coordinates rather than to levels of a hierarchy, so both
factors are trained by standard TD at their own horizons, with no termination
condition or high-level policy.

\paragraph{Factored action spaces.}
Splitting a value over action coordinates, mainly to make maximization
tractable in large action spaces, has a long history
\citep{tavakoli2018branching,metz2017sdqn,seyde2023decqn}.
\citet{tang2022factored} characterize when an additive decomposition is
unbiased, which is why an additive variant, FQC$_{\mathrm{add}}$, is among
our comparisons (Section~\ref{sec:comparisons}). Value decomposition in
cooperative multi-agent RL \citep{sunehag2018vdn,rashid2018qmix,son2019qtran}
trains per-agent utilities through one joint TD target. FQC factors for a
different reason: its two heads read different coordinates at different
horizons, each with its own TD target, and they rank jointly sampled
candidates instead of maximizing each factor separately
(Section~\ref{sec:extract}).

\end{document}